\pdfoutput=1
\documentclass{article}

\usepackage{microtype}
\usepackage{graphicx}
\usepackage{subcaption}
\usepackage{booktabs}
\usepackage{array}
\usepackage{placeins}
\usepackage{hyperref}

\usepackage[preprint]{icml2027}
\hypersetup{pdfsubject={}}

\usepackage{amsmath}
\usepackage{amssymb}
\usepackage{mathtools}
\usepackage{amsthm}
\usepackage{xcolor}
\usepackage{tikz}
\usepackage{enumitem}
\usepackage[capitalize,noabbrev]{cleveref}

\theoremstyle{plain}
\newtheorem{theorem}{Theorem}[section]
\newtheorem{proposition}[theorem]{Proposition}
\newtheorem{lemma}[theorem]{Lemma}
\newtheorem{corollary}[theorem]{Corollary}
\theoremstyle{definition}
\newtheorem{definition}[theorem]{Definition}

\newtheorem{example}[theorem]{Example}
\theoremstyle{remark}
\newtheorem{remark}[theorem]{Remark}

\newcommand{\V}{\mathcal{V}}                 %
\newcommand{\state}{h}                       %
\newcommand{\Obs}{O}                         %
\newcommand{\blk}{b}                         %
\newcommand{\sched}{\sigma}                  %
\newcommand{\tr}{\tau}                       %
\newcommand{\pcond}{p}                       %
\newcommand{\qcond}{q}                       %
\newcommand{\Qseq}{Q^{\mathrm{seq}}}         %
\newcommand{\Qsur}{Q^{\mathrm{sur}}}         %
\newcommand{\Qpar}{Q^{\mathrm{par}}}         %
\newcommand{\Pada}{\Pi^{\mathrm{ada}}}       %
\newcommand{\Pseq}{\Pi^{\mathrm{seq}}}       %
\newcommand{\Psur}{\Pi^{\mathrm{sur}}}       %
\newcommand{\Ppar}{\Pi^{\mathrm{par}}}       %
\newcommand{\Gtot}{G}                        %
\newcommand{\Gco}{G^{\mathrm{coord}}}        %
\newcommand{\Gcn}{G^{\mathrm{cond}}}         %
\newcommand{\KL}{\mathrm{KL}}
\newcommand{\TC}{\mathrm{TC}}
\newcommand{\TV}{\mathrm{TV}}
\newcommand{\Ent}{H}
\newcommand{\E}{\mathbb{E}}
\newcommand{\Prob}{\mathbb{P}}

\newcommand{\Dsch}{\Delta_{\mathrm{sched}}}
\newcommand{\Dco}{\Delta_{\mathrm{coord}}}
\newcommand{\Dcn}{\Delta_{\mathrm{cond}}}
\newcommand{\Dtot}{\Delta_{\mathrm{total}}}

\newcommand{\argmaxop}{\operatorname*{arg\,max}}
\newcommand{\hb}{\mathsf{h}}                 %
\newcommand{\Dset}{\mathcal{D}}              %
\newcommand{\dfc}{\lambda}                   %
\newcommand{\slope}{\Lambda}                 %
\newcommand{\ctail}{\eta}                    %
\newcommand{\rtail}{\varepsilon^{0}}         %
\newcommand{\Kc}{K}                          %
\newcommand{\Pseqb}{P}                       %
\newcommand{\osc}{\operatorname{osc}}         %
\newcommand{\ip}[2]{\langle #1,#2\rangle}    %

\icmltitlerunning{Coordination or Conditioning? What Parallel Decoding Loses}

\begin{document}

\twocolumn[
\icmltitle{Coordination or Conditioning?\texorpdfstring{\\}{} What Parallel Decoding Loses in Diffusion Language Models}

\icmlsetsymbol{equal}{*}
\begin{icmlauthorlist}
\icmlauthor{Jipeng Li}{uci}
\icmlauthor{Yanning Shen}{uci}
\end{icmlauthorlist}
\icmlaffiliation{uci}{Department of Electrical Engineering and Computer Science, University of California, Irvine, Irvine, CA 92697, USA}
\icmlcorrespondingauthor{Jipeng Li}{jipenl1@uci.edu}
\icmlcorrespondingauthor{Yanning Shen}{yannings@uci.edu}

\icmlkeywords{parallel decoding, diffusion language models, total correlation, speculative sampling, information theory}

\vskip 0.3in
]

\printAffiliationsAndNotice{}

\begin{abstract}
Diffusion language models are fast because they decode in parallel, filling several positions per model call, and they lose quality for the same reason. The usual explanation, that positions sampled independently cannot coordinate, is only half the story: each position is also sampled from a stale prediction, made before the others were filled. Measuring parallel decoding against its sequential counterpart, the same model filling the same positions one at a time, we prove that their divergence splits exactly into these two parts, a coordination gap and a conditioning gap. As the temperature falls to zero, the coordination gap vanishes, while the conditioning gap vanishes or diverges according to whether the two decoders' greedy choices agree. The same two gaps govern how many extra model calls it takes to remove the loss entirely. In preregistered experiments on CoDA 1.7B and LLaDA 8B, conditioning alone costs greedy parallel decoding 22.5 to 27.5 points of HumanEval accuracy.
\end{abstract}

\section{Introduction}
\label{sec:intro}

A diffusion language model writes by filling in blanks. It starts from a sequence of masked positions and, each time the model is called, predicts a distribution over tokens for every position that is still masked \citep{nie2025llada,ye2025dream,xie2025dreamcoder,chen2025coda}. Filling one position per call would take as many calls as there are tokens, so each call fills several, sampling each independently from its own prediction. This \emph{parallel decoding} is where the speed of these models comes from, and where they lose quality: the more positions a call fills, the worse the output tends to be, most of all on tasks whose tokens constrain one another \citep{kang2026parallelbench}.

A two-word example shows what goes wrong. Suppose a model asked to name a U.S.\ state writes \emph{New York} with probability $0.4$ and \emph{North Carolina} or \emph{South Carolina} with probability $0.3$ each. Writing one word at a time, it always names a state. Writing both words in one call, it draws the first from (\emph{New} $0.4$, \emph{North} $0.3$, \emph{South} $0.3$) and the second from (\emph{York} $0.4$, \emph{Carolina} $0.6$), and $48\%$ of its answers are \emph{New Carolina}, \emph{North York}, or \emph{South York}. Lowering the temperature does not help. Under greedy decoding, which takes the most likely token at every position, the model writes \emph{New York} one word at a time and \emph{New Carolina} in one call, every time.

The two failures have different causes. At temperature one, each word has the right distribution and only the pairing is wrong: the words could not \emph{coordinate}. Under greedy decoding there is no randomness left to coordinate. \emph{Carolina} is wrong because it was chosen from a prediction made before \emph{New} was known, one \emph{conditioned} on too little.

Existing theory covers the first failure only. It assumes that the model's predictions are the conditionals of one joint distribution (we call such a model \emph{consistent}) and that tokens are sampled at temperature one; the error of a call is then the total correlation of its positions, the information that they share and independent sampling discards \citep{li2025convergence,lavenant2025error,chen2025optimal}, plus, for an inexact model, its error against the data \citep{bansal2026walk,zhong2026parallelism}. Neither assumption holds in practice. What a trained model predicts for a text depends on the order in which the text is revealed \citep{orderagnostic2026,kim2026pathdependent,asadov2026marginal}, so its predictions are not consistent. And decoding is greedy or at temperatures of at most $0.7$ \citep{nie2025llada,ye2025dream,chen2025coda}; in the greedy limit, as in the example, total correlation is zero and the error is not.

\emph{How much of what parallel decoding loses is coordination, and how much is conditioning?}

To answer, we compare a parallel decoder with its \emph{sequential counterpart}: the same model and the same rule for choosing the positions of a call, but with those positions filled one at a time, each after the model has seen the ones before it. The two decoders share the model's other errors, so their difference is what parallelism alone costs, and it can be computed from the model without any data. Our results answer three questions.

\textbf{What is lost?} For each call, the Kullback--Leibler divergence between filling its positions sequentially and filling them in parallel is exactly the sum of two terms (\cref{thm:decomp}). The \emph{coordination gap} is the total correlation of the positions under sequential filling: the price of sampling them independently, whatever distributions they are drawn from. The \emph{conditioning gap} adds up, over positions, the divergence between the distribution a position has under sequential filling and the prediction it is drawn from in parallel. A consistent model at temperature one has no conditioning gap, which is why existing theory has no such term. The split extends to whole runs and to task reward, where the two parts call for different remedies (\cref{cor:interventions}).

\textbf{When does each part matter?} Temperature decides (\cref{thm:lowT}). As the temperature $T$ falls to zero, the coordination gap vanishes, because sequential decoding itself becomes deterministic. The fate of the conditioning gap hangs on one event: whether greedy parallel and greedy sequential decoding choose the same tokens. If they do, it vanishes too, and parallel decoding loses nothing in the limit; if they do not, it grows like $1/T$. For a consistent model, high confidence (the probability of the most likely token) at every position of a call rules out a disagreement. For an inconsistent model nothing computed from that call's predictions can, however confident (\cref{prop:observe}); it takes a second call, made after one of the positions is filled.

\textbf{What does it cost to lose nothing?} A decoder is \emph{exact} if its outputs are distributed as those of the sequential counterpart. Parallel decoding becomes exact if its samples are treated as drafts and verified: in one more batched call, a \emph{verification stage}, the model predicts each position again given the drafts before it, the drafts are accepted or resampled in order by the rule of speculative sampling \citep{leviathan2023speculative,chen2023speculative}, and a rejection starts a new stage. We show that no exact sampler that verifies one draft at a time in decoding order needs fewer stages on average, and that their expected number splits as the loss does (\cref{thm:duality}): dependence among the positions sets a floor that no choice of drafts removes, and the conditioning gap is the excess.

We test these predictions in four preregistered studies, whose hypotheses and analysis code were fixed before the data were collected, on two diffusion language models, CoDA 1.7B \citep{chen2025coda} and LLaDA 8B \citep{nie2025llada} (\cref{sec:evidence}). On HumanEval programming problems \citep{chen2021codex}, greedy parallel decoding of four or eight positions per call loses 22.5 to 27.5 points of pass@1, the percentage of problems solved, to its sequential counterpart, all of it a conditioning loss. In both models the coordination gap's share of the divergence falls from about $0.7$ at $T=1$ to below $0.1$ at $T=0.2$. On LLaDA, the conditioning gap grows at about the predicted $1/T$ rate where the greedy decoders disagree, and verified drafts reproduce every greedy sequential output we checked with an average of $1.08$ and $1.64$ verification stages per call, where sequential decoding makes three and seven further calls. On GSM8K arithmetic problems \citep{cobbe2021gsm8k}, LLaDA's per-call findings repeat, but with four positions per call parallel decoding changes every greedy output and still solves as many problems: the gaps measure how far parallel decoding moves from its sequential counterpart, and the task decides what the move costs.

\section{Setup}
\label{sec:setup}

\paragraph{States, conditionals, transforms.} An output has $n$ positions with values in a finite vocabulary $\V$. A \emph{decoding state} $\state$ consists of the prompt, a set $\Obs(\state)\subseteq[n]$ of committed positions, and their values. One forward pass returns, for every uncommitted position $i$, a conditional $\pcond_i(\cdot\mid\state)$ on $\V$, and $\state\oplus x_{\blk_{<j}}$ denotes $\state$ with positions $\blk_1,\dots,\blk_{j-1}$ additionally committed. We do not assume that these conditionals are those of one joint distribution. When there is a joint law $\pi$ of outputs with $\pcond_i(\cdot\mid\state)=\pi(X_i=\cdot\mid x_{\Obs(\state)})$ for the states and positions concerned, we call the model \emph{consistent} on those states. Decoding samples from $\qcond_i(\cdot\mid\state)\coloneqq\tr(\pcond_i(\cdot\mid\state))$ for a \emph{decoding transform} $\tr$: the identity, tempering $\tr_T(\pcond)(v)\propto\pcond(v)^{1/T}$, nucleus truncation, or the greedy transform onto $\argmaxop_v\pcond(v)$, the limit of $\tr_T$ as $T\to0$.

\paragraph{Rounds and block laws.} A \emph{schedule rule} $\sched$ maps a state to an ordered block $\blk=(\blk_1,\dots,\blk_m)$ of uncommitted positions, for example the $k$ most confident positions, the positions above a confidence threshold \citep{wu2025fastdllm}, or a prefix sorted by entropy \citep{benhamu2025eb}; the order is part of the rule. A round draws values for $\blk$ from a \emph{block law} and commits them. For $\blk=\sched(\state)$, the \emph{parallel block law} samples every position from its round-start conditional, $\Qpar_\state(x_\blk)=\prod_{j}\qcond_{\blk_j}(x_{\blk_j}\mid\state)$. The \emph{sequential block law} fills the same positions one at a time, $\Qseq_\state(x_\blk)=\prod_{j}\qcond_{\blk_j}(x_{\blk_j}\mid\state\oplus x_{\blk_{<j}})$; its $j$-th marginal $\Qseq_{\state,j}$ is the \emph{sequential marginal}, and $\Qseq_{\state,1}=\qcond_{\blk_1}(\cdot\mid\state)$. The \emph{marginal surrogate} $\Qsur_\state=\prod_j\Qseq_{\state,j}$ keeps every sequential marginal and removes all dependence. A \emph{coupling} is any block law whose marginals are the round-start conditionals; $\Qpar_\state$ is the independent one.

\paragraph{Policies and contrasts.} A policy repeats rounds with $\sched$ and one block law until a stop condition holds. Four policies share $\sched$, $\tr$, and the stop condition: \emph{adaptive sequential decoding} $\Pada$ commits one position per call and re-applies the selection criterion after every token; the \emph{sequential counterpart} $\Pseq$ uses $\Qseq$; \emph{surrogate decoding} $\Psur$ uses $\Qsur$; \emph{parallel decoding} $\Ppar$ uses $\Qpar$. For a reward $r\in[0,1]$, such as a unit-test pass, and expected reward $R(\Pi)$, the loss of parallel decoding telescopes:
\begin{align}
\Dtot&\coloneqq R(\Pada)-R(\Ppar)\nonumber\\
&=\Dsch+\Dco+\Dcn,\label{eq:telescope}
\end{align}
with $\Dsch=R(\Pada)-R(\Pseq)$, $\Dco=R(\Pseq)-R(\Psur)$, and $\Dcn=R(\Psur)-R(\Ppar)$. $\Dsch$ is the cost of choosing the positions of a call before seeing any of their values, $\Dco$ the cost of removing dependence within a call while keeping the sequential marginals, and $\Dcn$ the cost of replacing each sequential marginal by the round-start conditional. The per-step \emph{parallelization gap} is $\Gtot(\state)\coloneqq\KL(\Qseq_\state\,\|\,\Qpar_\state)$.

\section{Theory}
\label{sec:theory}

Fix a state $\state$ and its block $\blk=\sched(\state)$ with $m$ positions. We write $\Pseqb\coloneqq\Qseq_\state$, $\Pseqb_j\coloneqq\Qseq_{\state,j}$, $Q_j\coloneqq\qcond_{\blk_j}(\cdot\mid\state)$, and $\Kc_j(x_{<j})\coloneqq\qcond_{\blk_j}(\cdot\mid\state\oplus x_{\blk_{<j}})$ for the sequential conditionals, so that $\Pseqb=\prod_j\Kc_j$, $\Pseqb_j=\E_{X\sim \Pseqb}\Kc_j(X_{<j})$, and $\Qpar_\state=\prod_jQ_j$. Proofs are in \cref{app:proofs}.

\subsection{Decomposition and attribution}

\begin{definition}[Coordination and conditioning gaps]\label{def:gaps}
The coordination and conditioning gaps at $\state$ are
\begin{align*}
\Gco(\state)&\coloneqq\KL\big(\Pseqb\,\|\,\textstyle\prod_j \Pseqb_j\big)=\TC(\Pseqb),\\
\Gcn(\state)&\coloneqq\textstyle\sum_{j=1}^m\KL(\Pseqb_j\,\|\,Q_j),
\end{align*}
where the $j=1$ term of $\Gcn$ is zero.
\end{definition}

\begin{theorem}[Decomposition and attribution]\label{thm:decomp}
\begin{enumerate}[label=(\alph*),leftmargin=*]
\item For every transform $\tr$, $\Gtot(\state)=\Gco(\state)+\Gcn(\state)$, where both sides may be $+\infty$ and $\Gco(\state)\le\sum_j\Ent(\Pseqb_j)$ is finite. Every product law $\mu=\prod_j\mu_j$ has $\KL(\Pseqb\|\mu)=\Gco(\state)+\sum_j\KL(\Pseqb_j\|\mu_j)$.
\item Call a policy \emph{factorized} if its block law at every state $\state'$ is a product law $\mu_{\state'}$, and let $\Gamma^\Pi$ be the law of the trajectory (states and committed values) of a policy $\Pi$ that shares $\sched$ and the stop rule with $\Pseq$. For every factorized $\Pi$,
\begin{align*}
&\KL(\Gamma^{\Pseq}\|\Gamma^{\Pi})\\
&\ \ =\E_{\Pseq}\textstyle\sum_t\big[\Gco(\state_t)+\sum_j\KL(\Pseqb_{\state_t,j}\|\mu_{\state_t,j})\big]\\
&\ \ \ge \E_{\Pseq}\textstyle\sum_t\Gco(\state_t)=\KL(\Gamma^{\Pseq}\|\Gamma^{\Psur}),
\end{align*}
with equality if and only if $\mu_{\state'}=\Qsur_{\state'}$ at every state that $\Pseq$ visits with positive probability.
\item Let $V^\Pi(\state')$ be the expected reward of a policy $\Pi$ from a state $\state'$, $f^\Pi_\state(x)\coloneqq V^\Pi(\state\oplus x_\blk)$, and $f^\Pi_\state=\sum_{A\subseteq[m]}f^\Pi_{\state,A}$ its Hoeffding decomposition with respect to $\prod_j\Pseqb_j$: $f_A$ depends on $x_A$ only and has mean zero in each argument; $f_j\coloneqq f_{\{j\}}$. Then $\Dco=\E_{\Psur}\sum_tc^{\mathrm{co}}(\state_t)$ and $\Dcn=\E_{\Ppar}\sum_tc^{\mathrm{cn}}(\state_t)$, where, with $f=f^{\Pseq}_\state$, $g=f^{\Psur}_\state$, and $\ip{\nu}{g}=\sum_x\nu(x)g(x)$,
\begin{align*}
c^{\mathrm{co}}(\state)&=\textstyle\sum_{|A|\ge2}\E_\Pseqb f_A,\\
c^{\mathrm{cn}}(\state)&=\textstyle\sum_j\ip{\Pseqb_j-Q_j}{g_j}\\
&\quad-\textstyle\sum_{|A|\ge2}\ip{\bigotimes_{j\in A}(Q_j-\Pseqb_j)}{g_A}.
\end{align*}
\item For rewards in $[0,1]$, with $f_{\ge2}=\sum_{|A|\ge2}f_A$ and $\osc=\max-\min$,
\begin{align*}
|c^{\mathrm{co}}(\state)|&\le\min\{1,\osc f_{\ge2}\}\,\TV\big(\Pseqb,\textstyle\prod_j\Pseqb_j\big),\\
|\Dco|&\le\big(\tfrac12\E_{\Pseq}\textstyle\sum_t\Gco(\state_t)\big)^{1/2},\\
|\Dcn|&\le\big(\tfrac12\E_{\Psur}\textstyle\sum_t\Gcn(\state_t)\big)^{1/2}.
\end{align*}
\end{enumerate}
\end{theorem}

Part (a) is the Pythagorean identity of the projection onto product laws \citep{csiszar1975,amari2001}, which, relative to the data, separates a model error from a joint dependence error \citep{benhamu2025eb,lavenant2025error,bansal2026walk,zhong2026parallelism}; what is specific here is the reference, the sequential law of the same model, which makes both terms properties of the model and the transform rather than of an unknown data distribution. Part (b) lifts the identity to complete runs: among all policies that sample the positions of a call independently, whatever per-position distributions they compute and however much computation they spend on them, the surrogate is the unique closest to the sequential counterpart. Part (c) carries the split to rewards, through the performance-difference identity \citep{kakade2002approximately} and the Hoeffding decomposition \citep{hoeffding1948,efron1981jackknife} of the reward-to-go of a call. As the sequential law and its surrogate share their marginals, coordination is paid only through interactions, the components of order two and more: a reward-to-go that is additive over the positions of every call has $\Dco=0$ however large the coordination gaps, and the bound of (d) on $c^{\mathrm{co}}$ scales with the size $\osc f_{\ge2}$ of the interactions. Conditioning is paid at first order, through the main effects of the marginal errors, and at higher orders only through their products. So the two losses need different interventions.

\begin{corollary}[Interventions]\label{cor:interventions}
(a) No factorized policy is closer to $\Pseq$ than the cumulative coordination gap. This includes per-position distributions that are filtered, verified, or recomputed from a fixed draft and then sampled independently; mixtures of product laws, such as reconditioning on a draft shared by the positions, are not covered. (b) Every coupling $C$ at $\state$ satisfies $\E_{\Qsur_\state}f-\E_Cf=\sum_j\ip{\Pseqb_j-Q_j}{f_j}-\sum_{|A|\ge2}\E_Cf_A$ for $f=f^{\Psur}_\state$: all couplings, $\Qpar_\state$ included, pay the same first-order conditioning loss, and shared randomness acts only on interactions. A policy whose block laws are couplings has $\KL(\Gamma^{\Pseq}\|\Gamma^{\Pi})\ge\E_{\Pseq}\sum_t\max_j\KL(\Pseqb_{\state_t,j}\|Q_{\state_t,j})$, and under the greedy transform it equals $\Ppar$.
\end{corollary}

\begin{proposition}[Two exact regimes]\label{prop:regimes}
(a) If the model is consistent on the states that extend $\state$ by values of $\blk$ and $\tr$ is the identity, then $\Gcn(\state)=0$ and $\Gtot(\state)=\Gco(\state)=\TC_\pi(X_\blk\mid x_{\Obs(\state)})$. If it is consistent at every state and every policy fills all $n$ positions, then $\Pada$ and $\Pseq$ both sample $\pi$ given the prompt and $\Psur=\Ppar$, so $\Dsch=\Dcn=0$ and $\Dtot=\Dco$. (b) If $\tr$ is the greedy transform with unique maximizers, then $\Pseqb$ is a point mass, $\Gco(\state)=0$, $\Qsur_\state=\Pseqb$, $\Psur$ and $\Pseq$ have the same output law, and $\Gcn(\state)\in\{0,\infty\}$ according to whether greedy parallel and sequential decoding of the block agree.
\end{proposition}

Part (a) is the conditional total correlation that prior analyses identify as the cost of factorization \citep{li2025convergence,lavenant2025error,chen2025optimal,zhang2026generation}. It is one end of the temperature range; part (b) is the other, where diffusion language models are decoded for accuracy. Consistency alone does not remove the conditioning gap between the two ends: a consistent model sampled at $T=\tfrac12$ already has $\Gcn>0$ (\cref{ex:tempered}).

\subsection{The low-temperature dichotomy}

Between the ends, the gap is governed by one discrete event: whether greedy sequential and greedy parallel decoding of the block agree, the mismatch that \citet{fruytier2026pig} learn to predict under greedy decoding.

\begin{definition}[Greedy chain, disagreement, tails]\label{def:chain}
Assume unique maximizers for the conditionals below. The \emph{greedy chain} is $x^\star_j=\argmaxop_v\pcond_{\blk_j}(v\mid\state\oplus x^\star_{\blk_{<j}})$, the \emph{greedy parallel block} is $y^\star_j=\argmaxop_v\pcond_{\blk_j}(v\mid\state)$, and the \emph{disagreement set} is $\Dset(\state)=\{j:x^\star_j\ne y^\star_j\}$. For $j\in\Dset(\state)$, the \emph{deficit} $\dfc_j(\state)=\log\pcond_{\blk_j}(y^\star_j\mid\state)-\log\pcond_{\blk_j}(x^\star_j\mid\state)>0$ is the round-start log-probability by which the chain's value trails, and $\slope(\state)=\sum_{j\in\Dset(\state)}\dfc_j(\state)$. For a law $\pcond$ with maximizer $v^\star$, the \emph{tempered tail} is $\varepsilon_T(\pcond)=\sum_{v\ne v^\star}(\pcond(v)/\pcond(v^\star))^{1/T}$, so $\tr_T(\pcond)(v^\star)=1/(1+\varepsilon_T(\pcond))$. Let $\ctail_T(\state)=\sum_j\varepsilon_T(\pcond_{\blk_j}(\cdot\mid\state\oplus x^\star_{\blk_{<j}}))$, $\rtail_T(\state)=\max_j\varepsilon_T(\pcond_{\blk_j}(\cdot\mid\state))$, and $L(\state)=\max_{j,v}\log\big(\pcond_{\blk_j}(y^\star_j\mid\state)/\pcond_{\blk_j}(v\mid\state)\big)$.
\end{definition}

Every quantity in \cref{def:chain} is read off the round-start pass and the $m-1$ passes of the greedy chain, and the tails decay exponentially: for $T\le1$, $\varepsilon_T(\pcond)\le e^{-\delta(\pcond)(1/T-1)}\varepsilon_1(\pcond)$, where $\delta(\pcond)$ is the log-margin between the two most probable values of $\pcond$.

\begin{theorem}[Low-temperature dichotomy]\label{thm:lowT}
Let $\tr=\tr_T$, let all conditionals have full support, and let $\ctail=\ctail_T(\state)\le\tfrac12$, $\rtail=\rtail_T(\state)$, $L=L(\state)$, and $\hb$ the binary entropy. Then
\begin{enumerate}[label=(\alph*),leftmargin=*]
\item $\Gco_T(\state)\le(m-1)\big[\hb(\ctail)+\ctail\log(|\V|-1)\big]$;
\item for $j\in\Dset(\state)$: $(1-\ctail)\,\dfc_j-T\hb(\ctail)\le T\KL(\Pseqb_j\|Q_j)\le\dfc_j+\ctail L+T\rtail$;
\item for $j\notin\Dset(\state)$: $\KL(\Pseqb_j\|Q_j)\le\rtail+\ctail L/T$.
\end{enumerate}
Consequently, as $T\to0$: if $\Dset(\state)=\emptyset$, $\Gtot_T(\state)\to0$ exponentially fast in $1/T$; if $\Dset(\state)\ne\emptyset$, $T\,\Gcn_T(\state)\to\slope(\state)$, so $\Gtot_T(\state)$ diverges like $\slope(\state)/T$, while $\Gco_T(\state)$ still vanishes exponentially and the coordination share $\Gco_T(\state)/\Gtot_T(\state)\to0$.
\end{theorem}

The bounds are non-asymptotic: they hold whenever the chain tail is at most $\tfrac12$. They involve only the $m$ conditionals of the greedy chain, not the $|\V|^{m-1}$ prefixes that the sequential law can reach, and they identify the slope of the divergence, not just its order: a block whose chain disagrees on a nearly tied position has a small deficit and enters the $1/T$ regime late. The disagreement set depends only on greedy decoding, not on $T$, and it splits states into an \emph{agreement phase}, in which parallel decoding becomes exact as $T\to0$, and a \emph{disagreement phase}, in which its loss is a conditioning loss growing like $1/T$; \cref{prop:regimes}(b) is the $T=0$ shadow of this split. Tasks inherit it:

\begin{corollary}[Task-level limit]\label{cor:task}
Let $\sched$ not depend on $T$, let $(\state^\star_t)$ and $(g^\star_t)$ be the states visited by greedy sequential and greedy parallel decoding, assume unique maximizers on both, and let $k$ bound the block size. For every reward with values in $[0,1]$,
\begin{align*}
|\Dco(T)|&\le(k+1)\textstyle\sum_t\ctail_T(\state^\star_t),\\
|\Dcn(T)-\Dcn(0)|&\le k\big[\textstyle\sum_t\ctail_T(\state^\star_t)+\sum_t\rtail_T(g^\star_t)\big],
\end{align*}
where $\Dcn(0)$ is the reward of greedy sequential minus that of greedy parallel decoding. Both bounds vanish exponentially fast as $T\to0$.
\end{corollary}

\begin{remark}[Ties and margins]\label{rem:margins}
The unique-maximizer assumption is needed: tempering leaves exact ties in place, so a law whose conditionals are each uniform or deterministic keeps its coordination gap at every temperature (\cref{app:synthetic}). At a fixed $T$ both gaps live in blocks with nearly tied positions, where the chain can also disagree: a position whose two most probable values differ by $\delta\gg T$ contributes to neither. \Cref{thm:lowT} needs tempering because truncation can make the divergences infinite; the total-variation forms $t_j$ and $\kappa_j$ of the gaps (\cref{thm:duality}) obey the same dichotomy for every transform that tends to the greedy one, including nucleus and top-$k$ truncation (\cref{cor:tv}).
\end{remark}

\subsection{What round-start conditionals certify}

Practical schedules choose a block from the round-start conditionals alone: by confidence \citep{wu2025fastdllm}, summed entropy \citep{benhamu2025eb,cai2026confidence}, or agreement with the joint mode \citep{kasa2026fastdllmpp}.

\begin{proposition}[Observability and screening]\label{prop:observe}
\begin{enumerate}[label=(\alph*),leftmargin=*]
\item With $t_j\coloneqq\TV(\Pseqb_j,Q_j)\le(\KL(\Pseqb_j\|Q_j)/2)^{1/2}$, and if every $t_j\le1-1/|\V|$,
\begin{align*}
\Gco(\state)&\le\textstyle\sum_j\Ent(\Pseqb_j)-\max_j\Ent(\Pseqb_j)\\
&\le\textstyle\sum_j[\Ent(Q_j)+t_j\log(|\V|-1)+\hb(t_j)].
\end{align*}
\item Let the model be consistent on the states that extend $\state$ by values of $\blk$, let every position of the block have round-start confidence $\max_v\pcond_{\blk_j}(v\mid\state)\ge1-\epsilon$, and let $(m+1)\epsilon<1$. Then $\Dset(\state)=\emptyset$ and, for $T\le1$, $\ctail_T(\state)\le\sum_{j=1}^m\big(\epsilon/(1-j\epsilon)\big)^{1/T}$, so both gaps vanish exponentially as $T\to0$ under the assumptions of \cref{thm:lowT}; at $T=1$, $\Gcn(\state)=0$ and $\Gco(\state)\le(m-1)[\hb(\epsilon)+\epsilon\log(|\V|-1)]$.
\item Without consistency no such guarantee exists. For every $\epsilon\in(0,\tfrac12)$, $m\ge2$, and round-start conditionals at $\state$ of confidence at least $1-\epsilon$, two models share these round-start conditionals, with $\Gcn_T(\state)=0$ for all $T$ under the first, while under the second $\Dset(\state)=\{2\}$ and $\Gcn_T(\state)\ge\tfrac1T\log\tfrac{1-\epsilon}{\epsilon}$ for all $T\in(0,1]$.
\end{enumerate}
\end{proposition}

Part (a) explains why entropy and confidence schedules work: summed round-start entropy bounds the coordination gap up to a term controlled by the conditioning gap. Part (b) at $T=1$ recovers Theorem~1 of \citet{wu2025fastdllm}, under the same condition up to its boundary case; what is new is that the greedy chain, not only the joint mode, agrees with greedy parallel decoding, so that both gaps vanish as $T\to0$ at the rates of \cref{thm:lowT}. Part (c) shows that the consistency assumption, which \citet{wu2025fastdllm} state as an idealization, cannot be dropped: no rule computed from the round-start conditionals, however confident, bounds the conditioning gap of an inconsistent model. Certifying it requires a query at a state that extends $\state$ by values of other positions in the block, such as one step of the greedy chain; rules that also read the activations of that pass \citep{fruytier2026pig,he2026rpd} lie outside (c) and rest on calibration.

\begin{figure*}[t]
\centering
\includegraphics[width=\textwidth]{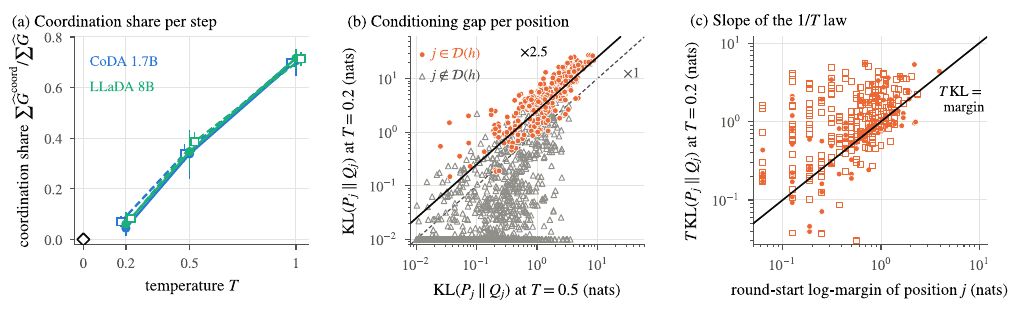}
\caption{Tests of \cref{thm:lowT}. In (a) and (c), filled circles and solid lines are $k=4$, open squares and dashed lines $k=8$; intervals are 95\% problem bootstraps, and LLaDA states are weighted by the stratified design. (a)~Per-step coordination share over the states visited by greedy parallel decoding (CoDA: 989 and 568 states; LLaDA: 296 and 185); the diamond is the greedy value $0$ of \cref{prop:regimes}(b). (b)~Per-position conditioning gap of LLaDA at $T=0.5$ and $0.2$, at the 354 positions where the greedy decodings disagree ($j\in\Dset(\state)$; weighted median factors $\times3.01$ and $\times3.06$ for $k=4$ and $8$, against $2.5$ for a $1/T$ law) and at the 1{,}103 others with a gap above $0.01$ nats at $T=0.5$ ($\times0.36$ and $\times0.19$; smaller values drawn at $0.01$). (c)~$T$ times the gap at disagreeing positions at $T=0.2$ against the round-start log-margin, a lower bound on $\dfc_j$: \cref{thm:lowT}(b) predicts points near or above the line (13 exact ties omitted).}
\label{fig:theory-tests}
\end{figure*}

\subsection{The price of exactness}

Parallel decoding is fast and inexact, and its sequential counterpart exact and slow. Between them lie exact samplers that draft several positions and verify them against the model's own sequential conditionals. A \emph{stage} extends the committed prefix $x_{<i}$ by a draft $y_{i:m}$ and evaluates, in parallel, the sequential conditionals $\Kc_l$ at the prefixes $(x_{<i},y_{i:l-1})$, $l\ge i$. A sampler must evaluate $\Kc_l$ at the committed prefix $x_{<l}$ before committing $x_l$, since a model that differs only at that state changes the target but not the output. We call a sampler \emph{single-path} if each stage evaluates the states along one such draft, \emph{causal} if whether and what it commits at position $l$ depend on the drafts only through their values at positions up to $l$, and say that it \emph{drafts from} laws $D_2,\dots,D_m$ if every stage draws $y_l\sim D_l$ independently of everything else; position 1 is committed from $Q_1=\Kc_1$, which the round-start pass provides. \emph{Speculative verification} \citep{leviathan2023speculative,chen2023speculative} scans $l=i,i+1,\dots$, accepts $y_l$ with probability $\min\{1,\Kc_l(y_l)/D_l(y_l)\}$, and at the first rejection draws $x_l$ from the normalized residual $(\Kc_l-D_l)_+$ and starts a new stage. Let $S$ be the number of stages, and for a draft law $D_j$ let $\rho_j(D)\coloneqq\E_{X\sim \Pseqb}\TV(D_j,\Kc_j(X_{<j}))$.

\begin{theorem}[Price of exactness]\label{thm:duality}
Let $m\ge2$.
\begin{enumerate}[label=(\alph*),leftmargin=*]
\item Speculative verification returns a draw from $\Qseq_\state$ for every transform, with $\E S=S^\star(D)\coloneqq1+\sum_{j=2}^{m-1}\rho_j(D)$ and $S\le m-1$.
\item Every causal single-path sampler that drafts from $D$ and returns a draw from $\Qseq_\state$ has $\E S\ge S^\star(D)$. Every single-path sampler that drafts from $D$ and returns a draw from $\Qseq_\state$, causal or not, has $\E S\ge1+\E_{X\sim\Pseqb}\TV\big(\bigotimes_{l=2}^{m-1}D_l,\Pseqb(X_{2:m-1}\in\cdot\mid X_1)\big)$, which equals $S^\star(D)$ for $m=3$. Under the greedy transform, every single-path sampler that drafts the greedy parallel block uses at least $|\Dset(\state)|+\mathbf{1}[m\notin\Dset(\state)]$ stages, and speculative verification uses exactly that many.
\item Let $t_j\coloneqq\TV(\Pseqb_j,Q_j)$ and measure the dependence of position $j$ on the earlier positions by
\[
\kappa_j\coloneqq\E_{X\sim \Pseqb}\TV(\Kc_j(X_{<j}),\Pseqb_j).
\]
Every draft law has $\rho_j(D)\ge\kappa_j/2$, and $D=Q$ has $\max\{t_j,\kappa_j/2\}\le\rho_j(Q)\le t_j+\kappa_j$.
\item $t_j\le(\KL(\Pseqb_j\|Q_j)/2)^{1/2}$ and $\kappa_j\le(I_j/2)^{1/2}$, where $I_j\coloneqq I_\Pseqb(X_j;X_{<j})$ satisfies $\sum_jI_j=\Gco(\state)$ and, if $\kappa_j\le1-1/|\V|$, $I_j\le\kappa_j\log(|\V|-1)+\hb(\kappa_j)$. Under tempering and the assumptions of \cref{thm:lowT}, $t_j\to\mathbf{1}[j\in\Dset(\state)]$ and $\kappa_j\to0$ as $T\to0$.
\end{enumerate}
\end{theorem}

The decomposition therefore prices exactness as well as measuring loss. By (a) and (b), speculative verification is the optimal causal way to decode exactly from a given draft, so $S^\star(D)$ is the price of exactness for that draft. By (c), the price splits as the loss splits in \cref{thm:decomp}. The coordination term $\kappa_j$ is a floor that no fixed draft removes: drafting from the sequential marginals themselves still pays $\kappa_j$, and every other draft at least $\kappa_j/2$. The conditioning term $t_j$ is the excess paid for drafting from the round-start conditionals, which is what a parallel decoder supplies. By (d), each term vanishes with the corresponding KL gap, so $S^\star(Q)\le1+\sqrt{(m-1)/2}\,(\Gcn(\state)^{1/2}+\Gco(\state)^{1/2})$, and at low temperature the price is one stage per disagreeing position. Exact decoding thus commits a block with a single stage in the agreement phase, one batched call more than parallel decoding, and never needs more than the $m-1$ stages of the sequential counterpart. Accepting or rejecting the block as a whole instead takes at least $e^{\Gtot(\state)}$ parallel drafts in expectation (\citealp{zhang2026generation}, Prop.~5.1; \cref{app:positioning}). Non-causal verification \citep{sun2025block} does slightly better at positive temperature, by at most $7\%$ on random models (\cref{app:noncausal}).

\section{Testing the Predictions}
\label{sec:evidence}

\begin{figure*}[t]
\centering
\includegraphics[width=\textwidth]{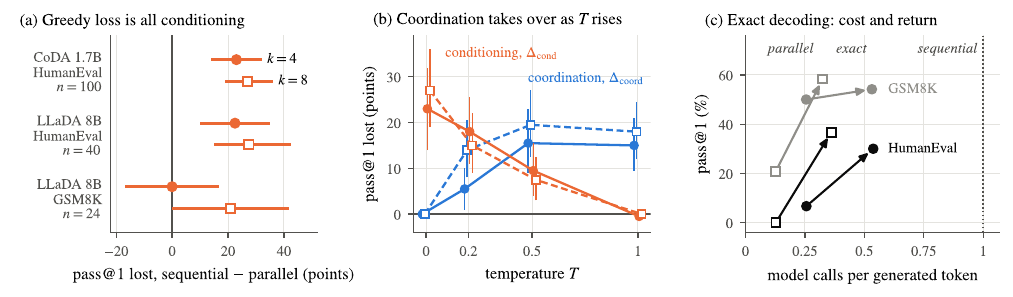}
\caption{What parallel decoding loses in pass@1~(a), which contrast carries the loss~(b), and what removing it costs~(c). Filled circles: $k=4$ positions per call; open squares: $k=8$; bars: 95\% problem-bootstrap intervals. (a)~Greedy decoding: pass@1 of the sequential counterpart minus that of parallel decoding over $n$ problems, all of it conditioning (\cref{prop:regimes}b). (b)~CoDA on HumanEval, 100 problems: the contrasts of \cref{eq:telescope} against temperature; at $T=1$ surrogate and parallel decoding solve at most $0.5\%$, which caps $\Dcn$. (c)~LLaDA at $T=0.5$: from parallel decoding (arrow tail) to exact decoding (head) on 30 HumanEval and 24 GSM8K problems; a verification stage is one batched call, and the sequential counterpart, whose output law exact decoding shares, makes one call per token.}
\label{fig:task}
\end{figure*}

\paragraph{Instruments.} Every prediction concerns quantities that black-box access to a model can measure. The surrogate is sampled exactly by taking the value of $\blk_j$ from the $j$-th of $m$ independent sequential chains (\cref{prop:chains}), so the four policies of \cref{sec:setup} run end to end and the contrasts of \cref{eq:telescope} are measured on a task; per-step gaps are estimated at visited states from $M=16$ sequential chains with a jackknife correction (\cref{app:instruments}). On synthetic models with known joint laws, the sampled policies match the enumerated output laws (\cref{app:synthetic}), and a second implementation, which evaluates every formal statement of \cref{sec:theory} by exact enumeration on 1{,}680 random models, finds no violation (\cref{app:audit}).

\paragraph{Four preregistered studies.} Study~1 runs CoDA 1.7B Instruct \citep{chen2025coda}, adapted from an autoregressive checkpoint, on HumanEval problems 64--163 with $k\in\{4,8\}$ positions per call and a confidence threshold of $0.9$ capped at 8 positions, under greedy decoding and at $T\in\{0.2,0.5,1\}$, testing seven hypotheses. Study~2, registered after Study~1, runs LLaDA 8B Instruct \citep{nie2025llada}, trained from scratch and about five times larger, with sequential stopping and stratified per-step sampling (\cref{app:details}), and tests nine. Study~3 tests three predictions of \cref{thm:duality} on LLaDA, and Study~4 repeats five supported tests on LLaDA, with the same statistics and code, on the grade-school word problems of GSM8K \citep{cobbe2021gsm8k}. Each plan was frozen before any of its data (\cref{app:prereg}). Per-step diagnostics use tempering without truncation, as in \cref{thm:lowT}; task-level runs add nucleus truncation at $0.95$. Studies~1 and~2 predate the present theorems: M1 tests the $1/T$ law of an asymptotic version of \cref{thm:lowT}, and M2 the screening that \cref{prop:observe}(b) predicts for consistent models. \Cref{tab:tests} lists the 24 registered tests; the position-level slope test and the disagreement count for confident blocks are post hoc.

\begin{table}[t]
\caption{The 24 preregistered tests. $\bullet$: supported; $\circ$: undetermined, neither supported nor contradicted under the registered rule; --: not registered. None was contradicted. $^\ast$Its $T=1$ part, with $k=4$.}
\label{tab:tests}
\centering
\fontsize{8}{9.6}\selectfont
\setlength{\tabcolsep}{2.5pt}
\renewcommand{\arraystretch}{1.08}
\begin{tabular}{@{}l@{\hskip 6pt}lll@{}}
\toprule
 & \multicolumn{2}{@{}l}{HumanEval} & GSM8K\\
\cmidrule(r{3pt}){2-3}\cmidrule{4-4}
Prediction & CoDA & LLaDA & LLaDA\\
\midrule
Greedy loss is all conditioning & $\bullet$\,H2 & $\bullet$\,H2 & $\circ$\,F1\\
Coordination share falls with $T$ & $\bullet$\,H3 & $\bullet$\,H3 & $\bullet$\,F3\\
Loss turns to coordination by $T=1$ & $\circ$\,H1 & $\bullet$\,H1$^\ast$ & --\\
$\Gcn_T$ grows like $1/T$ on disagreements & -- & $\bullet$\,M1 & --\\
Coordination share falls with margin & $\bullet$\,H6 & $\circ$\,H6 & --\\
Confident blocks carry little $\Gcn$ & -- & $\bullet$\,M2 & --\\
Entropy tracks $\Gtot$, drafts track $\Gcn$ & $\circ$\,H4 & $\bullet$\,H4 & --\\
Couplings act only at $T>0$ & $\circ$\,H5(i) & $\circ$\,H5(i) & --\\
Reconditioning reduces greedy loss & $\bullet$\,H5(ii) & $\circ$\,H5(ii) & --\\
Exact decoding recovers the loss & -- & $\bullet$\,E2 & $\circ$\,F2\\
Conditioning share of the price $\to1$ & -- & $\bullet$\,E4 & $\bullet$\,F4\\
The price sits on disagreements & -- & $\bullet$\,E5 & $\bullet$\,F5\\
\bottomrule
\end{tabular}
\end{table}

\paragraph{Results.} On code, every prediction held where its test reached a verdict, and no test in any study was contradicted (\cref{tab:tests}). The two exact regimes hold in both models: under greedy decoding the loss of parallel decoding is all conditioning, 22.5 to 27.5 pass@1 points (\cref{fig:task}a), and rank and Gumbel couplings left all 40 checked greedy outputs unchanged in each study (\cref{cor:interventions}). Between the regimes, the coordination share falls from about $0.71$ at $T=1$ to between $0.04$ and $0.08$ at $T=0.2$ in both models (\cref{fig:theory-tests}a). The same shift shows in pass@1: as the temperature rises, CoDA's loss passes from conditioning to coordination (\cref{fig:task}b), and at $T=1$ coordination is the larger term on LLaDA as well, by $16.3$ points. Where the two terms cross on CoDA is not settled: with $k=8$ they are equal within error at $T=0.2$, which leaves H1 undetermined. The dichotomy of \cref{thm:lowT} appears at the level of single positions (\cref{fig:theory-tests}b): positions at which the greedy decodings disagree are 7\% and 15\% of the positions but carry 91\% and 89\% of the conditioning gap at $T=0.2$, their gap grows by about the $1/T$ factor (by more, as $T$ times the gap is still rising at $T=0.5$; \cref{sec:exp-second}), and the gap of the other positions shrinks. The limit has the predicted scale: $T$ times the gap is at least $0.8$ times the round-start margin, a lower bound on the deficit $\dfc_j$, for 78\% and 91\% of disagreeing positions, with medians of $1.11$ and $1.55$ times the margin (\cref{fig:theory-tests}c).

\Cref{prop:observe} predicts that confidence screens the conditioning gap only for consistent models, and the two models show both sides. On LLaDA, none of the 77 evaluated blocks that a $0.9$ threshold would commit disagrees, against 29\% and 49\% of the other blocks, and such blocks carry less than $0.1\%$ of the conditioning gap. On CoDA, the corresponding shares of $12\%$ and $2\%$ come from one block each, in which a position with round-start confidence above $0.98$ has $T\KL_j$ at least its round-start margin at $T=0.2$ (\cref{tab:predictions}): the chain switches it to its runner-up value, which by \cref{prop:observe}(c) no statistic of the round-start conditionals can exclude. Summed round-start entropy does track the total gap, as part~(a) suggests: the Spearman correlation is at least $0.70$ on LLaDA (H4, supported) and $0.56$ to $0.92$ on CoDA, where one interval reaches below the registered $0.5$ (H4, undetermined).

\begin{figure}[t]
\centering
\includegraphics[width=\columnwidth]{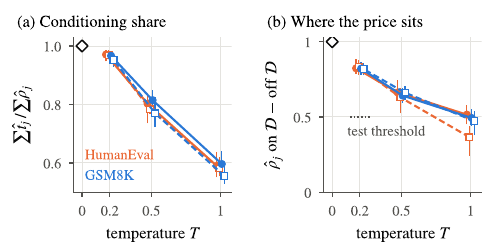}
\caption{The price of exactness on LLaDA 8B for HumanEval (Study~3) and GSM8K (Study~4). Filled circles: $k=4$; open squares: $k=8$; states are weighted by the stratified design, with 95\% problem-bootstrap intervals. (a)~Conditioning share $\sum\hat t_j/\sum\hat\rho_j$ of the price. (b)~Rejection probability $\hat\rho_j$ where the greedy decodings of the block disagree minus that elsewhere; the tests at $T=0.2$ required more than $0.5$ (dotted). Diamonds: greedy limits of \cref{thm:duality}(c,\,d).}
\label{fig:price}
\end{figure}

\paragraph{The price of exactness.} Study~3 runs speculative verification of the round-start drafts end to end (\cref{sec:exp-third}). Under greedy decoding it returned the output of the sequential counterpart in all 20 runs (10 problems, $k\in\{4,8\}$), as \cref{thm:duality}(a) requires, with $1.08$ and $1.64$ verification stages per block against $3$ and $7$: $0.52$ and $0.34$ sequential calls per generated token instead of $1.01$. At $T=0.5$ with nucleus $0.95$, it solved $30.0\%$ and $36.7\%$ of 30 problems against $6.7\%$ and $0\%$ for parallel decoding (E2; \cref{fig:task}c), at $0.54$ and $0.36$ calls per token against $0.26$ and $0.13$. Per step, the conditioning share of the price rose to $0.97$ at $T=0.2$ (E4; \cref{fig:price}a), where the draft was rejected with probability $0.84$ and $0.86$ at positions where the greedy decodings disagree and $0.02$ and $0.03$ elsewhere (E5; \cref{fig:price}b), and $S^\star(Q)$ came within $0.03$ of its greedy limit $|\Dset|+\mathbf{1}[m\notin\Dset]$. All three tests are supported after Holm's correction ($p\le0.0007$; \cref{tab:verdicts-r4}).

\paragraph{A second task family.} Study~4 repeats on GSM8K five of the tests that held on code (\cref{sec:exp-fourth}). The three per-step tests replicate closely (F3--F5, all supported, $p=0.0001$; \cref{tab:tests,fig:price}), and speculative verification again reproduced all 20 greedy sequential outputs, with $1.07$ and $1.42$ stages per block. Each stage is a sequential model call, however, and on our L4 a forward pass over eight rows took $6.4$ times as long as over one: with every stage batched, exact decoding would be only $16\%$ and $7\%$ faster per token than the sequential counterpart, against four- and eightfold for parallel decoding (an estimate; \cref{tab:results-r5}).

\paragraph{What the theory does not decide.} The gaps measure how far parallel decoding moves from its sequential counterpart, not what the move costs. On GSM8K with $k=4$ the greedy decodings disagree as often as on code ($0.16$ against $0.17$ positions per block), yet parallel decoding solved as many problems as the sequential counterpart under greedy decoding and lost $4.2$ points to exact decoding at $T=0.5$, against $20.8$ and $37.5$ with $k=8$ (\cref{fig:task}a,\,c). F1 and F2 are therefore undetermined, and, as the plan prescribes, we claim the task-level losses for code only. By \cref{thm:decomp}(c), conditioning costs reward at first order through $\sum_j\ip{\Pseqb_j-Q_j}{g_j}$, whose sign the gaps do not fix. Post hoc, the greedy outputs of the two decoders differ in text on every problem of both tasks, but of the problems whose correctness changed at $k=4$, two went each way on GSM8K and all nine against parallel decoding on code. Likewise, \cref{cor:interventions} says which gap an intervention can act on, not whether it helps: reconditioning on a draft recovers $8.0$ and $5.0$ points of CoDA's greedy loss but none of LLaDA's. The remaining undetermined tests are H5(i), whose probes failed the registered validity rule in both models, and H6 on LLaDA, which holds for $k=4$ only (\cref{app:results}).

\section{Related Work}
\label{sec:related}

\paragraph{Theory of parallel decoding.} Analyses of masked diffusion bound the error of committing several positions per step by the total correlation or a related dependence measure of the data or of a consistent model, at temperature one or in its greedy limit, and derive schedules from these bounds \citep{li2025convergence,lavenant2025error,chen2025optimal,zhang2026generation,cai2026confidence,fu2025bits,feng2025theoretical,bansal2026walk}; confidence rules come with matching guarantees for coherent joints \citep{wu2025fastdllm,kasa2026fastdllmpp}. All of these concern the coordination gap of a consistent model (\cref{prop:regimes}a); the sequential reference adds the conditioning gap that tempering and inconsistent conditionals \citep{orderagnostic2026,asadov2026marginal} create. For greedy decoding, \citet{fruytier2026pig} use the same reference and learn to predict the mismatch; we show what it controls at every temperature and what it costs.

\paragraph{Exact acceleration.} Speculative sampling \citep{leviathan2023speculative,chen2023speculative} and block verification \citep{sun2025block} make drafting lossless for a separate drafter. For diffusion language models, decoders that draft from the model itself reproduce greedy stepwise decoding \citep{gao2025ssd,wu2025freedave,pan2026trajectory} or the output law \citep{agrawal2026spiffy}, and others retrain the model or add a verifier \citep{fang2026fef,campbell2025selfspeculative,zorel2026tale}. \Cref{thm:duality} gives the expected number of stages exactly, without assuming that positions are accepted independently, shows that no causal single-path sampler with product drafts uses fewer, and prices exactness in terms of the two gaps (\cref{app:related,app:positioning}).

\section{Conclusion and Limitations}
\label{sec:conclusion}

Parallel decoding loses quality in two ways that total correlation does not tell apart: the positions of a call cannot coordinate, and each is sampled from a stale prediction. The second governs the low temperatures at which these models are decoded for accuracy, and it is what exact decoding pays above a floor set by dependence. In practice, effort at low temperature belongs on what each position conditions on and on detecting disagreement, which takes one more model call; joint structure matters near temperature one.

\paragraph{Limitations.} The reference is the sequential counterpart, not the data distribution, so a small gap does not certify a correct output. \Cref{thm:lowT} covers tempering with unique maximizers; nucleus truncation and the ties of reduced-precision logits fall outside it. The evidence covers two models on a code benchmark, where the task-level terms at $T=1$ sit at the pass@1 floor, and one of them on grade-school mathematics; Studies~3 and~4 ran on LLaDA alone, with 8 to 30 problems per cell and one seed. \Cref{thm:duality} is optimal only among causal single-path samplers, which tree-structured verification \citep{pan2026trajectory,agrawal2026spiffy} can beat, and it counts a batched stage as one call.\label{lastmainpage}

\section*{Impact Statement}
This paper analyzes the error of parallel decoding in diffusion language models. Its results may help make such models faster without changing their outputs, which lowers the cost of inference.

\newpage
\appendix
\onecolumn
\let\appendixtable\table \let\endappendixtable\endtable
\renewenvironment{table}[1][]{\appendixtable[!htbp]}{\endappendixtable}
\renewenvironment{table*}[1][]{\appendixtable[!htbp]}{\endappendixtable}
\renewcommand{\topfraction}{0.9}\renewcommand{\bottomfraction}{0.8}
\renewcommand{\textfraction}{0.1}\renewcommand{\floatpagefraction}{0.8}
\section{Proofs}
\label{app:proofs}

Throughout, $\state$ is a state and $\blk=(\blk_1,\dots,\blk_m)=\sched(\state)$ its ordered block. As in \cref{sec:theory}, $\Pseqb\coloneqq\Qseq_\state$ is the sequential block law on $\V^m$, $\Pseqb_j$ its $j$-th marginal, $S\coloneqq\Qsur_\state=\prod_j\Pseqb_j$ the marginal surrogate, $Q_j\coloneqq\qcond_{\blk_j}(\cdot\mid\state)$ the round-start conditionals, $Q\coloneqq\Qpar_\state=\prod_jQ_j$, and $\Kc_j(x_{<j})\coloneqq\qcond_{\blk_j}(\cdot\mid\state\oplus x_{\blk_{<j}})$ the sequential conditionals, so that $\Pseqb(x)=\prod_j\Kc_j(x_{<j})(x_j)$. Logarithms are natural; $\KL(\mu\|\nu)=+\infty$ if $\mu$ is not absolutely continuous with respect to $\nu$; $\TV(\mu,\nu)=1-\sum_v\min\{\mu(v),\nu(v)\}$; and $\hb(t)=-t\log t-(1-t)\log(1-t)$. The schedule rule and the stop rule are deterministic functions of the state; randomness in $\sched$ that is independent of the token values and has the same law under the policies compared can be added to the trajectory and contributes zero divergence to every bound below.

\subsection{Proof of \cref{thm:decomp}}

\textit{(a), Step 1 ($\Gco$ is finite).} If $\Pseqb(x)>0$ then $\Pseqb_j(x_j)\ge \Pseqb(x)>0$ for every $j$, so $S(x)>0$ and $\Pseqb\ll S$. Hence $\KL(\Pseqb\|S)=\E_\Pseqb[\log \Pseqb]-\sum_j\E_{\Pseqb_j}[\log \Pseqb_j]=\sum_j\Ent(\Pseqb_j)-\Ent(\Pseqb)=\TC(\Pseqb)\le\sum_j\Ent(\Pseqb_j)$.

\textit{Step 2 (the identity when $\Pseqb\ll\mu$).} Let $\mu=\prod_j\mu_j$. If $\mu_j(v)=0$, then $\mu(x)=0$ for every $x$ with $x_j=v$, so $\Pseqb(x)=0$ for those $x$ and $\Pseqb_j(v)=0$; hence $\Pseqb_j\ll\mu_j$ for every $j$. For every $x$ with $\Pseqb(x)>0$ all quantities below are finite and
\[
\log\frac{\Pseqb(x)}{\mu(x)}=\log\frac{\Pseqb(x)}{S(x)}+\sum_{j=1}^m\log\frac{\Pseqb_j(x_j)}{\mu_j(x_j)}.
\]
Taking expectations under $\Pseqb$, and using that the $j$-th summand depends on $x$ only through $x_j$, whose law under $\Pseqb$ is $\Pseqb_j$, gives $\KL(\Pseqb\|\mu)=\KL(\Pseqb\|S)+\sum_j\KL(\Pseqb_j\|\mu_j)$.

\textit{Step 3 (the identity when $\Pseqb\not\ll\mu$).} Then $\KL(\Pseqb\|\mu)=\infty$, and there is $x$ with $\Pseqb(x)>0=\mu(x)$, hence $j$ with $\mu_j(x_j)=0<\Pseqb(x)\le \Pseqb_j(x_j)$, so $\KL(\Pseqb_j\|\mu_j)=\infty$. Conversely, if $\KL(\Pseqb_j\|\mu_j)=\infty$ for some $j$, there is $v$ with $\Pseqb_j(v)>0=\mu_j(v)$ and hence $x$ with $x_j=v$, $\Pseqb(x)>0$, $\mu(x)=0$. Both sides are infinite exactly together. Taking $\mu=Q$ gives $\Gtot=\Gco+\Gcn$; the sequential law draws $\blk_1$ from $Q_1$, so $\Pseqb_1=Q_1$ and the $j=1$ term of $\Gcn$ vanishes.

\textit{(b)} Write the trajectory of a policy as $\Gamma=(\state_0,x^1,\state_1,x^2,\dots)$, where $x^t$ are the values committed in round $t$ and $\state_t$ is $\state_{t-1}$ with the block $\sched(\state_{t-1})$ committed to $x^t$; after the stop condition holds, pad $\Gamma$ with a terminal symbol. The block, the next state, and the stop decision are deterministic functions of the past, and every round commits at least one position, so $\Gamma$ has at most $n$ rounds. Under a policy whose block law at $\state'$ is $M_{\state'}$, the conditional law of $x^t$ given the past is $M_{\state_{t-1}}$ before stopping and the terminal point mass after. The chain rule of the Kullback--Leibler divergence gives, for every such policy $\Pi$,
\[
\KL(\Gamma^{\Pseq}\|\Gamma^{\Pi})=\E_{\Pseq}\textstyle\sum_t\KL\big(\Qseq_{\state_{t-1}}\,\|\,M_{\state_{t-1}}\big),
\]
where the sum runs over the rounds before stopping. For a factorized policy, part (a) with $\mu=\mu_{\state_{t-1}}$ turns each term into $\Gco(\state_{t-1})+\sum_j\KL(\Pseqb_{\state_{t-1},j}\|\mu_{\state_{t-1},j})\ge\Gco(\state_{t-1})$, with equality if and only if $\mu_{\state_{t-1}}=\Qsur_{\state_{t-1}}$. The expectation is taken under $\Pseq$, whose law does not depend on $\Pi$, so the minimum over factorized policies is attained exactly when $\mu_{\state'}=\Qsur_{\state'}$ at every state that $\Pseq$ visits with positive probability, which $\Psur$ satisfies, and its value is $\E_{\Pseq}\sum_t\Gco(\state_t)$.

\textit{(c)} Two lemmas give the claim.

\begin{lemma}[Hoeffding components]\label{lem:hoeffding}
Let $\mu=\bigotimes_j\mu_j$ be a product law on $\V^m$ and $f:\V^m\to\mathbb{R}$. For $A\subseteq[m]$ let $f_A(x_A)\coloneqq\sum_{U\subseteq A}(-1)^{|A|-|U|}\,\E_\mu[f(X)\mid X_U=x_U]$. Then $f=\sum_{A\subseteq[m]}f_A$, each $f_A$ depends on $x_A$ only, and $\sum_v\mu_j(v)f_A(x_A)|_{x_j=v}=0$ for every $j\in A$ and every value of $x_{A\setminus\{j\}}$. Consequently, (i) every law $C$ on $\V^m$ with marginals $C_j$ satisfies $\E_Cf=f_\emptyset+\sum_j\ip{C_j-\mu_j}{f_j}+\sum_{|A|\ge2}\E_Cf_A$, and (ii) every product law $\nu=\bigotimes_j\nu_j$ satisfies $\E_\nu f=f_\emptyset+\sum_{A\ne\emptyset}\ip{\bigotimes_{j\in A}(\nu_j-\mu_j)}{f_A}$.
\end{lemma}

\begin{proof}
Write $g_U(x_U)=\E_\mu[f(X)\mid X_U=x_U]$, which integrates $f$ over $x_{[m]\setminus U}$ against $\bigotimes_{j\notin U}\mu_j$. Möbius inversion over the lattice of subsets gives $g_U=\sum_{A\subseteq U}f_A$, and $U=[m]$ gives $f=\sum_Af_A$. For $j\in A$, split the sum defining $f_A$ into pairs $U$ and $U\setminus\{j\}$ with $j\in U$; integrating $x_j$ against $\mu_j$ turns $g_U$ into $g_{U\setminus\{j\}}$ because $\mu$ is a product, and the two terms of each pair carry opposite signs. (i) For $A=\{j\}$, $\E_Cf_j=\ip{C_j}{f_j}=\ip{C_j-\mu_j}{f_j}$ since $\ip{\mu_j}{f_j}=0$. (ii) $\E_\nu f_A=\ip{\bigotimes_{j\in A}\nu_j}{f_A}$; expanding $\nu_j=(\nu_j-\mu_j)+\mu_j$ in every factor, each term with a factor $\mu_j$ vanishes by the mean-zero property.
\end{proof}

\begin{lemma}[Performance difference]\label{lem:pdl}
Let $\Pi$ and $\Pi'$ share $\sched$ and the stop rule, with block laws $M_{\state'}$ and $M'_{\state'}$. Then $R(\Pi)-R(\Pi')=\E_{\Pi'}\sum_t\big[\E_{M_{\state_t}}f^\Pi_{\state_t}-\E_{M'_{\state_t}}f^\Pi_{\state_t}\big]$, where the sum runs over the rounds of $\Pi'$ before it stops.
\end{lemma}

\begin{proof}
Let $\state_0,\dots,\state_\theta$ be a trajectory of $\Pi'$, with $\theta\le n$ the round at which it stops and $r$ its reward, so $V^\Pi(\state_\theta)=r$. Telescoping, $V^\Pi(\state_0)-r=\sum_{t<\theta}[V^\Pi(\state_t)-V^\Pi(\state_{t+1})]$. Given the past, $\state_{t+1}=\state_t\oplus x_\blk$ with $x\sim M'_{\state_t}$, so $\E[V^\Pi(\state_{t+1})\mid\state_t]=\E_{M'_{\state_t}}f^\Pi_{\state_t}$, while $V^\Pi(\state_t)=\E_{M_{\state_t}}f^\Pi_{\state_t}$ by the definition of $V^\Pi$ at a state where $\Pi$ does not stop. Taking expectations under $\Pi'$ and using $V^\Pi(\state_0)=R(\Pi)$ and $\E_{\Pi'}r=R(\Pi')$ gives the claim; $\Pi$ and $\Pi'$ stop at the same states because they share the stop rule.
\end{proof}

\cref{lem:pdl} with $\Pi=\Pseq$ and $\Pi'=\Psur$ gives $\Dco=\E_{\Psur}\sum_t[\E_{\Qseq_{\state_t}}f-\E_{\Qsur_{\state_t}}f]$ with $f=f^{\Pseq}_{\state_t}$. At a fixed state, decompose $f$ with respect to $\mu=S=\prod_j\Pseqb_j$, whose factors are the marginals of $\Pseqb$. \Cref{lem:hoeffding}(i) with $C=\Pseqb$ gives $\E_\Pseqb f=f_\emptyset+\sum_{|A|\ge2}\E_\Pseqb f_A$, and $\E_Sf=f_\emptyset$, so the term of the round is $c^{\mathrm{co}}(\state)$. Likewise, \cref{lem:pdl} with $\Pi=\Psur$ and $\Pi'=\Ppar$ and \cref{lem:hoeffding}(ii) with $\mu=S$ and $\nu=Q$ give $\E_Sg-\E_Qg=-\sum_{A\ne\emptyset}\ip{\bigotimes_{j\in A}(Q_j-\Pseqb_j)}{g_A}$ for $g=f^{\Psur}_\state$; the terms with $|A|=1$ are $\ip{\Pseqb_j-Q_j}{g_j}$, so the term of the round is $c^{\mathrm{cn}}(\state)$.

\textit{(d)} In the proof of (c), the lower-order components have the same expectation under $\Pseqb$ and $S$, so $c^{\mathrm{co}}(\state)=\E_\Pseqb f_{\ge2}-\E_Sf_{\ge2}=\E_\Pseqb f-\E_Sf$. Since $|\E_\alpha g-\E_\beta g|\le\osc(g)\,\TV(\alpha,\beta)$ and $\osc f\le1$, $|c^{\mathrm{co}}(\state)|\le\min\{1,\osc f_{\ge2}\}\TV(\Pseqb,S)$. For the other two bounds, the output is a function of the trajectory, so for $r$ with values in $[0,1]$, $|\Dco|\le\TV(\Gamma^{\Pseq},\Gamma^{\Psur})\le(\KL(\Gamma^{\Pseq}\|\Gamma^{\Psur})/2)^{1/2}$ by Pinsker's inequality, and part (b) evaluates the divergence. For $\Dcn$, the chain rule under $\Psur$ gives $\KL(\Gamma^{\Psur}\|\Gamma^{\Ppar})=\E_{\Psur}\sum_t\KL(\Qsur_{\state_t}\|\Qpar_{\state_t})$, and the divergence between two product laws is the sum of the divergences of their factors, $\KL(\Qsur_{\state}\|\Qpar_{\state})=\sum_j\KL(\Pseqb_{\state,j}\|Q_{\state,j})=\Gcn(\state)$. \hfill$\square$

\subsection{Proof of \cref{cor:interventions}}

\textit{(a)} is \cref{thm:decomp}(b). \textit{(b)} The identity is \cref{lem:hoeffding}(i) with $\mu=\Qsur_\state$ and the coupling $C$, whose marginals are $C_j=Q_j$, together with $\E_{\Qsur_\state}f=f_\emptyset$. Marginalizing a block to its $j$-th coordinate is a deterministic map, so for every coupling $c$ of the round-start conditionals, $\KL(\Pseqb\|c)\ge\KL(\Pseqb_j\|c_j)=\KL(\Pseqb_j\|Q_j)$ for every $j$; the chain rule of the proof of \cref{thm:decomp}(b) sums these bounds over rounds. Under the greedy transform every $Q_j$ is a point mass, and the only coupling of point masses is their product, so the block law of every coupling policy equals $\Qpar$ at every state. \hfill$\square$

\subsection{Proof of \cref{prop:regimes} and an example}

\textit{(a)} With $\tr$ the identity, $\qcond=\pcond$. By consistency, $\pcond_{\blk_j}(\cdot\mid\state\oplus x_{\blk_{<j}})=\pi(X_{\blk_j}=\cdot\mid x_{\Obs(\state)},x_{\blk_{<j}})$ for every prefix of positive probability, so by the chain rule $\Pseqb(x)=\pi(x_\blk\mid x_{\Obs(\state)})$. Its $j$-th marginal is $\pi(X_{\blk_j}=\cdot\mid x_{\Obs(\state)})=Q_j$, so every term of $\Gcn(\state)$ vanishes and $\Gtot(\state)=\Gco(\state)=\TC_\pi(X_\blk\mid x_{\Obs(\state)})$. If the model is consistent at every state, each round of $\Pseq$ draws the block from $\pi$ given the committed values, and each call of $\Pada$ draws one position from $\pi$ given the committed values, whichever position the selection rule picks; by induction over rounds, both fill all $n$ positions with a draw from $\pi$ given the prompt. Every state has $\Qsur_\state=\bigotimes_jQ_j=\Qpar_\state$, so $\Psur$ and $\Ppar$ have the same transition kernels. Hence $\Dsch=\Dcn=0$.

\textit{(b)} With the greedy transform every step of the sequential law is deterministic, so $\Pseqb=\delta_{x^\star}$, its marginals are $\delta_{x^\star_j}$, $S=\Pseqb$, and $\TC(\Pseqb)=0$. Since $\Qsur_{\state'}=\Qseq_{\state'}$ at every state, $\Psur$ and $\Pseq$ have the same transition kernels and therefore the same trajectory and output laws. $Q=\delta_{y^\star}$, so $\Gcn(\state)=\sum_j\KL(\delta_{x^\star_j}\|\delta_{y^\star_j})$, which is $0$ if $x^\star=y^\star$ and $+\infty$ otherwise. \hfill$\square$

\begin{example}[Consistent model, tempered sampling]\label{ex:tempered}
Let two binary positions have the joint law $\pi(0,0)=\tfrac12$, $\pi(0,1)=0$, $\pi(1,0)=\pi(1,1)=\tfrac14$, and let the model's conditionals be those of $\pi$. With $\tr_{1/2}$ and order $(1,2)$, the round-start conditional of position 2 is $(0.9,0.1)$ while its sequential marginal is $(0.75,0.25)$. Then $\Gco=0.2158$, $\Gcn=0.0923$, and $\Gtot=0.3081$ nats; at $T=1$ the same model has $\Gcn=0$ and $\Gtot=\Gco=0.2158$ nats.
\end{example}

\textit{Computation.} The marginals of $\pi$ are $(\tfrac12,\tfrac12)$ and $(\tfrac34,\tfrac14)$, and its conditionals are $X_2\mid X_1{=}0\sim(1,0)$ and $X_2\mid X_1{=}1\sim(\tfrac12,\tfrac12)$. Tempering at $T=\tfrac12$ squares and renormalizes: $Q_1=(\tfrac12,\tfrac12)$ and $Q_2\propto(\tfrac9{16},\tfrac1{16})$, that is $(0.9,0.1)$. The sequential law draws $X_1\sim(\tfrac12,\tfrac12)$ and then $X_2$ from $(1,0)$ or $(\tfrac12,\tfrac12)$, both unchanged by tempering, so $\Pseqb=\pi$ and $\Pseqb_2=(\tfrac34,\tfrac14)$. Then $\Gco=\TC(\pi)=\Ent(\tfrac34,\tfrac14)-\tfrac12\log2=0.2158$, $\Gcn=\tfrac34\log\tfrac{0.75}{0.9}+\tfrac14\log\tfrac{0.25}{0.1}=0.0923$, and direct evaluation of $\KL(\Pseqb\|Q_1\otimes Q_2)$ gives $0.3081$. At $T=1$, $Q_2=(\tfrac34,\tfrac14)=\Pseqb_2$. (The test suite reproduces these numbers.)

\subsection{Tempered tails and the greedy chain}

\begin{lemma}[Tails]\label{lem:tails}
Let $\pcond$ have a unique maximizer $v^\star$ and top-two log-margin $\delta(\pcond)>0$, and let $T>0$.
(i) $\tr_T(\pcond)(v^\star)=1/(1+\varepsilon_T(\pcond))$, and for every $v$, $\log\big(1/\tr_T(\pcond)(v)\big)=\tfrac1T\log\big(\pcond(v^\star)/\pcond(v)\big)+\log(1+\varepsilon_T(\pcond))$.
(ii) $\varepsilon_T(\pcond)\le(|\V|-1)e^{-\delta(\pcond)/T}$, and for $T\le1$, $\varepsilon_T(\pcond)\le e^{-\delta(\pcond)(1/T-1)}\varepsilon_1(\pcond)$ and $\varepsilon_T(\pcond)\le\varepsilon_1(\pcond)^{1/T}$.
\end{lemma}

\begin{proof}
(i) $\tr_T(\pcond)(v)=\pcond(v)^{1/T}/Z$ with $Z=\sum_u\pcond(u)^{1/T}=\pcond(v^\star)^{1/T}(1+\varepsilon_T(\pcond))$. (ii) Let $r_v=\pcond(v)/\pcond(v^\star)\le e^{-\delta}$ for $v\ne v^\star$. Each $r_v^{1/T}\le e^{-\delta/T}$, which gives the first bound. For $T\le1$, $\sum_vr_v^{1/T}=\sum_vr_v\,r_v^{1/T-1}\le e^{-\delta(1/T-1)}\sum_vr_v$, and, with $R=\sum_{v\ne v^\star}r_v$, $\sum_v(r_v/R)^{1/T}\le\sum_vr_v/R=1$ because every $r_v/R\le1$, so $\sum_vr_v^{1/T}\le R^{1/T}$.
\end{proof}

\begin{lemma}[Greedy chain]\label{lem:chain}
Let $\tr=\tr_T$, assume the conditionals of the greedy chain have unique maximizers, and write $\varepsilon_i\coloneqq\varepsilon_T\big(\pcond_{\blk_i}(\cdot\mid\state\oplus x^\star_{\blk_{<i}})\big)$. Then $\Pseqb(X_{\le j}=x^\star_{\le j})=\prod_{i\le j}(1+\varepsilon_i)^{-1}\ge1-\sum_{i\le j}\varepsilon_i$. In particular $\Pseqb_j(x^\star_j)\ge1-\ctail_T(\state)$ for every $j$, and $\Pseqb(X\ne x^\star)\le\ctail_T(\state)$.
\end{lemma}

\begin{proof}
By the chain rule, $\Pseqb(X_{\le j}=x^\star_{\le j})=\prod_{i\le j}\Kc_i(x^\star_{<i})(x^\star_i)=\prod_{i\le j}\tr_T\big(\pcond_{\blk_i}(\cdot\mid\state\oplus x^\star_{\blk_{<i}})\big)(x^\star_i)$, and \cref{lem:tails}(i) evaluates each factor. Since $(1+\varepsilon)^{-1}\ge1-\varepsilon$, the product is at least $\prod_i(1-\varepsilon_i)\ge1-\sum_i\varepsilon_i$ when every $\varepsilon_i\le1$ (Weierstrass's product inequality); otherwise the bound is trivial. Finally $\Pseqb_j(x^\star_j)\ge\Pseqb(X_{\le j}=x^\star_{\le j})$.
\end{proof}

\subsection{Proof of \cref{thm:lowT}}

Write $\pcond^0_j\coloneqq\pcond_{\blk_j}(\cdot\mid\state)$, $\varepsilon^0_j\coloneqq\varepsilon_T(\pcond^0_j)\le\rtail$, and $a_j\coloneqq \Pseqb_j(x^\star_j)\ge1-\ctail\ge\tfrac12$ (\cref{lem:chain}). By \cref{lem:tails}(i), for every $v$,
\begin{equation}\label{eq:logQ}
T\log\frac1{Q_j(v)}=\log\frac{\pcond^0_j(y^\star_j)}{\pcond^0_j(v)}+T\log(1+\varepsilon^0_j),
\end{equation}
and the first term lies in $[0,L]$.

\textit{(a)} A law with mass $1-t$ on one value has entropy at most $\hb(t)+t\log(|\V|-1)$, by grouping the other values, and $t\mapsto\hb(t)+t\log(|\V|-1)$ is nondecreasing on $[0,1-1/|\V|]\supseteq[0,\tfrac12]$. Since $1-a_j\le\ctail\le\tfrac12$, $\Ent(\Pseqb_j)\le\hb(\ctail)+\ctail\log(|\V|-1)$ for every $j$. Moreover $\TC(\Pseqb)=\sum_j\Ent(\Pseqb_j)-\Ent(\Pseqb)\le\sum_j\Ent(\Pseqb_j)-\max_j\Ent(\Pseqb_j)$, because the entropy of a vector is at least the entropy of each coordinate, and the right side is a sum of $m-1$ entropies.

\textit{(b)} Let $j\in\Dset(\state)$ and $\beta_j\coloneqq Q_j(x^\star_j)$. The data processing inequality for the indicator of $x^\star_j$ gives
\[
\KL(\Pseqb_j\|Q_j)\ge a_j\log\frac{a_j}{\beta_j}+(1-a_j)\log\frac{1-a_j}{1-\beta_j}\ge a_j\log\frac1{\beta_j}-\hb(a_j),
\]
because $(1-a_j)\log\frac1{1-\beta_j}\ge0$. By \cref{eq:logQ} with $v=x^\star_j$, $T\log(1/\beta_j)\ge\dfc_j$. Since $\hb(a_j)=\hb(1-a_j)\le\hb(\ctail)$, $T\KL(\Pseqb_j\|Q_j)\ge(1-\ctail)\dfc_j-T\hb(\ctail)$. For the upper bound, $\KL(\Pseqb_j\|Q_j)=\sum_v \Pseqb_j(v)\log(1/Q_j(v))-\Ent(\Pseqb_j)\le\sum_v \Pseqb_j(v)\log(1/Q_j(v))$. By \cref{eq:logQ}, $T$ times the right side equals $T\log(1+\varepsilon^0_j)+\sum_v \Pseqb_j(v)\log(\pcond^0_j(y^\star_j)/\pcond^0_j(v))$. In the sum, $v=x^\star_j$ contributes $a_j\dfc_j\le\dfc_j$, $v=y^\star_j$ contributes $0$, and the remaining values carry mass at most $1-a_j\le\ctail$ and contribute at most $\ctail L$. With $\log(1+\varepsilon)\le\varepsilon$, $T\KL(\Pseqb_j\|Q_j)\le\dfc_j+\ctail L+T\rtail$.

\textit{(c)} If $j\notin\Dset(\state)$, then $x^\star_j=y^\star_j$, and the same expansion gives $T\KL(\Pseqb_j\|Q_j)\le T\log(1+\varepsilon^0_j)+(1-a_j)L\le T\rtail+\ctail L$.

\textit{Consequences.} Let $\delta>0$ be the smallest top-two log-margin among the $2m$ conditionals in \cref{def:chain}. By \cref{lem:tails}(ii), $\ctail\le m(|\V|-1)e^{-\delta/T}$ and $\rtail\le(|\V|-1)e^{-\delta/T}$, and $\hb(\ctail)\le\ctail\log(e/\ctail)$. If $\Dset(\state)=\emptyset$, parts (a) and (c) give $\Gtot_T(\state)\le(m-1)[\hb(\ctail)+\ctail\log(|\V|-1)+\rtail+\ctail L/T]$, which is $O\big((1/T+\log|\V|+L/T)\,e^{-\delta/T}\big)$; the $j=1$ term of $\Gcn$ is zero. If $\Dset(\state)\ne\emptyset$, summing (b) over $j\in\Dset(\state)$ and (c) over the other $j$ gives $|T\Gcn_T(\state)-\slope(\state)|\le\ctail\slope(\state)+mT\hb(\ctail)+m(\ctail L+T\rtail)\to0$, and $\Gco_T/\Gtot_T\le\Gco_T/\Gcn_T\le T(m-1)[\hb(\ctail)+\ctail\log(|\V|-1)]/\big((1-\ctail)\slope-mT\hb(\ctail)\big)$, which vanishes exponentially. \hfill$\square$

\subsection{Proof of \cref{cor:task}}

Write $R_T(\Pi)$ for the expected reward under $\tr_T$ and $R_0(\Pi)$ for that under the greedy transform, under which every policy is deterministic with output $o(\Pi)$. Because $\sched$ does not depend on $T$, a policy run under $\tr_T$ follows the states of its greedy trajectory until the first round in which the drawn block differs from the greedy block; a union bound over the rounds of the greedy trajectory gives $\Prob_T(\text{output}\ne o(\Pi))\le\sum_td_\Pi(\state_t)$, where $d_\Pi(\state')$ is the probability that the round at $\state'$ does not draw the greedy block. For $r$ with values in $[0,1]$, $|R_T(\Pi)-R_0(\Pi)|\le\Prob_T(\text{output}\ne o(\Pi))$. By \cref{lem:chain}, $d_{\Pseq}(\state')\le\ctail_T(\state')$ and
$d_{\Psur}(\state')=1-\prod_j\Pseqb_{\state',j}(x^\star_j)\le\sum_j\sum_{i\le j}\varepsilon_i\le m\,\ctail_T(\state')$; by \cref{lem:tails}(i), $d_{\Ppar}(g)=1-\prod_j(1+\varepsilon_T(\pcond_{\blk_j}(\cdot\mid g)))^{-1}\le m\,\rtail_T(g)$. $\Pseq$ and $\Psur$ coincide under the greedy transform (\cref{prop:regimes}b), so they share the greedy trajectory $(\state^\star_t)$ and $R_0(\Pseq)=R_0(\Psur)$. Hence $\Dco(T)=[R_T(\Pseq)-R_0(\Pseq)]-[R_T(\Psur)-R_0(\Psur)]$ and $\Dcn(T)-\Dcn(0)=[R_T(\Psur)-R_0(\Psur)]-[R_T(\Ppar)-R_0(\Ppar)]$, which gives the two bounds with $m\le k$, each sum running over the rounds of its own greedy trajectory. There are at most $n$ rounds, so \cref{lem:tails}(ii) makes both bounds vanish exponentially. \hfill$\square$

\subsection{Proof of \cref{prop:observe}}

\textit{(a)} The first inequality is the one in the proof of \cref{thm:lowT}(a). For the second, $\Ent(\Pseqb_j)\le\Ent(Q_j)+|\Ent(\Pseqb_j)-\Ent(Q_j)|$, and $|\Ent(\mu)-\Ent(\nu)|\le t\log(|\V|-1)+\hb(t)$ for $t=\TV(\mu,\nu)\le1-1/|\V|$ \citep{audenaert2007}; Pinsker's inequality gives $t_j\le(\KL(\Pseqb_j\|Q_j)/2)^{1/2}$.

\textit{(b)} Let $\pi$ be the joint law that the conditionals at the states extending $\state$ by values of $\blk$ come from, write $\pi(\cdot)$ for $\pi(\cdot\mid x_{\Obs(\state)})$, and let $A_j=\{X_{\blk_i}=y^\star_i\text{ for all }i\le j\}$. The confidence assumption says $\pi(X_{\blk_i}\ne y^\star_i)\le\epsilon$, so $\pi(A_j)\ge1-j\epsilon>0$. Suppose $x^\star_{<j}=y^\star_{<j}$; then the chain conditional at $j$ is $\pi(X_{\blk_j}=\cdot\mid A_{j-1})$. For $v\ne y^\star_j$, $\pi(A_{j-1},X_{\blk_j}=v)\le\pi(X_{\blk_j}=v)\le\epsilon<1-j\epsilon\le\pi(A_j)$, because $(j+1)\epsilon<1$. Dividing by $\pi(A_{j-1})$ shows that $y^\star_j$ is the unique maximizer of the chain conditional, so $x^\star_j=y^\star_j$, and by induction $\Dset(\state)=\emptyset$. The untempered tail of the chain conditional is $\varepsilon_1=\sum_{v\ne y^\star_j}\pi(A_{j-1},X_{\blk_j}=v)/\pi(A_j)=(\pi(A_{j-1})-\pi(A_j))/\pi(A_j)\le\epsilon/(1-j\epsilon)$, since $\pi(A_{j-1})-\pi(A_j)\le\pi(X_{\blk_j}\ne y^\star_j)$; \cref{lem:tails}(ii) gives $\varepsilon_T\le(\epsilon/(1-j\epsilon))^{1/T}$ for $T\le1$, and summing over $j$ bounds $\ctail_T(\state)$. With $\Dset(\state)=\emptyset$, \cref{thm:lowT} gives the exponential decay. At $T=1$, \cref{prop:regimes}(a) gives $\Gcn(\state)=0$ and $\Pseqb_j=Q_j$; since $Q_j(y^\star_j)\ge1-\epsilon$ and $\epsilon<\tfrac12$, the argument of \cref{thm:lowT}(a) gives $\Gco(\state)\le(m-1)[\hb(\epsilon)+\epsilon\log(|\V|-1)]$.

\textit{(c)} Let $v\ne y^\star_2$ be any value; then $\pcond_{\blk_2}(v\mid\state)\le\epsilon$, and if $\pcond_{\blk_2}(v\mid\state)=0$ the divergences below are infinite and the bounds hold trivially. In the first model, the conditional of every $\blk_j$ at every state $\state\oplus x_{\blk_{<j}}$ equals its round-start conditional. Then $\Kc_j\equiv Q_j$, $\Pseqb=Q$, and $\Gcn_T(\state)=0$ for every $T$. The second model agrees with the first except that the conditional of $\blk_2$ at every state $\state\oplus x_{\blk_1}$ is $\delta_v$. Then $x^\star_2=v\ne y^\star_2$ and $x^\star_j=y^\star_j$ for $j\ne2$, so $\Dset(\state)=\{2\}$. Tempering leaves $\delta_v$ unchanged, so $\Pseqb_2=\delta_v$ and, by \cref{lem:tails}(i), $\Gcn_T(\state)\ge\KL(\delta_v\|Q_2)=\log(1/Q_2(v))\ge\frac1T\log\frac{\pcond_{\blk_2}(y^\star_2\mid\state)}{\pcond_{\blk_2}(v\mid\state)}\ge\frac1T\log\frac{1-\epsilon}{\epsilon}$. Both models have the same round-start conditionals at $\state$, so every function of these conditionals takes the same value under both. If full support is required, replace $\delta_v$ by $(1-\xi)\delta_v+\xi\,\mathrm{Unif}(\V)$ with $\xi<\tfrac12$: the disagreement set is unchanged, and \cref{thm:lowT}(b) gives $T\Gcn_T(\state)\to\dfc_2\ge\log((1-\epsilon)/\epsilon)$. \hfill$\square$

\subsection{Proof of \cref{thm:duality}}

\begin{lemma}[Speculative sampling; \citealp{leviathan2023speculative,chen2023speculative}]\label{lem:spec}
Let $D'$ and $K'$ be laws on $\V$, $Y\sim D'$, $U\sim\mathrm{Unif}[0,1]$, and $Z\sim(K'-D')_+/\|(K'-D')_+\|_1$ (any law if $K'=D'$), all independent. The variable $X=Y$ if $U\le K'(Y)/D'(Y)$ and $X=Z$ otherwise has law $K'$, and $Y$ is rejected with probability $\TV(D',K')$.
\end{lemma}

\begin{proof}
$\Prob(X=v,\text{accept})=D'(v)\min\{1,K'(v)/D'(v)\}=\min\{D'(v),K'(v)\}$. Hence
\[
\Prob(\text{reject})=1-\textstyle\sum_v\min\{D'(v),K'(v)\}=\TV(D',K')=\|(K'-D')_+\|_1
\]
and $\Prob(X=v,\text{reject})=(K'(v)-D'(v))_+$. Since $\min\{D',K'\}+(K'-D')_+=K'$, $X\sim K'$.
\end{proof}

Throughout the proof, $D_1\coloneqq Q_1$, so that position 1 is always accepted, and the state $\state\oplus x_{\blk_{<l}}$ is written $c_l$; $c_1=\state$ is evaluated by the round-start pass.

\textit{(a)} Say that position $l$ is \emph{examined} when the scan of some stage reaches it. Every position is examined exactly once: stage 1 starts at position 1, a stage that rejects at $l$ is followed by a stage that starts at $l+1$, and a stage without rejection examines all remaining positions. Suppose $l$ is examined in a stage that started at $i\le l$. The committed prefix is then $x_{<l}=(x_{<i},y_{i:l-1})$, the target is $\Kc_l(x_{<l})$, and the draft $y_l$ was drawn from $D_l$ at the start of the stage, independently of $x_{<i}$, of $y_{i:l-1}$, and of the uniform variables used at positions $i,\dots,l-1$. Conditionally on the history up to this moment, \cref{lem:spec} applies with $D'=D_l$ and $K'=\Kc_l(x_{<l})$: the committed value $x_l$ has law $\Kc_l(x_{<l})$, and $l$ is rejected with probability $\TV(D_l,\Kc_l(x_{<l}))$. Committed values never change, so by induction over $l$ the returned block has law $\prod_l\Kc_l(x_{<l})(x_l)=\Pseqb(x)$, for every transform, and the prefix $x_{<l}$ at the moment $l$ is examined has the law of $X_{<l}$ under $\Pseqb$. Let $R$ be the number of rejections. Then $\E R=\sum_{l=2}^m\rho_l(D)$. Every stage ends with a rejection or with the completion of the block and contains at most one rejection; the last stage ends with a rejection exactly when position $m$ is rejected. Hence $S=R+\mathbf{1}[m\text{ accepted}]$ and $\E S=\sum_{l=2}^m\rho_l(D)+1-\rho_m(D)=S^\star(D)$. Position 1 is accepted in stage 1, so stage 1 commits at least two positions and every later stage at least one, and $S\le m-1$.

\textit{(b), positive temperature.} Fix a causal single-path sampler that drafts from $D$ and is exact. In stage $s$ it evaluates the states along a draft $y^{(s)}$ from its committed prefix $x_{<i_s}$, that is, $c_{i_s}$ and the states $(x_{<i_s},y^{(s)}_{i_s:l-1})$ for $l>i_s$. On a run with output $x$, let $\tau(l)$ be the first stage in which $c_l$ is evaluated, for $l=2,\dots,m$; it exists because $x_l$ is committed only after $c_l$ is evaluated.

\emph{$\tau$ is nondecreasing.} Let $s=\tau(l+1)$. If $i_s\le l$, the path of stage $s$ contains $c_{l+1}$ and therefore its prefix $c_l$, so $\tau(l)\le s$. If $i_s=l+1$, then $c_{l+1}$ is the committed prefix at the start of stage $s$, so $x_l$ was committed before stage $s$, which required $c_l$ to be evaluated before stage $s$, and $\tau(l)<s$.

\emph{Each increase of $\tau$ at a position $l<m$ is forced by a mismatch.} If $\tau(l+1)=\tau(l)=s$, the path of stage $s$ contains $c_l$ and $c_{l+1}=(c_l,x_l)$; the state that follows $c_l$ on the path is $(c_l,y^{(s)}_l)$, so $y^{(s)}_l=x_l$. Writing $M_l=\mathbf{1}[y^{(\tau(l))}_l\ne x_l]$, the stages $\tau(2)\le\dots\le\tau(m)$ take at least $1+\sum_{l=2}^{m-1}M_l$ distinct values, so $S\ge1+\sum_{l=2}^{m-1}M_l$.

\emph{Each mismatch has probability at least $\rho_l(D)$.} By causality, the values $x_{<l}$ and the stages in which they are committed depend on the drafts only through their values at positions below $l$, and so does the event $\{\tau(l)=s\}$, which asks whether $c_l$ was evaluated before stage $s$ and whether the path of stage $s$ reaches $c_l$. The draft $y^{(s)}_l$ is drawn from $D_l$ independently of these positions and of all earlier stages, so it is independent of $(x_{<l},\mathbf{1}[\tau(l)=s])$. Let $L_s$ be the conditional law of $x_l$ given $x_{<l}$ and $\tau(l)=s$. The coupling inequality $\Prob(Y=X)\le1-\TV(\mathrm{law}(Y),\mathrm{law}(X))$, applied conditionally on $x_{<l}$ and $\tau(l)=s$, and the convexity of total variation give
\[
\Prob(M_l=1\mid x_{<l})\ge\textstyle\sum_s\Prob(\tau(l)=s\mid x_{<l})\,\TV(D_l,L_s)\ge\TV\big(D_l,\textstyle\sum_s\Prob(\tau(l)=s\mid x_{<l})L_s\big)=\TV(D_l,\Kc_l(x_{<l})),
\]
where the last equality is exactness: the conditional law of $x_l$ given $x_{<l}$ is $\Kc_l(x_{<l})$. Averaging over $x_{<l}\sim \Pseqb$ gives $\Prob(M_l=1)\ge\rho_l(D)$ and hence $\E S\ge S^\star(D)$.

\textit{(b), every single-path sampler.} Stage 1 drafts $y_{2:m}\sim\bigotimes_{l\ge2}D_l$ independently of $x_1$ and evaluates the states $(x_1,y_{2:l-1})$. If it commits the whole block, it commits every $x_l$ only after evaluating $c_l=(x_1,x_{2:l-1})$, so $x_{2:l-1}=y_{2:l-1}$ for every $l\le m$, that is, $x_{2:m-1}=y_{2:m-1}$. Given $x_1$, exactness makes $x_{2:m-1}$ a draw from $\Pseqb(X_{2:m-1}\in\cdot\mid x_1)$, and the coupling inequality gives $\Prob(S=1\mid x_1)\le\Prob(x_{2:m-1}=y_{2:m-1}\mid x_1)\le1-\TV\big(\bigotimes_{l=2}^{m-1}D_l,\Pseqb(X_{2:m-1}\in\cdot\mid x_1)\big)$. Hence $\E S\ge1+\Prob(S\ge2)$ is at least the stated bound. For $m=3$ the total variation is $\TV(D_2,\Kc_2(x_1))$, whose mean is $\rho_2(D)=S^\star(D)-1$; no causality is used.

\textit{(b), greedy transform.} The output is the greedy chain $x^\star$ and every draft is $y^\star$. A stage with committed prefix $x^\star_{<i}$ evaluates $c_i$ and then $c_l$ for $l>i$ only while $y^\star_{i:l-1}=x^\star_{i:l-1}$, that is, up to and including $c_d$ for the first $d\ge i$ in $\Dset(\state)$, and never $c_{d+1}$. Every $c_l$ must be evaluated, so each $d\in\Dset(\state)$ with $d<m$ starts a new stage, and $S\ge1+|\Dset(\state)\cap[2,m-1]|=|\Dset(\state)|+\mathbf{1}[m\notin\Dset(\state)]$, since $1\notin\Dset(\state)$. Speculative verification accepts $l$ if $y^\star_l=x^\star_l$ and rejects and corrects it otherwise, so it attains the bound; causality is not needed because nothing is random.

\textit{(c)} By convexity of total variation and $\E_{X\sim \Pseqb}\Kc_j(X_{<j})=\Pseqb_j$, $\rho_j(Q)\ge\TV(Q_j,\Pseqb_j)=t_j$. For every law $D_j$, the triangle inequality and the same convexity give $\kappa_j\le\E\TV(\Kc_j,D_j)+\TV(D_j,\Pseqb_j)\le2\E\TV(\Kc_j,D_j)=2\rho_j(D)$, where $\Kc_j=\Kc_j(X_{<j})$. Finally $\TV(Q_j,\Kc_j)\le\TV(Q_j,\Pseqb_j)+\TV(\Pseqb_j,\Kc_j)$ gives $\rho_j(Q)\le t_j+\kappa_j$.

\textit{(d)} Pinsker's inequality gives the bound on $t_j$. Pinsker's and Jensen's inequalities give
\[
\kappa_j\le\big(\tfrac12\E\KL(\Kc_j(X_{<j})\|\Pseqb_j)\big)^{1/2}=(I_j/2)^{1/2},
\]
and the chain rule of entropy gives $\sum_{j}I_j=\sum_j[\Ent(X_j)-\Ent(X_j\mid X_{<j})]=\TC(\Pseqb)$. Let $c=1-1/|\V|$ and $f(t)=t\log(|\V|-1)+\hb(t)$, which is concave and nondecreasing on $[0,c]$ with $f(c)=\log|\V|$. The continuity bound $|\Ent(\mu)-\Ent(\nu)|\le f(\min\{\TV(\mu,\nu),c\})$ \citep{audenaert2007} and Jensen's inequality for the concave nondecreasing map $t\mapsto f(\min\{t,c\})$ give $I_j=\E[\Ent(\Pseqb_j)-\Ent(\Kc_j(X_{<j}))]\le f(\min\{\kappa_j,c\})$. For the limit, \cref{lem:chain} gives $\Prob(X\ne x^\star)\le\ctail_T(\state)\to0$, so $\Pseqb_j\to\delta_{x^\star_j}$, $\Kc_j(x^\star_{<j})\to\delta_{x^\star_j}$, and $Q_j\to\delta_{y^\star_j}$. Hence $t_j\to\mathbf{1}[x^\star_j\ne y^\star_j]$ and $\kappa_j\le\Prob(X_{<j}\ne x^\star_{<j})+\TV(\Kc_j(x^\star_{<j}),\Pseqb_j)\to0$. \hfill$\square$

\paragraph{Cost per stage.} A stage that starts at position $i$ evaluates the sequential conditionals at $m-i+1$ states, except that stage 1 reuses the round-start pass for position 1; all evaluations of a stage are independent and can be batched. Speculative verification therefore uses at most $(m-1)S$ evaluations in $S\le m-1$ sequential stages, against $m-1$ evaluations in $m-1$ stages for the sequential counterpart.

\begin{corollary}[Total-variation dichotomy beyond tempering]\label{cor:tv}
Let $(\tr_T)_{T>0}$ be transforms such that $\tr_T(\pcond)\to\delta_{v^\star}$ as $T\to0$ for every law $\pcond$ with unique maximizer $v^\star$, for example tempering followed by nucleus or top-$k$ truncation. If the conditionals of the greedy chain and the round-start conditionals at $\state$ have unique maximizers, then as $T\to0$, $t_j\to\mathbf{1}[j\in\Dset(\state)]$, $\kappa_j\to0$, $\rho_j(Q)\to\mathbf{1}[j\in\Dset(\state)]$, and $S^\star(Q)\to|\Dset(\state)|+\mathbf{1}[m\notin\Dset(\state)]$.
\end{corollary}

\begin{proof}
The chain rule gives $\Pseqb(x^\star)=\prod_j\tr_T(\pcond_{\blk_j}(\cdot\mid\state\oplus x^\star_{\blk_{<j}}))(x^\star_j)\to1$, and $Q_j\to\delta_{y^\star_j}$. The argument of the limit in part (d) uses only these two facts, and $\rho_j(Q)$ lies between $t_j$ and $t_j+\kappa_j$ by part (c).
\end{proof}

\subsection{Non-causal verification}
\label{app:noncausal}

Part (b) of \cref{thm:duality} restricts attention to causal samplers, and the restriction matters at positive temperature. Block verification \citep{sun2025block} decides whether to accept a position after looking at the likelihood ratios of the later positions of the draft; it is exact and maximizes the expected number of tokens produced per iteration. We ran it as an exact sampler of $\Qseq_\state$ with fresh round-start drafts in every stage and no extra token after the last position, next to speculative verification, on 10 random models with $|\V|=3$, $m\in\{3,4,5\}$, and independent random conditionals at every prefix (an inconsistent model), at $T\in\{1,0.5\}$, with 20{,}000 runs per case (\texttt{code/tools/sim\_verification.py}). Speculative verification matched $S^\star(Q)$ in all 20 cases (largest deviation 1.9 standard errors). Block verification was exact within sampling error and used fewer stages in 6 of the 20 cases by more than two standard errors, by at most $7.1\%$ and by $0.8\%$ on average; it never used fewer for $m=3$, where the bound of part (b) for every single-path sampler equals $S^\star(Q)$. For $m\ge4$ that bound lies below both samplers in every case, and whether a non-causal lower bound of the form $\E S\ge S^\star(D)$ holds up to a constant factor is open.

\subsection{Numerical audit of the statements}
\label{app:audit}

The statements above were also checked numerically. A script written from the statements, which shares no code with the package behind \cref{sec:evidence}, evaluates every identity and inequality of \cref{sec:theory} and of this appendix by exact enumeration on small random models (\texttt{code/tools/audit\_theorems.py}; \cref{tab:audit}). Statements about one block are evaluated on 1{,}680 models with $|\V|\in\{2,3,4\}$ and $m\in\{2,3,4\}$: 1{,}260 inconsistent ones, whose conditionals are drawn independently at every state with logits of scale $0.5$, $1.5$ or $3$, and 420 consistent ones, whose conditionals are those of one random joint law. Each model is evaluated under tempering at $T\in\{1,0.7,0.5,0.3,0.2,0.1,0.05\}$, under the greedy transform, and under tempering followed by nucleus truncation at $0.9$. Statements about trajectories and rewards are evaluated on 480 runs of inconsistent models that decode in two rounds, with the order of the second block depending on the outcome of the first and a uniform random reward on outputs, at $T\in\{1,0.5,0.2,0.05\}$, and on 60 runs of consistent ones at $T=1$; the output law of every policy is enumerated. No evaluation violated its statement.

\begin{table*}[t]
\centering
\small
\caption{Numerical audit of the formal statements by exact enumeration (\cref{app:audit}). A check is one identity or inequality, an evaluation one instance of it on one model at one temperature. Of 897{,}681 evaluations of 79 checks, none violated its statement beyond the tolerance $10^{-9}$: identities hold to within $4.3\times10^{-15}$, and no inequality fails by more than $1.4\times10^{-14}$. The first bound of \cref{cor:task} is below one, and so informative, in 158 of the 360 runs on which it was evaluated.}
\label{tab:audit}
\setlength{\tabcolsep}{5pt}
\begin{tabular}{@{}l>{\raggedright\arraybackslash}p{7.6cm}rrr@{}}
\toprule
Statement & Evaluated & Checks & Evaluations & Violations\\
\midrule
\cref{def:gaps}, \cref{thm:decomp}(a) & $\Gtot=\Gco+\Gcn$; $\Gco$ is the total correlation of $\Pseqb$; the identity for every product law & 5 & 58{,}800 & 0\\
\cref{thm:decomp}(b) & trajectory divergences as expected sums of per-step gaps, and their ordering & 4 & 1{,}920 & 0\\
\cref{thm:decomp}(c), \cref{lem:pdl} & the contrasts of \cref{eq:telescope} as expected sums of per-step terms & 3 & 1{,}440 & 0\\
\cref{thm:decomp}(d), \cref{lem:hoeffding} & the bounds on the contrasts and on the per-step terms; the Hoeffding expansion & 5 & 9{,}120 & 0\\
\cref{cor:interventions} & part (b), the identity and the divergence bound, for a comonotone coupling of the round-start conditionals & 3 & 50{,}880 & 0\\
\cref{prop:regimes}, \cref{ex:tempered} & both exact regimes; the numbers of \cref{ex:tempered} and of the two-word example of \cref{sec:intro} & 13 & 5{,}224 & 0\\
\cref{lem:tails}, \cref{lem:chain} & the identity and the three bounds for tempered tails; the law of the greedy chain & 7 & 341{,}040 & 0\\
\cref{thm:lowT} & parts (a)--(c) and the slope bound on $T\,\Gcn$ & 5 & 34{,}238 & 0\\
\cref{cor:task} & both bounds on the task-level contrasts & 2 & 720 & 0\\
\cref{prop:observe} & the entropy bounds of (a), the screening bounds of (b), the pair of models of (c) & 9 & 60{,}639 & 0\\
\cref{thm:duality}(a), \cref{lem:spec} & exactness, $\E S=S^\star(D)$ and $S\le m-1$ for three draft laws, also under nucleus truncation & 7 & 65{,}640 & 0\\
\cref{thm:duality}(b) & the greedy stage count; the non-causal bound and its value for $m=3$; a second exact sampler (see text) & 5 & 42{,}060 & 0\\
\cref{thm:duality}(c,\,d), \cref{cor:tv} & the bounds on $\rho_j$, $t_j$, $\kappa_j$ and $I_j$; the two consequences stated after the theorem; the limits & 10 & 214{,}200 & 0\\
\cref{app:positioning} & $\Gtot(\state)\le\log\max_x\Pseqb(x)/\Qpar_\state(x)$, the bound behind whole-block rejection & 1 & 11{,}760 & 0\\
\midrule
Total & & 79 & 897{,}681 & 0\\
\bottomrule
\end{tabular}
\end{table*}

Two statements are covered only in part. The first lower bound of \cref{thm:duality}(b) ranges over all causal single-path samplers, which cannot be enumerated. The audit evaluates the bound for all single-path samplers and its value at $m=3$, the stage count under the greedy transform, and one further exact sampler, which accepts a draft value with probability $c\min\{1,\Kc_l(y_l)/D_l(y_l)\}$ for a random $c\in[0.3,0.95]$ and uses at least $S^\star(D)$ stages in every instance. The limits as $T\to0$ are evaluated at a single temperature, one fortieth of the smallest margin of the block. Enumeration on small alphabets and short blocks shows that a statement has no counterexample of that size; it is a check on the proofs, not a replacement for them.

\section{Relation to Prior Theory}
\label{app:positioning}

\Cref{tab:positioning} lists the analyses of parallel decoding that our results build on or extend, the reference distribution each one measures error against, and the assumptions it makes about the model's conditionals and the decoding transform.

\begin{table}[h]
\caption{Prior theory of parallel and speculative decoding and the corresponding results here. ``Consistent'': the conditionals are those of one joint law; ``$T$'': the decoding transform covered.}
\label{tab:positioning}
\centering
\small
\renewcommand{\arraystretch}{1.15}
\begin{tabular}{@{}>{\raggedright\arraybackslash}p{0.2\textwidth}>{\raggedright\arraybackslash}p{0.12\textwidth}>{\raggedright\arraybackslash}p{0.1\textwidth}>{\raggedright\arraybackslash}p{0.22\textwidth}>{\raggedright\arraybackslash}p{0.25\textwidth}@{}}
\toprule
Work & Reference & Assumptions & Main result & Here\\
\midrule
\citet{li2025convergence,lavenant2025error,chen2025optimal,zhang2026generation,wen2026serial,zhao2026adaptation,benhamu2025eb,bansal2026walk,zhong2026parallelism} & data or joint law & consistent; $T=1$ & error of a schedule is the expected conditional total correlation, plus a model error when measured against the data; bounds and schedules & the coordination gap of a consistent model at $T=1$ (\cref{prop:regimes}a); the conditioning gap appears once either assumption fails (\cref{thm:decomp}); task-level loss attributed exactly, coordination to interactions and conditioning to main effects (\cref{thm:decomp}c)\\
\citet{cai2026confidence} & data & consistent; $T=1$ & entropy-sum schedule reaches KL accuracy in few iterations & round-start entropy bounds only the coordination gap (\cref{prop:observe}a)\\
\citet{fu2025bits} & joint law & consistent & lower bound on the number of rounds of confidence decoding & --\\
\citet{wu2025fastdllm}, Thm.~1; \citet{kasa2026fastdllmpp} & joint law & consistent; greedy & high confidence certifies greedy agreement & recovered at $T=1$, extended to tempering, shown to need consistency (\cref{prop:observe}b,c)\\
\citet{fruytier2026pig} & greedy sequential decoding of the positions & greedy & number of positions at which greedy parallel decoding departs from the reference; a calibrated predictor bounds its expectation & this set governs the gap at every temperature (\cref{thm:lowT}), is not a function of the round-start conditionals of an inconsistent model (\cref{prop:observe}c), and counts the stages of exact decoding (\cref{thm:duality}b)\\
\citet{li2026pact} & model & $T=1$ for the decomposition & per-step reliability bound for the committed set & --\\
\citet{zhang2026generation}, Prop.~5.1 & joint law & consistent; $T=1$ & accepting or rejecting whole blocks from the factorized law needs at least $e^{\TC}$ proposals & $e^{\Gtot}$ in general; verification position by position needs $1+\sum_{j}\rho_j(Q)\le m-1$ stages, and no causal single-path sampler fewer (\cref{thm:duality}a,b)\\
\citet{leviathan2023speculative,chen2023speculative,sun2025block} & target model & separate drafter & exact speculative sampling; token and block verification; block verification optimal per iteration & optimal causal verification for product drafts, optimal among all single-path samplers for $m=3$, and its price in terms of the two gaps (\cref{thm:duality})\\
\citet{gao2025ssd,wu2025freedave,pan2026trajectory,agrawal2026spiffy} & stepwise decoding & self-drafting & lossless self-speculative decoding for diffusion language models, for greedy decoding or in law & the optimal cost of single-path samplers of this kind at every temperature (\cref{thm:duality})\\
\citet{fang2026fef,campbell2025selfspeculative,zorel2026tale} & a model trained for verification, or an autoregressive verifier & trained verifier & exact or lenient acceptance rules; expected accepted length when positions are accepted independently & no retraining; the expected number of stages exactly, without independence, with a matching lower bound (\cref{thm:duality}a,b)\\
\bottomrule
\end{tabular}
\end{table}

The common thread is the reference. Analyses that measure error against a joint law, the data or a consistent model, see only dependence among the committed positions, which is the coordination gap. Measuring against the model's own sequential counterpart adds the conditioning gap, which is what tempering and inconsistent conditionals create, and which governs both the low-temperature loss (\cref{thm:lowT}) and the cost of exact decoding (\cref{thm:duality}).

\paragraph{Verifying a block at once.} \citet{zhang2026generation} show (their Proposition~5.1) that exact sampling of a block by accepting or rejecting whole proposals from the factorized law of a consistent model needs at least $e^{\TC}$ proposals in expectation. The argument does not use consistency. Rejection sampling of $\Pseqb=\Qseq_\state$ from independent proposals with law $Q=\Qpar_\state$ accepts $x$ with probability $c\,\Pseqb(x)/Q(x)\le1$, so $c\le1/M$ with $M=\max_x\Pseqb(x)/Q(x)$, and the expected number of proposals is $1/c\ge M\ge e^{\Gtot(\state)}$, because $\Gtot(\state)=\E_\Pseqb\log(\Pseqb/Q)\le\log M$. The cost of verifying a block as a whole is therefore exponential in the parallelization gap, and infinite when $\Pseqb\not\ll Q$, as under greedy decoding with a disagreement. Speculative verification escapes this bound because it queries the model at states that contain accepted draft values: by \cref{thm:duality} it needs $1+\sum_{j=2}^{m-1}\rho_j(Q)\le m-1$ stages. In the disagreement phase of \cref{thm:lowT} the first cost grows like $e^{\slope(\state)/T}$ as $T\to0$, while the second tends to $|\Dset(\state)|+\mathbf{1}[m\notin\Dset(\state)]$.

\section{Extended Related Work}
\label{app:related}

\paragraph{Theory of parallel sampling.} For masked diffusion with accurate conditionals, the error of committing several positions per step is governed by the total correlation, mutual information, or dual total correlation of the data, which yields error bounds, optimal schedules, and bounds on the number of rounds \citep{li2025convergence,lavenant2025error,chen2025optimal,zhao2026adaptation,cai2026confidence,wen2026serial,chen2026critical,fu2025bits,feng2025theoretical}. \Citet{zhang2026generation} separate order effects under model error from parallelization bias, and \citet{lavenant2025error}, \citet{benhamu2025eb}, \citet{bansal2026walk}, and \citet{zhong2026parallelism} split the error relative to the data into a learning or model error and a factorization or joint dependence error, the data-referenced analogues of our two gaps; with the data as reference, the conditioning gap of a model that is consistent but tempered, or inconsistent, is absorbed into the model error. Confidence rules come with guarantees for coherent joints: the greedy equivalence of \citet{wu2025fastdllm}, the Fr\'echet certificate of \citet{kasa2026fastdllmpp}, and the reliability bound of \citet{li2026pact}. All of these concern a consistent model at temperature one or its greedy limit, which in our terms is the coordination gap (\cref{prop:regimes}a, \cref{prop:observe}b). Taking the model's own sequential law as the reference exposes the conditioning gap that inconsistency and tempering create, and \cref{thm:lowT} describes the interior of the temperature range. These analyses bound divergences or total variation; \cref{thm:decomp}(c) attributes the task-level loss itself, using the performance-difference identity of reinforcement learning \citep{kakade2002approximately} and the Hoeffding decomposition of a function of independent variables \citep{hoeffding1948,efron1981jackknife}. We are not aware of an earlier use of either to separate the cost of dependence from the cost of wrong marginals in parallel decoding.

\paragraph{Inconsistent conditionals.} Trained models assign order-dependent likelihoods \citep{orderagnostic2026,kim2026pathdependent} and tend to decode left to right \citep{li2026nap}; \citet{asadov2026marginal} estimate total correlation on real checkpoints and identify the readout convention as a source of spurious findings, and we adopt their gating practice. \Cref{prop:observe}(c) states what inconsistency means for schedules: no rule on the round-start conditionals can certify the conditioning gap.

\paragraph{Sequential references.} For greedy decoding, \citet{fruytier2026pig} define the sequential reference of a set of positions, the tokens obtained by decoding them one at a time in confidence order, and measure a parallel step by the number of positions at which it departs from that reference. A small adapter, calibrated offline against sequential decodes, predicts this number from the features of one pass, and their bounds on the expected mismatch are conditional on that calibration. Under the greedy transform, and for a block ordered by confidence, this reference is our sequential counterpart and their count is $|\Dset(\state)|$. Our results say what this set controls and what it costs: it governs the conditioning gap at every temperature (\cref{thm:lowT}); for an inconsistent model it is not a function of the round-start conditionals (\cref{prop:observe}c), which is why such predictors need calibration; and it is the number of stages that exact decoding pays (\cref{thm:duality}b). \citet{he2026rpd} gate a position on the summed entropy of the masked positions before it, a heuristic for the same concern, that a prediction may be made before the positions it depends on are resolved.

\paragraph{Decoding methods.} Schedules choose which positions to commit \citep{wu2025fastdllm,benhamu2025eb,azangulov2026punt,kim2026dapd,ringel2026demask,sas2026,kim2025train}; joint output models restore dependence within a step \citep{liu2025copula,li2026codd,shariatian2025ladd,yao2026cocommit}; correction methods change marginals after a draft, by verification with an autoregressive model \citep{israel2025apd}, remasking \citep{wang2025remdm}, or iterative refinement \citep{gu2018nat,ghazvininejad2019maskpredict}. The order of decoding matters in its own right: adaptive orders help masked diffusion models on logic puzzles \citep{kim2025train}, while on mathematics and coding arbitrary-order generation can limit their reasoning \citep{ni2026flexibility}; we take the schedule as given and ask what filling its positions in parallel costs. Autoregressive models with several output heads face the same factorization within a step \citep{gloeckle2024mtp,cai2024medusa}. \Cref{cor:interventions} assigns each family to the gap it can act on: corrections that keep the positions of a call independent act on the conditioning gap and, by \cref{thm:decomp}(c), on the main effects of the task loss; couplings with shared randomness keep every main effect and act only on interactions, where the coordination loss lives; joint output models and corrections that query the model again can act on both.

\paragraph{Exact acceleration.} Speculative sampling \citep{leviathan2023speculative,chen2023speculative} and correlated sampling with shared randomness \citep{bavarian2020,daliri2025coupling} make drafting lossless, and block verification is optimal in tokens per iteration for a given drafter \citep{sun2025block}. For diffusion language models, self-drafting decoders reproduce greedy stepwise decoding \citep{gao2025ssd,wu2025freedave}: FreeDave, for instance, evaluates in one batched call the states that its draft reaches after one, two, and more steps, and keeps the longest prefix that stepwise decoding confirms; its guarantee of no additional calls is relative to stepwise decoding, as is $S\le m-1$ in \cref{thm:duality}(a), not to parallel decoding, which exact decoding exceeds by at least one stage per block. \citet{pan2026trajectory} verify a tree of drafts, with a guarantee for deterministic decoding under further conditions, and \citet{agrawal2026spiffy} preserve the output distribution with draft graphs. Other methods change the model: \citet{fang2026fef} finetune it to condition on a clean prefix and prove exactness for the resulting target, \citet{campbell2025selfspeculative} add a causal block that verifies the drafts of the non-causal layers, and \citet{zorel2026tale} verify diffusion drafts with an autoregressive model. Where these works analyse the expected number of accepted tokens, they assume that positions or tree levels are accepted independently \citep{fang2026fef,pan2026trajectory,zorel2026tale}. \Cref{thm:duality} is complementary. For the model's own sequential counterpart, at any temperature and without retraining, it gives the expected number of stages exactly; it shows that token-level verification is optimal among causal samplers when the draft is a product law, as a parallel decoder provides, and among all single-path samplers for blocks of three positions; and it prices such samplers in terms of the two gaps. Like \citet{wu2025freedave}, we count a batched call once; \cref{sec:exp-fourth} reports what a batch costs on our hardware.

\section{Instruments}
\label{app:instruments}

The four policies of \cref{sec:setup} share the schedule rule $\sched$, the decoding transform $\tr$, and the stop condition; they differ only in how a round draws the values of its block $\blk=(\blk_1,\dots,\blk_m)$. This section shows how each block law is sampled exactly with black-box access to the model, how the per-step gaps are estimated, and which controls make the comparison clean.

\subsection{Sampling the four block laws}

\paragraph{Parallel and sequential.} $\Qpar_\state$ uses the round-start forward pass, which every policy needs anyway to apply $\sched$. $\Qseq_\state$ commits $\blk_1$ from the round-start conditional and then $\blk_j$ from a forward pass at $\state\oplus x_{\blk_{<j}}$ for $j=2,\dots,m$.

\begin{proposition}[Exact surrogate sampling]\label{prop:chains}
Run $m$ independent copies of the sequential block sampler at $\state$, and stop copy $c$ after it has drawn the value of $\blk_c$. The vector whose $\blk_c$ coordinate is the value drawn by copy $c$ is an exact sample from $\Qsur_\state$. The first step of all copies uses the shared round-start forward pass, so a round costs $m(m-1)/2$ additional forward evaluations in $m-1$ sequential stages.
\end{proposition}

The construction needs no estimate of any marginal: independence across copies removes all dependence among coordinates, and copy $c$ draws $\blk_c$ from its sequential marginal by definition. For $m=8$ a round costs $28$ additional evaluations, compared with $7$ for the sequential counterpart; surrogate decoding is an analysis instrument, not a decoding method.

\begin{proof}
Let $C^{(1)},\dots,C^{(m)}$ be independent runs of the sequential block sampler at $\state$ and $Y_c$ the value that $C^{(c)}$ draws for $\blk_c$. The law of $Y_c$ is $\Qseq_{\state,c}$ by definition of the sequential marginal, and it depends only on the first $c$ steps of $C^{(c)}$, so stopping the run after step $c$ does not change it. Independence of the runs makes $(Y_1,\dots,Y_m)$ independent, so their joint law is $\prod_c\Qseq_{\state,c}=\Qsur_\state$. Step 1 of every run draws $\blk_1$ from $\qcond_{\blk_1}(\cdot\mid\state)$, which one forward pass at $\state$ provides; independent draws from it keep the runs independent. Run $c$ needs forward passes at steps $2,\dots,c$, which gives $\sum_{c=1}^m(c-1)=m(m-1)/2$ evaluations; step $j$ of all runs with $c\ge j$ can share a stage, which gives $m-1$ stages.
\end{proof}

\paragraph{Couplings.} Two couplings of the round-start conditionals require no additional forward pass. The \emph{rank coupling} draws one uniform number $u$ per round and gives every position the value at which its own cumulative distribution, with values sorted by decreasing probability, first exceeds $u$. The \emph{Gumbel coupling} draws one Gumbel variable $g_v$ per vocabulary item and round and gives position $\blk_j$ the value $\argmaxop_v \log\qcond_{\blk_j}(v\mid\state)+g_v$. Both keep every marginal exactly; the rank coupling aligns choices of equal rank across positions, and the Gumbel coupling aligns choices of equal identity, which is what repeated values require.

\paragraph{Reconditioning.} A draft $y_\blk\sim\Qpar_\state$ is drawn; then each position $\blk_j$ is resampled from $\qcond_{\blk_j}(\cdot\mid\state\oplus y_{\blk\setminus\blk_j})$, using one stage of $m$ evaluations. Reconditioning changes marginals and uses the single conditioned query that \cref{prop:observe}(c) shows to be necessary.

\paragraph{Attribution of a block method.} For any method that draws a block with law $M_\state$, the method's \emph{surrogate} draws each coordinate from the corresponding marginal of $M_\state$ independently, using the copy construction of \cref{prop:chains} with $M_\state$ in place of $\Qseq_\state$. The difference between the method and its surrogate is the part of its effect carried by dependence within the call; the difference between its surrogate and $\Qpar_\state$ is the part carried by changed marginals. We apply this to anchor branching, which branches on the top values of the least confident position of the block and samples the remaining positions given the branch, either with one shared branch for all positions or with an independently drawn branch per position; the second variant is the surrogate of the first.

\subsection{Per-step estimators}

At a state $\state$ visited by parallel decoding we run $M$ independent sequential chains through the block with the decoding transform $\tr_T$ (tempering only, full vocabulary) and record, for chain $c$ and position $\blk_j$, the conditional $\qcond^{(c)}_j=\qcond_{\blk_j}(\cdot\mid\state\oplus x^{(c)}_{\blk_{<j}})$ and the drawn value $x^{(c)}_j$. With $\bar\qcond_j=\tfrac1M\sum_c\qcond^{(c)}_j$ we estimate
\begin{align*}
\widehat{\Gtot}&=\tfrac1M\textstyle\sum_{c}\sum_{j}\big[\log\qcond^{(c)}_j(x^{(c)}_j)-\log\qcond_{\blk_j}(x^{(c)}_j\mid\state)\big],\\
\widehat{\Gcn}&=\textstyle\sum_j\KL\big(\bar\qcond_j\,\|\,\qcond_{\blk_j}(\cdot\mid\state)\big)\ \text{(jackknife corrected)},\\
\widehat{\Gco}&=\widehat{\Gtot}-\widehat{\Gcn}.
\end{align*}
$\widehat{\Gtot}$ is unbiased, and the plug-in conditioning estimate overestimates by $O(1/M)$, which the jackknife removes to first order; the coordination estimate then follows from \cref{thm:decomp}(a). A direct estimate with leave-one-out mixtures,
\begin{equation*}
\widetilde{\Gco}=\tfrac1M\textstyle\sum_c\sum_{j\ge2}\big[\log\qcond^{(c)}_j(x^{(c)}_j)-\log\bar\qcond^{(-c)}_j(x^{(c)}_j)\big],
\end{equation*}
serves as a check; its variance grows at low temperature, where the chains' conditionals are concentrated, so it is not the primary estimate. We use $M=16$; on a synthetic model with exact values the mean errors are below $0.1$ nats at $T\in\{1,0.5,0.2\}$ with per-state standard deviations of $0.1$ to $0.5$ nats (\cref{app:estimators}), so the hypotheses concern averages and rank correlations over many states. We also record the signals available to schedules: the summed round-start entropy, the minimum round-start confidence, and \emph{draft sensitivity}, $\sum_j\KL\big(\qcond_{\blk_j}(\cdot\mid\state\oplus y_{\blk\setminus\blk_j})\,\|\,\qcond_{\blk_j}(\cdot\mid\state)\big)$ with $y_\blk\sim\Qpar_\state$, which costs one stage of $m$ evaluations.

\subsection{Controls}

\begin{itemize}[leftmargin=*,itemsep=1pt,topsep=1pt]
\item \textbf{Batch invariance.} Forward passes in reduced precision depend on the composition of the batch. Every conditional in every policy is computed by a forward pass on a single sequence, so that the four policies read identical numbers at identical states; we report the size of the batch effect that this removes.
\item \textbf{Readout gates.} Models adapted from autoregressive checkpoints read the prediction for position $i$ at output $i-1$; models trained from scratch read it at $i$. A wrong convention silently corrupts all conditionals \citep{asadov2026marginal}. Before any experiment we verify the mask token and the convention by masked reconstruction of held-out code, verify that attention is bidirectional, and check that adaptive sequential decoding reaches each model's reported accuracy, or falls short of it by at most 10 points.
\item \textbf{Fixed scoring.} Prompt formats, code extraction, and answer parsing are frozen before the confirmatory run and hashed with the configuration; outputs are scored by an executor that is independent of the decoder.
\item \textbf{Exact stopping.} A round ends decoding once a stop token is committed and every earlier position is committed; positions after the stop token cannot change the output, so the rule saves computation without changing any output law.
\item \textbf{Paired statistics.} All policies run on the same problems with the same seeds; contrasts are averaged over seeds within a problem, and confidence intervals come from a paired bootstrap over problems.
\end{itemize}

\section{Estimators of the Per-Step Gaps}
\label{app:estimators}

Notation follows \cref{app:instruments}: at a state $\state$ with block $\blk$, chain $c\in\{1,\dots,M\}$ draws $x^{(c)}_j\sim\qcond^{(c)}_j\coloneqq\qcond_{\blk_j}(\cdot\mid\state\oplus x^{(c)}_{\blk_{<j}})$ for $j=1,\dots,m$, where $\qcond^{(c)}_1=Q_1$ is shared. $P_j$ denotes the sequential marginal and $Q_j$ the round-start conditional of $\blk_j$. All conditionals are full-vocabulary tempered softmax distributions.

\paragraph{Total gap.} $\widehat{\Gtot}=\frac1M\sum_c\sum_j\log\big(\qcond^{(c)}_j(x^{(c)}_j)/Q_j(x^{(c)}_j)\big)$ is an average of $M$ independent copies of $\log(P(x)/Q(x))$ with $x\sim P$, hence unbiased for $\Gtot(\state)$, with variance $\mathrm{Var}_P[\log(P/Q)]/M$.

\paragraph{Conditioning gap.} Each $\qcond^{(c)}_j$ is an unbiased estimate of the vector $P_j$, so $\bar\qcond_j=\frac1M\sum_c\qcond^{(c)}_j$ is unbiased for $P_j$. Because $\E[\sum_v\bar\qcond_j(v)\log Q_j(v)]=\sum_vP_j(v)\log Q_j(v)$,
\[
\E\,\KL(\bar\qcond_j\|Q_j)-\KL(P_j\|Q_j)=\E\,\KL(\bar\qcond_j\|P_j)\ge0,
\]
so the plug-in estimate overestimates by the expected divergence of the empirical mixture from its mean, which is $O(1/M)$. We report the jackknife estimate $M\,\widehat{\Gcn}-\frac{M-1}{M}\sum_c\widehat{\Gcn}^{(-c)}$, where $\widehat{\Gcn}^{(-c)}$ uses the mixture without chain $c$, and the raw estimates at $M\in\{4,8,16\}$ on a subset of states.

\paragraph{Coordination gap.} The primary estimate is $\widehat{\Gco}=\widehat{\Gtot}-\widehat{\Gcn}_{\mathrm{jk}}$, whose bias is the residual bias of the jackknife estimate. The direct estimate $\widetilde{\Gco}$ uses, for chain $c$, the leave-one-out mixture $\bar\qcond^{(-c)}_j$, which is independent of chain $c$ and unbiased for $P_j$; by Jensen's inequality $\E[-\log\bar\qcond^{(-c)}_j(x)]\ge-\log P_j(x)$, so $\widetilde{\Gco}$ overestimates. The bias is $O(1/M)$, but its constant grows when the chains' conditionals are concentrated, because a value drawn by one chain can receive very small probability under the mixture of the others. Using the chain's own conditional in the mixture instead underestimates. The two choices form a bracket with a known interpretation: by the chain rule, $\Gco(\state)=\TC(\Qseq_\state)=\sum_{j\ge2}I(X_j;X_{<j})$ under $\Qseq_\state$, and the chains supply independent pairs (prefix, value) with the conditional of the value given the prefix known. With known conditionals, the own-included mixture gives the InfoNCE lower bound on each $I(X_j;X_{<j})$ and the leave-one-out mixture the matching upper bound, in expectation \citep{poole2019variational}. We report the resulting $[\widehat{\Gco}_{\mathrm{nce}},\widetilde{\Gco}]$ for every state, with $\widehat{\Gco}$ as the point estimate; on the synthetic families the bracket contains the exact value and narrows from $M=4$ to $M=64$ (test suite). On CoDA at $M=16$ the bracket is wide at $T\ge0.5$ (the leave-one-out share exceeds $1$), which motivated the calibration at $M\in\{16,64,256\}$ on the hardest states of the development split reported below (\cref{tab:calibration}).

\paragraph{Calibration on a model with exact values.} On the templates family with perturbed (inconsistent) conditionals, blocks of three positions, and 25 random states, the mean error and its standard deviation across states were, at $M=16$: for $\widehat{\Gtot}$ $+0.04$ (0.32), $+0.10$ (0.37), $+0.09$ (0.55) nats at $T=1,0.5,0.2$; for $\widehat{\Gcn}_{\mathrm{jk}}$ $+0.01$ (0.09), $+0.02$ (0.19), $+0.05$ (0.29); for $\widehat{\Gco}$ $+0.03$ (0.27), $+0.09$ (0.27), $+0.04$ (0.43); for $\widetilde{\Gco}$ $+0.06$ (0.20), $+0.16$ (0.23), $+0.15$ (0.69), against exact means $\Gco\in\{0.53,0.80,0.40\}$ and $\Gcn\in\{0.22,0.25,0.20\}$. Single states are therefore noisy at $M=16$; the hypotheses are stated for averages and rank correlations over hundreds of states.

\paragraph{Calibration on language-model states.} \Cref{tab:calibration} repeats the comparison on the twelve round-start states of greedy parallel decoding with the largest block entropy among the 64 development problems of HumanEval (CoDA 1.7B Instruct, $k=4$), where no exact value is available but the bracket is. At $M=16$ the leave-one-out bound overstates the coordination share by up to $0.44$ and exceeds one at $T=1$, which accounts for the disagreement between the two direct estimates in the development pilot; the point estimate $\widehat{\Gtot}-\widehat{\Gcn}_{\mathrm{jk}}$ is within $0.13$ of its value at $M=256$ at every temperature. At $M=256$ the bracket is at most $0.08$ wide and the brackets at the three temperatures do not overlap. Averages over states are therefore reported with the point estimate at $M=16$, and the bracket is reported on the hardest states at the largest affordable $M$.

\begin{table}[t]
\centering
\caption{Calibration of the per-step estimators on language-model states: the 12 round-start states of greedy parallel decoding ($k=4$) with the largest block entropy, from the 64 development problems of HumanEval (CoDA 1.7B Instruct). Coordination share $\Gco/\Gtot$ by the InfoNCE lower bound, the point estimate $\widehat{\Gtot}-\widehat{\Gcn}_{\mathrm{jk}}$, and the leave-one-out upper bound, averaged over states (three repetitions at $M=16$, one at larger $M$); the last column is the width of the bracket.}
\label{tab:calibration}
\small
\begin{tabular}{rrrrrrr}
\toprule
$T$ & $M$ & $\widehat{\Gtot}$ (nats) & InfoNCE & point & leave-one-out & width\\
\midrule
1 & 16 & 5.05 & 0.64 & 0.76 & 1.18 & 0.54\\
 & 64 & 4.62 & 0.76 & 0.82 & 0.97 & 0.21\\
 & 256 & 4.68 & 0.83 & 0.85 & 0.91 & 0.08\\
\midrule
0.5 & 16 & 3.10 & 0.38 & 0.43 & 0.87 & 0.48\\
 & 64 & 3.06 & 0.43 & 0.45 & 0.56 & 0.14\\
 & 256 & 3.16 & 0.46 & 0.47 & 0.52 & 0.06\\
\midrule
0.2 & 16 & 5.27 & 0.08 & 0.05 & 0.17 & 0.08\\
 & 64 & 5.76 & 0.09 & 0.12 & 0.14 & 0.05\\
 & 256 & 5.55 & 0.09 & 0.09 & 0.10 & 0.01\\
\bottomrule
\end{tabular}
\end{table}

\paragraph{Identity residual.} Since $\widehat{\Gtot}$ is unbiased and $\Gtot=\Gco+\Gcn$ exactly, $\E[\widehat{\Gtot}-\widetilde{\Gco}-\widehat{\Gcn}]$ equals minus the sum of the biases of $\widetilde{\Gco}$ and $\widehat{\Gcn}$; we report it on every state as a bias diagnostic.

\paragraph{Exact enumeration.} On the synthetic families, $|\V|\le6$ and $m\le4$, so $\Qseq_\state$ is enumerated over at most $6^4$ blocks, and all quantities are computed exactly in double precision. The test suite checks the identity of \cref{thm:decomp}(a) to $10^{-12}$ on random inconsistent conditional families, random transforms, and random blocks.

\paragraph{Numerical precision.} Conditionals are computed in single precision from the model's logits and sampled in double precision on the retained support, following the observation that low-precision categorical sampling biases masked diffusion samplers \citep{zheng2024masked}. Every conditional comes from a forward pass on a single sequence (\cref{app:instruments}); the development run reports the total variation between single-sequence and batched evaluations of identical inputs, which this choice removes.

\section{Synthetic Families with Known Joint Laws}
\label{app:synthetic}

Each family defines an exact joint law $\pi$ on $\V^n$ with $|\V|^n\le7{,}776$ outcomes, so every conditional of $\pi$ and every block law of a model can be computed by enumeration.

\begin{itemize}[leftmargin=*,itemsep=1pt,topsep=1pt]
\item \textbf{Repeat} ($n=5$, $|\V|=6$): a symbol is drawn uniformly and repeated at all positions. Dependence through identity.
\item \textbf{Permutation} ($n=5$, $|\V|=5$): a uniformly random permutation. Dependence through exclusion.
\item \textbf{Parity} ($n=8$, $|\V|=2$): seven independent fair bits and their sum modulo two. Every pair of positions is independent, but the last position is determined by the others.
\item \textbf{Templates} ($n=5$, $|\V|=6$): a mixture of four fixed sequences with weights $(0.4,0.3,0.2,0.1)$, each symbol independently replaced by a uniform symbol with probability $0.05$. The only family whose conditionals generically have unique maximizers.
\item \textbf{Markov} ($n=6$, $|\V|=4$): a uniform first symbol, then each symbol copies its predecessor with probability $\rho=0.9$ and is otherwise uniform. Round-start conditionals far from committed symbols are uniform; conditionals next to a committed symbol are sharp.
\end{itemize}

\paragraph{Models.} A bidirectional Transformer with $4$ layers, width $128$, and $4$ heads, trained with the masked diffusion objective: a masking rate $t\sim\mathcal{U}(0,1)$ per sequence, independent masking of each position with probability $t$, and cross-entropy on masked positions. We keep checkpoints at $\{200,1000,5000,20000\}$ steps. We also evaluate the exact conditionals of $\pi$ (the oracle, consistent by construction) and a perturbed oracle that mixes each conditional with weight $0.3$ with a random distribution determined by the state and the position (inconsistent by construction).

\paragraph{Measurements.} \emph{Per-step gaps.} For 60 states per family and block size $m\in\{2,3,4\}$, drawn by masking samples of $\pi$ with blocks chosen by round-start confidence, we compute $\Gco$, $\Gcn$, and $\Gtot$ exactly at $T\in\{1,0.5,0.2\}$ (\cref{tab:syn-gaps}). \emph{Complete decoding.} From the fully masked state, with the fixed schedule that commits the $k\in\{2,3\}$ most confident positions per call, we enumerate the output law of every policy whose round law has a closed form ($\Pada$, $\Pseq$, $\Psur$, $\Ppar$, reconditioning, and both anchor-branching variants) over all trajectories, and report the mass outside the support of $\pi$ and the total variation to $\pi$ (\cref{tab:syn-task}). The couplings have no closed form and are sampled ($N=1000$; \cref{tab:syn-probes}). The sampled decoder, run with the same models, matches the enumerated laws; its largest deviation ($z=-3.0$, Permutation, oracle, surrogate, $k=2$) reproduces bit for bit under the same seed, and the mean over 20 other seeds is within $1.5$ standard errors of the exact value ($0.5385$ against $0.5333$, standard error $0.0035$).

\paragraph{What the tables show.}
\begin{itemize}[leftmargin=*,itemsep=1pt,topsep=1pt]
\item \textbf{Consistency.} The oracle has $\Gcn=0$ at $T=1$ in every family, and its surrogate and parallel output laws coincide (to $10^{-15}$); its sequential counterpart reproduces $\pi$ exactly. Trained models are nearly consistent at $T=1$ (largest $\Gcn$: $0.060$ nats after 200 steps, $0.006$ after 20k steps), so their conditioning gap at $T<1$ comes from tempering; the perturbed oracle has a conditioning gap at every temperature.
\item \textbf{Ties.} Repeat, Permutation, and Parity have conditionals that are each uniform or deterministic, which tempering leaves unchanged: the oracle's gaps are identical at all three temperatures, and its task-level gap is entirely coordination. Markov gains coordination as $T$ falls ($0.799\to0.878$ nats), because tempering sharpens the copy dependence while the round-start marginals stay uniform. Both are the boundary cases of \cref{rem:margins}.
\item \textbf{Margins and block size.} On Templates the oracle's task-level conditioning share at $T=0.2$ is $99.7\%$ with $k=2$ and $20\%$ with $k=3$; at the per-step level, the coordination share at $T=0.2$ for the 20k-step model is $0.18$, $0.70$, and $0.74$ for $m=2,3,4$. Larger blocks reach lower-margin positions and keep coordination longer.
\item \textbf{KL and task shares can differ.} For the perturbed oracle at $T=1$ the conditioning gap is $18$--$40\%$ of the per-step divergence in every family, yet its share of the task-level loss is at most $5\%$ on the four families other than Templates and $14\%$ on Templates (\cref{tab:syn-task}): divergence in nats and loss in validity weigh errors differently, which is why the paper reports both levels.
\item \textbf{Learning error is not parallelization error.} The 4-layer model does not learn Parity (sequential validity $0.49$); its conditionals ignore the other bits, so all its gaps are zero while every policy is wrong half of the time.
\item \textbf{Couplings.} Shared randomness preserves marginals and acts through dependence: the Gumbel coupling repairs Repeat (validity $1.00$ vs.\ $0.18$ for parallel decoding) and destroys Permutation ($0.00$ vs.\ $0.54$). The rank coupling is discontinuous in the distributions, because it pairs values by their rank at each position: when the round-start conditionals of the Markov oracle are uniform up to floating-point error ($10^{-15}$), the two positions of a block rank their values differently, and the coupling maps every value to a different one (sampled total variation $0.98$ vs.\ $0.74$ for parallel decoding and $0.14$ for the Gumbel coupling). The Gumbel coupling depends continuously on the distributions and has no such failure. Real models have nearly tied candidates at low-confidence positions, so we preregister predictions for the Gumbel coupling only (\cref{app:prereg}).
\end{itemize}

\begin{table*}[t]
\centering\small
\setlength{\tabcolsep}{4.5pt}
\begin{tabular}{llcccccc}
\toprule
& & \multicolumn{2}{c}{$T=1$} & \multicolumn{2}{c}{$T=0.5$} & \multicolumn{2}{c}{$T=0.2$} \\
\cmidrule(lr){3-4}\cmidrule(lr){5-6}\cmidrule(lr){7-8}
Family & Model & $\Gco$ & $\Gcn$ & $\Gco$ & $\Gcn$ & $\Gco$ & $\Gcn$ \\
\midrule
Repeat & oracle & 1.284 & 0.000 & 1.284 & 0.000 & 1.284 & 0.000 \\
 & MDM 200 & 1.485 & 0.000 & 1.418 & 0.000 & 1.141 & 0.000 \\
 & MDM 20k & 1.453 & 0.000 & 1.452 & 0.000 & 1.443 & 0.000 \\
 & perturbed & 0.790 & 0.418 & 1.215 & 0.332 & 0.587 & 1.002 \\
\addlinespace[2pt]
Permutation & oracle & 1.181 & 0.000 & 1.181 & 0.000 & 1.181 & 0.000 \\
 & MDM 200 & 1.132 & 0.001 & 1.153 & 0.002 & 1.155 & 0.011 \\
 & MDM 20k & 1.152 & 0.000 & 1.152 & 0.000 & 1.152 & 0.001 \\
 & perturbed & 0.533 & 0.116 & 0.979 & 0.303 & 1.003 & 1.850 \\
\addlinespace[2pt]
Parity & oracle & 0.127 & 0.000 & 0.127 & 0.000 & 0.127 & 0.000 \\
 & MDM 200 & 0.000 & 0.000 & 0.000 & 0.000 & 0.000 & 0.000 \\
 & MDM 20k & 0.000 & 0.000 & 0.000 & 0.000 & 0.000 & 0.000 \\
 & perturbed & 0.061 & 0.041 & 0.131 & 0.156 & 0.193 & 0.861 \\
\addlinespace[2pt]
Templates & oracle & 0.619 & 0.000 & 0.554 & 0.039 & 0.286 & 0.156 \\
 & MDM 200 & 0.581 & 0.060 & 0.526 & 0.244 & 0.349 & 0.997 \\
 & MDM 20k & 0.664 & 0.006 & 0.566 & 0.050 & 0.242 & 0.118 \\
 & perturbed & 0.409 & 0.188 & 0.460 & 0.143 & 0.087 & 0.046 \\
\addlinespace[2pt]
Markov & oracle & 0.799 & 0.000 & 0.868 & 0.004 & 0.878 & 0.012 \\
 & MDM 200 & 0.663 & 0.006 & 0.758 & 0.002 & 0.718 & 0.001 \\
 & MDM 20k & 0.866 & 0.001 & 0.845 & 0.008 & 0.825 & 0.017 \\
 & perturbed & 0.575 & 0.177 & 0.729 & 0.306 & 0.355 & 1.051 \\
\bottomrule
\end{tabular}
\caption{Exact per-step gaps in nats, averaged over 60 states for each block size $m\in\{2,3,4\}$ per family, model, and temperature (block laws enumerated). The largest residual of \cref{thm:decomp} over all 16{,}200 state evaluations is $1.6\times10^{-14}$ nats.}
\label{tab:syn-gaps}
\end{table*}

\begin{table*}[t]
\centering\small
\setlength{\tabcolsep}{4pt}
\begin{tabular}{lllcccccccc}
\toprule
& & & \multicolumn{2}{c}{$T=1$} & \multicolumn{2}{c}{$T=0.5$} & \multicolumn{2}{c}{$T=0.2$} & \multicolumn{2}{c}{recond.\ gain} \\
\cmidrule(lr){4-5}\cmidrule(lr){6-7}\cmidrule(lr){8-9}\cmidrule(lr){10-11}
Family (loss) & Model & $k$ & $\Dco$ & $\Dcn$ & $\Dco$ & $\Dcn$ & $\Dco$ & $\Dcn$ & $T{=}1$ & $T{=}0.2$ \\
\midrule
Repeat (invalid) & oracle & 2 & 0.833 & 0.000 & 0.833 & 0.000 & 0.833 & 0.000 & 0.000 & 0.000 \\
 & oracle & 3 & 0.972 & 0.000 & 0.972 & 0.000 & 0.972 & 0.000 & 0.027 & 0.027 \\
 & perturbed & 2 & 0.259 & $-$0.006 & 0.639 & 0.081 & 0.327 & 0.604 & $-$0.024 & 0.000 \\
 & perturbed & 3 & 0.288 & $-$0.001 & 0.780 & 0.045 & 0.463 & 0.515 & $-$0.003 & 0.132 \\
\addlinespace[2pt]
Permutation (invalid) & oracle & 2 & 0.467 & 0.000 & 0.467 & 0.000 & 0.467 & 0.000 & 0.000 & 0.000 \\
 & oracle & 3 & 0.760 & 0.000 & 0.760 & 0.000 & 0.760 & 0.000 & $-$0.019 & $-$0.019 \\
 & perturbed & 2 & 0.223 & 0.000 & 0.348 & 0.035 & 0.172 & 0.190 & $-$0.035 & $-$0.012 \\
 & perturbed & 3 & 0.378 & $-$0.002 & 0.618 & 0.052 & 0.560 & 0.335 & $-$0.034 & 0.132 \\
\addlinespace[2pt]
Parity (invalid) & oracle & 2 & 0.500 & 0.000 & 0.500 & 0.000 & 0.500 & 0.000 & 0.000 & 0.000 \\
 & oracle & 3 & 0.500 & 0.000 & 0.500 & 0.000 & 0.500 & 0.000 & 0.000 & 0.000 \\
 & perturbed & 2 & 0.324 & 0.017 & 0.379 & 0.076 & 0.240 & 0.329 & 0.002 & 0.090 \\
 & perturbed & 3 & 0.340 & 0.017 & 0.383 & 0.078 & 0.272 & 0.294 & 0.001 & 0.076 \\
\addlinespace[2pt]
Templates (TV) & oracle & 2 & 0.191 & 0.000 & 0.026 & 0.083 & 0.000 & 0.174 & 0.000 & 0.195 \\
 & oracle & 3 & 0.576 & 0.000 & 0.205 & 0.054 & 0.142 & 0.035 & 0.026 & 0.001 \\
 & perturbed & 2 & 0.082 & 0.014 & 0.083 & 0.020 & $-$0.002 & 0.004 & $-$0.001 & 0.235 \\
 & perturbed & 3 & 0.148 & 0.021 & 0.171 & 0.013 & 0.003 & 0.004 & $-$0.005 & 0.007 \\
\addlinespace[2pt]
Markov (TV) & oracle & 2 & 0.708 & 0.000 & 0.376 & $-$0.002 & 0.372 & 0.000 & 0.000 & 0.000 \\
 & oracle & 3 & 0.816 & 0.000 & 0.508 & $-$0.006 & 0.500 & 0.000 & 0.057 & 0.075 \\
 & perturbed & 2 & 0.254 & 0.001 & 0.317 & 0.091 & 0.118 & 0.113 & $-$0.012 & 0.000 \\
 & perturbed & 3 & 0.295 & 0.004 & 0.437 & 0.071 & 0.126 & 0.158 & 0.008 & 0.055 \\
\bottomrule
\end{tabular}
\caption{Exact task-level split of the parallel gap, $\Dco=R(\Psur)-R(\Pseq)$ and $\Dcn=R(\Ppar)-R(\Psur)$, for complete decoding from the fully masked state with the fixed schedule ($k$ most confident positions per call); $R$ is a loss: the mass outside the support of $\pi$ (invalid) or the total variation to $\pi$ (TV). Output laws are enumerated over all trajectories, so the numbers carry no sampling error. The last two columns give the loss reduction of reconditioning over parallel decoding.}
\label{tab:syn-task}
\end{table*}

\begin{table}[t]
\centering\small
\setlength{\tabcolsep}{3pt}
\begin{tabular}{llccccccc}
\toprule
Family & Model & par & rank & Gumbel & recond. & anchor sh. & anchor ind. & seq \\
\midrule
Repeat (valid) & oracle & 0.18 & 1.00 & 1.00 & 0.17 & 1.00 & 0.49 & 1.00 \\
 & MDM 20k & 0.18 & 1.00 & 1.00 & 0.17 & 1.00 & 0.49 & 1.00 \\
 & pert. & 0.07 & 0.08 & 0.40 & 0.04 & 0.34 & 0.14 & 0.32 \\
\addlinespace[2pt]
Permutation (valid) & oracle & 0.54 & 0.00 & 0.00 & 0.55 & 1.00 & 0.67 & 1.00 \\
 & MDM 20k & 0.53 & 0.53 & 0.00 & 0.55 & 1.00 & 0.67 & 1.00 \\
 & pert. & 0.29 & 0.56 & 0.02 & 0.28 & 0.57 & 0.41 & 0.54 \\
\addlinespace[2pt]
Markov (TV) & oracle & 0.74 & 0.98 & 0.14 & 0.73 & 0.60 & 0.61 & 0.11 \\
 & MDM 20k & 0.68 & 0.26 & 0.22 & 0.71 & 0.58 & 0.59 & 0.12 \\
 & pert. & 0.78 & 0.96 & 0.54 & 0.80 & 0.65 & 0.76 & 0.56 \\
\bottomrule
\end{tabular}
\caption{Sampled complete decoding ($N=1000$ per cell, $k=2$, $T=1$): validity (higher is better) or TV to $\pi$ (lower is better). Couplings preserve every marginal, so they can only act on the coordination gap: the Gumbel coupling copies values, which repairs Repeat and Markov and destroys Permutation; the rank coupling fails on the Markov oracle because it is discontinuous in the distributions (\cref{app:synthetic}). Against the exact laws, the sampled validities of the closed-form methods give 144 $z$-scores with mean $-0.04$ and largest absolute value $3.0$.}
\label{tab:syn-probes}
\end{table}

\section{Full Results of the Four Studies}
\label{app:results}
\label{sec:experiments}

This appendix reports the four studies summarized in \cref{fig:task,tab:tests} in the form in which they were registered. \Cref{tab:predictions} sets each prediction of \cref{sec:theory} beside its evidence, with the numbers and with every analysis marked as preregistered or post hoc. The hypotheses, the analysis code, and the verdict procedure were frozen before the confirmatory data were collected (\cref{app:prereg}). Each subsection states the hypotheses it tests and the result; \cref{tab:verdicts} collects the verdicts for CoDA, \cref{sec:exp-second} reports the separately registered study of LLaDA, \cref{sec:exp-third} the study of the price of exactness, and \cref{sec:exp-fourth} the replication on a second task family. The theorems of \cref{sec:theory} were sharpened after the first two studies had been registered; references to them below are to their present form.

\begin{table*}[t]
\caption{Each prediction of \cref{sec:theory} beside its evidence from the four studies (Studies~3 and~4 ran on LLaDA only, Study~4 on GSM8K; all others on HumanEval). \emph{Pre}: preregistered test and its verdict; \emph{desc}: descriptive analysis named in a plan; \emph{post}: post hoc analysis of recorded fields. Values are for $k=4$\,/\,$k=8$ positions per call, with 95\% problem-bootstrap intervals in brackets; contrasts in pass@1 points; per-step quantities over the states visited by greedy parallel decoding (LLaDA: weighted by the stratified design).}
\label{tab:predictions}
\centering
\footnotesize
\setlength{\tabcolsep}{4pt}
\renewcommand{\arraystretch}{1.12}
\begin{tabular}{@{}>{\raggedright\arraybackslash}p{0.25\textwidth}>{\raggedright\arraybackslash}p{0.07\textwidth}>{\raggedright\arraybackslash}p{0.255\textwidth}>{\raggedright\arraybackslash}p{0.37\textwidth}@{}}
\toprule
Prediction & Result & CoDA 1.7B Instruct & LLaDA 8B Instruct\\
\midrule
Under greedy decoding the loss is all conditioning ($\Dco=0$, $\Dcn>0$) & \ref{prop:regimes}b, \ref{cor:task} & $\Dcn=23.0$ $[14.0,32.0]$\,/\,$27.0$ $[19.0,36.0]$; pre, H2 supported & $22.5$ $[10.0,35.0]$\,/\,$27.5$ $[15.0,42.5]$; pre, H2 supported. GSM8K: $0.0$\,/\,$20.8$; pre, F1 undetermined\\
Coordination share of $\Gtot_T$ tends to 0 as $T\to0$ & \ref{thm:lowT}a & $.71,.34,.04$\,/\,$.70,.34,.07$ at $T=1,.5,.2$; pre, H3 supported & $.72,.35,.06$\,/\,$.71,.39,.08$; pre, H3 supported. GSM8K: $.67,.35,-.01$\,/\,$.76,.41,.07$; pre, F3 supported\\
$\Gcn_T$ grows like $1/T$ (factor $2.5$ from $T=.5$ to $.2$) where greedy decodings disagree, and vanishes elsewhere & \ref{thm:lowT}b,c & not recorded & disagreeing blocks $\times2.84$\,/\,$\times2.69$ (pre, M1 supported), other blocks $\times0.38$\,/\,$\times0.08$; positions $\times3.01$\,/\,$\times3.06$ vs.\ $\times0.36$\,/\,$\times0.19$ (post)\\
Slope $T\,\KL(\Pseqb_j\|Q_j)\to\dfc_j\ge$ round-start margin & \ref{thm:lowT}b & two confident blocks: $T\KL_j=7.00,6.88$\,/\,$5.44$ vs.\ margins $6.88,6.75$\,/\,$5.44$ (post) & $T\KL_j\ge0.8\times$margin at $T=.2$ for 78\% $[69,86]$\,/\,91\% $[87,94]$ of disagreeing positions (post)\\
Disagreeing positions carry the conditioning gap & \ref{thm:lowT} & not recorded & 7\%\,/\,15\% of positions carry 91\%\,/\,89\% of $\Gcn$ at $T=.2$ (post)\\
A $0.9$ confidence threshold ($m\le8$) screens $\Gcn$ for consistent models, and need not otherwise & \ref{prop:observe}b,c & screened blocks carry 12\%\,/\,2\% of $\Gcn$ at $T=.2$, each from one block (post) & 0 of 61\,/\,16 screened blocks disagree, vs.\ 29\%\,/\,49\% of others (post); screened blocks carry $<0.1\%$ of $\Gcn$ (pre, M2 supported)\\
Entropy tracks $\Gtot$; $\Gcn$ needs a conditioned query & \ref{prop:observe}a,c & Spearman $.56$--$.92$; partial, draft sensitivity, $.31$--$.78$; pre, H4 undetermined & Spearman $\ge.70$; partial $\ge.25$; pre, H4 supported\\
Speculative verification is exact; under greedy decoding it costs $|\Dset|+\mathbf{1}[m\notin\Dset]$ stages, and no single-path sampler fewer & \ref{thm:duality}a,b & not run & 20 of 20 greedy outputs equal those of $\Pseq$ (pre, check), at $1.08$\,/\,$1.64$ stages per block vs.\ $3$\,/\,$7$. GSM8K: 20 of 20, at $1.07$\,/\,$1.42$\\
Exact decoding recovers what parallel decoding loses ($T=.5$) & \ref{thm:duality}a & not run & exact minus parallel: $+23.3$ $[10.0,40.0]$\,/\,$+36.7$ $[20.0,53.3]$; pre, E2 supported. GSM8K: $+4.2$\,/\,$+37.5$; pre, F2 undetermined\\
Conditioning share of the price, $\sum_j t_j/\sum_j\rho_j(Q)$, tends to 1 as $T\to0$ & \ref{thm:duality}c,d & not run & $.59,.80,.97$\,/\,$.58,.78,.97$ at $T=1,.5,.2$; pre, E4 supported. GSM8K: $.60,.81,.97$\,/\,$.56,.77,.95$; pre, F4 supported\\
The price sits on disagreements: $\rho_j(Q)\to\mathbf{1}[j\in\Dset]$ & \ref{thm:duality}c,d & not run & at $T=.2$, $\hat\rho_j=.84$\,/\,$.86$ on $\Dset$, $.02$\,/\,$.03$ off $\Dset$; pre, E5 supported. GSM8K: $.83$\,/\,$.84$, $.01$\,/\,$.02$; pre, F5 supported\\
\bottomrule
\end{tabular}
\end{table*}

\begin{table*}[t]
\centering
\small
\caption{Preregistered verdicts on the confirmatory run (CoDA 1.7B Instruct, HumanEval 64--163 and confirmatory probes), by the frozen procedure of \cref{app:prereg}: $p_{\text{sup}}$ is the largest one-sided bootstrap $p$-value over a hypothesis's components and $p_{\text{con}}$ the Bonferroni-adjusted smallest opposite-direction $p$-value; Holm's procedure at level $0.05$ is applied across the seven tests. A hypothesis with a part that could not be evaluated has no $p_{\text{sup}}$.}
\label{tab:verdicts}
\begin{tabular}{llrrl}
\toprule
& Prediction & $p_{\text{sup}}$ & $p_{\text{con}}$ & Verdict\\
\midrule
H1 & share larger at $T{=}1$ than $T{=}0.2$; $\Dcn>\Dco$ at $T{=}0.2$, $\Dco>\Dcn$ at $T{=}1$ & 0.4466 & $1$ & undetermined\\
H2 & $\Dcn>0$ at $T\in\{0,0.2\}$ & 0.0001 & $1$ & supported\\
H3 & per-step share decreases from $T{=}1$ to $0.5$ to $0.2$ & 0.0001 & $1$ & supported\\
H4 & entropy tracks $\widehat{\Gtot}$; draft sensitivity tracks $\widehat{\Gcn}$ given entropy & 0.0719 & $1$ & undetermined\\
H5(i) & couplings: identical at $T{=}0$; Gumbel effects on probes & -- & $1$ & undetermined\\
H5(ii) & reconditioning beats parallel at $T{=}0$ & 0.0055 & $1$ & supported\\
H6 & lower margin$/T$, larger coordination share at $T{=}1$ & 0.0001 & $1$ & supported\\
\bottomrule
\end{tabular}
\end{table*}

\subsection{Setup}
\label{sec:exp-setup}

\paragraph{Model.} CoDA 1.7B Instruct \citep{chen2025coda}, a masked diffusion language model adapted from an autoregressive checkpoint, at a pinned revision, in bf16 on one NVIDIA L4 GPU; it passes the readout, bidirectionality, batch, and baseline gates of \cref{app:instruments} (\cref{app:details}). A second model, LLaDA 8B Instruct, was registered and analysed separately (\cref{sec:exp-second}).

\paragraph{Tasks.} HumanEval with unit-test pass@1: problems 0--63 for development and 64--163 for confirmation. Dependency probes: four prompt families with checkable outputs, chosen to separate the gaps: repeating one freely chosen word (dependence through identity), writing a random permutation (dependence through exclusion), copying a given sequence (no freedom, so no coordination), and writing a correct sum of two freely chosen digits (dependence of one position on two others); 25 prompts per family from a confirmatory seed, replies prefilled with \texttt{Answer:}. A probe family is analysed only if adaptive sequential greedy decoding produces a valid output on at least 80\% of its prompts.

\paragraph{Decoding.} Schedules: the $k\in\{4,8\}$ most confident positions per call, and a confidence threshold of $0.9$ \citep{wu2025fastdllm} capped at 8 positions per call, within left-to-right windows of 32 positions. The threshold schedule commits only high-margin positions and serves as the contrast that \cref{rem:margins} and \cref{prop:observe}(b) predict. Transforms: greedy, and temperatures $T\in\{0.2,0.5,1\}$ with nucleus $0.95$, with two seeds per problem at positive temperature. Generation length 512 for code and 48 for probes.

\paragraph{Per-step diagnostics.} All round-start states of greedy parallel decoding on the first 20 confirmatory problems, at $k\in\{4,8\}$ (989 and 568 states), each evaluated at $T\in\{1,0.5,0.2\}$ with $M=16$ sequential chains, using the point estimate $\widehat{\Gco}=\widehat{\Gtot}-\widehat{\Gcn}_{\mathrm{jk}}$ calibrated in \cref{app:estimators}.

\paragraph{Inference.} Differences are paired across policies and resampled over problems (10{,}000 bootstrap resamples; seeds averaged within a problem). Each hypothesis is a conjunction of directional components; the verdict procedure applies Holm's correction across seven tests (\cref{app:prereg}). Stages and rows per generated token and the measured compute (25 L4 GPU-hours for the confirmatory run) are in \cref{app:details}.

\subsection{Validating the instruments on models with known ground truth}
\label{sec:exp-synthetic}

\begin{figure*}[t]
\centering
\includegraphics[width=\textwidth]{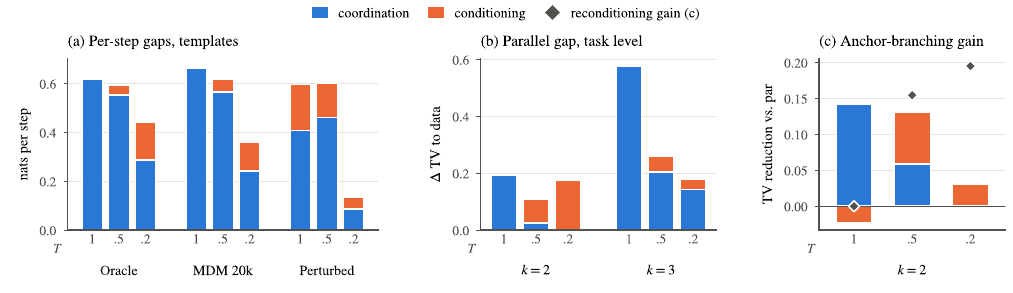}
\caption{Exact decompositions on the templates family (all values enumerated, no sampling). (a)~Per-step gaps, each bar averaged over 60 states for each block size $m\in\{2,3,4\}$: the consistent oracle has no conditioning gap at $T=1$ and acquires one as $T$ falls, the model trained for 20k steps behaves alike, and the perturbed (inconsistent) model has a conditioning gap already at $T=1$. (b)~Task-level split of the loss of parallel decoding relative to its sequential counterpart (total variation of complete outputs to $\pi$; oracle). With $k=2$ the conditioning share is 0\%, 77\%, and 99.7\% at $T=1,0.5,0.2$; with $k=3$, whose third position has a small margin, coordination still carries 80\% at $T=0.2$. (c)~Gain of anchor branching over parallel decoding, split into coordination (shared vs.\ independent branch) and conditioning (independent branch vs.\ parallel decoding), and gain of reconditioning (diamonds); oracle, $k=2$.}
\label{fig:synthetic}
\end{figure*}

We train small masked diffusion models on five synthetic families whose joint law $\pi$ is known exactly (\cref{app:synthetic}), add the exact conditionals of $\pi$ (a consistent model) and a perturbation of them (an inconsistent model), and compute every block law by enumeration. On these families the output laws of complete decoding under $\Pseq$, $\Psur$, $\Ppar$, reconditioning, and anchor branching can also be enumerated, so the task-level terms of \cref{eq:telescope} are exact. \Cref{fig:synthetic} shows the templates family, the only one whose conditionals have unique maximizers; all families are reported in \cref{app:synthetic}.

\paragraph{Result.} The instruments behave as the theory requires. The identity of \cref{thm:decomp} holds to $1.6\times10^{-14}$ nats over 16{,}200 state evaluations, and the sampled decoder agrees with the enumerated output laws (144 validity cells: mean $z=-0.04$, largest $|z|=3.0$; \cref{tab:syn-probes}). For the consistent oracle at $T=1$ the conditioning gap is zero in every family and the surrogate and parallel policies have identical output laws; the trained models are close to this at $T=1$ (at most $0.06$ nats of conditioning gap, $0.006$ after 20k steps). Beyond these checks, three results bear on the questions of \cref{sec:exp-anatomy,sec:exp-temperature,sec:exp-attribution}. (i)~Temperature moves the gap from coordination to conditioning even for a consistent model, but only where conditionals have unique maximizers: on templates the task-level conditioning share rises from 0\% to 99.7\% (\cref{fig:synthetic}b), while families with tied conditionals keep their coordination gap at every temperature (\cref{rem:margins}). (ii)~Block size interacts with temperature through margins: at $T=0.2$ the two-position blocks of templates are in the conditioning regime and the three-position blocks are not. (iii)~The attribution separates mechanisms that a single score conflates: with $k=2$, the gain of anchor branching comes entirely from coordination at $T=1$ (its conditioning part is slightly negative) and almost entirely from conditioning at $T=0.2$, and reconditioning gains nothing at $T=1$, where the oracle has no conditioning gap, while at $T=0.2$ it recovers more than the conditioning share of the gap (\cref{fig:synthetic}c). The trained models also show what the reference measures: the 4-layer model never learns parity (sequential validity $0.49$), so its gaps are zero although its outputs are wrong; $\Gtot$ is the cost of parallelism relative to the model, not the model's error.

\subsection{The anatomy of the parallelization gap}
\label{sec:exp-anatomy}

\paragraph{Hypotheses.} \textbf{H1}: for $k\in\{4,8\}$, the coordination share $\Dco/(\Dco+\Dcn)$ is larger at $T=1$ than at $T=0.2$, and the dominant term switches from conditioning at $T=0.2$ to coordination at $T=1$. \textbf{H2}: at $T\in\{0,0.2\}$, $\Dcn$ is positive with a 95\% interval excluding zero for $k\ge4$.

\begin{figure*}[t]
\centering
\includegraphics[width=\textwidth]{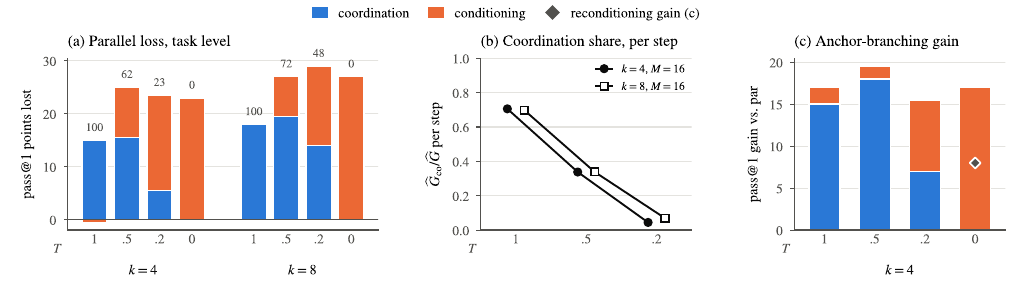}
\caption{Confirmatory run (CoDA 1.7B Instruct, HumanEval 64--163). (a)~Task-level split of the loss of parallel decoding against its sequential counterpart; numbers above the bars are the coordination share in percent, clipped to $[0,100]$. At $T=1$ the surrogate and parallel decoding are both near zero pass@1, so the share there is bounded by the floor. (b)~Per-step coordination share over 989 ($k=4$) and 568 ($k=8$) visited states. (c)~Gain of anchor branching over parallel decoding at $k=4$, split into the part carried by the shared branch and the part carried by changed marginals, and the gain of reconditioning at $T=0$ (diamond).}
\label{fig:anatomy}
\end{figure*}

\begin{table}[t]
\centering
\small
\caption{Pass@1 (\%) of every policy on the confirmatory problems (HumanEval 64--163, CoDA 1.7B Instruct), by temperature; two seeds per problem at $T>0$. At $T=0$ the surrogate equals the sequential counterpart and the independent anchor equals the shared one (\cref{prop:regimes}b); both were run on 10 problems as a check and gave identical outputs. Reconditioning was run at $T=0$ only (H5(ii)).}
\label{tab:main}
\setlength{\tabcolsep}{4pt}
\begin{tabular}{lrrrr}
\toprule
Policy & $T{=}0$ & $T{=}0.2$ & $T{=}0.5$ & $T{=}1$\\
\midrule
Adaptive sequential $\Pada$ & 32.0 & 34.5 & 33.5 & 22.5\\
\midrule
\multicolumn{5}{l}{\emph{fixed $k=4$}}\\
\quad Seq.\ counterpart $\Pseq$ & 30.0 & 32.0 & 30.5 & 15.0\\
\quad Surrogate $\Psur$ & 30.0 & 26.5 & 15.0 & 0.0\\
\quad Parallel $\Ppar$ & 7.0 & 8.5 & 5.5 & 0.5\\
\quad Anchor, shared & 24.0 & 24.0 & 25.0 & 17.5\\
\quad Anchor, independent & 24.0 & 17.0 & 7.0 & 2.5\\
\quad Reconditioning & 15.0 & -- & -- & --\\
\midrule
\multicolumn{5}{l}{\emph{fixed $k=8$}}\\
\quad Seq.\ counterpart $\Pseq$ & 28.0 & 30.5 & 28.0 & 18.0\\
\quad Surrogate $\Psur$ & 28.0 & 16.5 & 8.5 & 0.0\\
\quad Parallel $\Ppar$ & 1.0 & 1.5 & 1.0 & 0.0\\
\quad Anchor, shared & 17.0 & 18.0 & 12.5 & 7.5\\
\quad Anchor, independent & 17.0 & 7.5 & 2.5 & 1.0\\
\quad Reconditioning & 6.0 & -- & -- & --\\
\midrule
\multicolumn{5}{l}{\emph{threshold $0.9$, cap 8}}\\
\quad Seq.\ counterpart $\Pseq$ & 35.0 & 35.5 & 34.5 & 19.5\\
\quad Surrogate $\Psur$ & 35.0 & 36.0 & 35.5 & 16.0\\
\quad Parallel $\Ppar$ & 35.0 & 36.5 & 36.5 & 16.5\\
\bottomrule
\end{tabular}
\end{table}

\begin{table*}[t]
\centering
\small
\caption{Task-level split of the loss of parallel decoding against its sequential counterpart on the confirmatory problems (pass@1 points; paired problem-bootstrap 95\% intervals; seeds averaged within a problem). The share is $\Dco/(\Dco+\Dcn)$, clipped to $[0,100]\%$ and omitted when the loss is below 5 points. At $T=1$ the surrogate and parallel decoding are both near zero pass@1, so the task-level share there is bounded by the floor; the per-step share (\cref{sec:exp-temperature}) is not.}
\label{tab:decomp}
\begin{tabular}{llrrrllr}
\toprule
Schedule & $T$ & $\Pseq$ & $\Psur$ & $\Ppar$ & $\Dco=\Pseq-\Psur$ & $\Dcn=\Psur-\Ppar$ & share\\
\midrule
fixed $k=4$ & 0 & 30.0 & 30.0 & 7.0 & 0.0 {\scriptsize[0.0, 0.0]} & 23.0 {\scriptsize[14.0, 32.0]} & 0\%\\
 & 0.2 & 32.0 & 26.5 & 8.5 & 5.5 {\scriptsize[1.0, 10.0]} & 18.0 {\scriptsize[11.0, 25.5]} & 23\%\\
 & 0.5 & 30.5 & 15.0 & 5.5 & 15.5 {\scriptsize[9.0, 23.0]} & 9.5 {\scriptsize[4.0, 15.5]} & 62\%\\
 & 1 & 15.0 & 0.0 & 0.5 & 15.0 {\scriptsize[9.5, 21.0]} & $-$0.5 {\scriptsize[$-$1.5, 0.0]} & 100\%\\
\midrule
fixed $k=8$ & 0 & 28.0 & 28.0 & 1.0 & 0.0 {\scriptsize[0.0, 0.0]} & 27.0 {\scriptsize[19.0, 36.0]} & 0\%\\
 & 0.2 & 30.5 & 16.5 & 1.5 & 14.0 {\scriptsize[8.0, 20.5]} & 15.0 {\scriptsize[9.0, 22.0]} & 48\%\\
 & 0.5 & 28.0 & 8.5 & 1.0 & 19.5 {\scriptsize[12.5, 27.0]} & 7.5 {\scriptsize[3.0, 12.5]} & 72\%\\
 & 1 & 18.0 & 0.0 & 0.0 & 18.0 {\scriptsize[12.0, 24.5]} & 0.0 {\scriptsize[0.0, 0.0]} & 100\%\\
\midrule
threshold $0.9$, cap 8 & 0 & 35.0 & 35.0 & 35.0 & 0.0 {\scriptsize[0.0, 0.0]} & 0.0 {\scriptsize[$-$3.0, 3.0]} & --\\
 & 0.2 & 35.5 & 36.0 & 36.5 & $-$0.5 {\scriptsize[$-$2.5, 1.5]} & $-$0.5 {\scriptsize[$-$3.5, 2.5]} & --\\
 & 0.5 & 34.5 & 35.5 & 36.5 & $-$1.0 {\scriptsize[$-$6.5, 4.0]} & $-$1.0 {\scriptsize[$-$6.0, 4.0]} & --\\
 & 1 & 19.5 & 16.0 & 16.5 & 3.5 {\scriptsize[$-$2.5, 9.5]} & $-$0.5 {\scriptsize[$-$7.0, 6.0]} & --\\
\bottomrule
\end{tabular}
\end{table*}

\paragraph{Result.} Under greedy decoding the loss of parallel decoding is all conditioning, as \cref{prop:regimes}(b) requires: $23.0$ $[14.0,32.0]$ pass@1 points at $k=4$ and $27.0$ $[19.0,36.0]$ at $k=8$ (\cref{tab:decomp}). At $T=0.2$ conditioning remains the larger term at $k=4$ ($18.0$ $[11.0,25.5]$ against $5.5$ $[1.0,10.0]$); at $k=8$ the two terms are tied ($15.0$ $[9.0,22.0]$ and $14.0$ $[8.0,20.5]$). The coordination share rises with temperature at both block sizes, from $0$ at $T=0$ to $23$ and $62\%$ at $T=0.2$ and $0.5$ with $k=4$, and to $48$ and $72\%$ with $k=8$; between $T=0.2$ and $T=1$ it rises by $0.80$ $[0.62,1.00]$ and $0.52$ $[0.35,0.68]$. H2 is supported. H1 is undetermined: five of its six components hold with $p\le0.003$, and the sixth, conditioning larger than coordination at $k=8$ and $T=0.2$, does not ($1.0$ $[-8.5,10.5]$ points, $p=0.45$); no component points the other way. Two features of the data bound these numbers. The confirmatory problems are harder for this model than the development problems (adaptive sequential greedy pass@1 $32\%$ against $70\%$), so parallel decoding sits near zero at $k=8$, which caps the conditioning term there; and at $T=1$ the surrogate and parallel decoding are both near zero, so the task-level share at $T=1$ reflects the floor, while the per-step share of \cref{sec:exp-temperature} does not. Scheduling costs $2$ to $5.5$ points at $T\le0.5$ (the interval excludes zero only at $k=8$, $T=0.5$) and $7.5$ and $4.5$ points at $T=1$. The capped threshold schedule loses nothing at $T\le0.5$: its parallel policy scores $35.0$--$36.5\%$ against $34.5$--$35.5\%$ for its sequential counterpart (\cref{tab:main}), and it loses 3 points at $T=1$.

\subsection{Temperature moves the gap}
\label{sec:exp-temperature}

\paragraph{Hypotheses.} \textbf{H3}: the coordination share $\widehat{\Gco}/\widehat{\Gtot}$, averaged over visited states, decreases monotonically from $T=1$ to $T=0.2$. \textbf{H6} (revised after the development pilot, \cref{app:prereg}): at $T=1$, among visited states that carry a gap, the coordination share decreases with the block's second-smallest top-two log-margin divided by $T$ (\cref{rem:margins}).

\paragraph{Result.} Per step, the coordination share falls from $0.71$ to $0.34$ to $0.04$ at $k=4$ and from $0.70$ to $0.34$ to $0.07$ at $k=8$ as $T$ goes from $1$ to $0.5$ to $0.2$ (\cref{fig:anatomy}b); every step of this decrease has $p=0.0001$, the smallest value the bootstrap can give, so H3 is supported. The InfoNCE lower bound gives the same ordering ($0.62$, $0.29$, $0.04$ and $0.59$, $0.29$, $0.06$). The total per-step gap is smallest at $T=0.5$ ($0.35$ and $1.41$ nats, against $0.54$ and $2.44$ at $T=1$ and $0.62$ and $2.36$ at $T=0.2$), because coordination falls and conditioning rises as $T$ decreases. H6 is supported: at $T=1$, among states with a gap above $0.05$ nats, the coordination share falls with the margin over $T$ (Spearman $-0.26$ $[-0.36,-0.14]$ at $k=4$ and $-0.31$ $[-0.41,-0.23]$ at $k=8$).

\subsection{Where the conditioning gap arises}
\label{sec:exp-where}

\begin{figure*}[t]
\centering
\includegraphics[width=\textwidth]{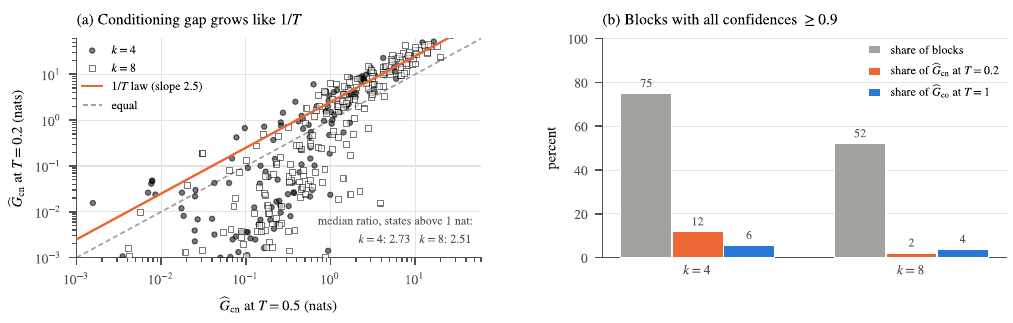}
\caption{Where the conditioning gap arises (exploratory; the visited states of \cref{fig:anatomy}b). (a)~Conditioning gap of the same state at $T=0.5$ and $T=0.2$, with the line of a $1/T$ law (factor $2.5$); the median factor in the panel is over states whose gap at $T=0.2$ exceeds 1 nat, a selection that inflates it (\cref{sec:exp-where}). (b)~Blocks in which every position has round-start confidence at least $0.9$, as a share of all blocks and of the summed gaps.}
\label{fig:mechanism}
\end{figure*}

This analysis was not preregistered. On visited states paired across temperatures, the conditioning gap is concentrated: $6\%$ of blocks at $k=4$ and $16\%$ at $k=8$ have a gap above 1 nat at $T=0.2$, and they carry $98\%$ and $99\%$ of its sum. On these blocks the gap at $T=0.2$ is a median $2.73$ and $2.51$ times the gap at $T=0.5$, close to the factor $2.5$ of a $1/T$ law (\cref{fig:mechanism}a), but the blocks were selected by their gap at $T=0.2$, which inflates the ratio. Selected by a criterion that does not depend on the temperature, a smallest top-two log-margin below $0.5$ nats (and a gap above $0.01$ nats at $T=0.5$), the median factor is $1.97$ and $1.87$. \Cref{thm:lowT} predicts growth in proportion to $1/T$ only where greedy parallel and greedy sequential decoding of the block disagree, which these diagnostics did not record, so the data do not test it; the second study records it and confirms the prediction there (\cref{sec:exp-second}). These blocks contain a near tie: their smallest top-two log-margin at round start has median $0.38$ and $0.31$ nats, against $6.25$ and $4.12$ in the other blocks. Blocks in which every position has round-start confidence at least $0.9$, which a $0.9$ threshold would commit together, make up $75\%$ and $52\%$ of blocks but carry $12\%$ and $2\%$ of the conditioning gap at $T=0.2$ and $6\%$ and $4\%$ of the coordination gap at $T=1$ (\cref{fig:mechanism}b), consistent with the flat accuracy of the threshold schedule in \cref{tab:main}; on the second model this screening is a confirmatory result (M2).

\subsection{What one forward pass can see}
\label{sec:exp-signals}

\paragraph{Hypothesis.} \textbf{H4} (revised after the development pilot, \cref{app:prereg}): across visited states, the summed round-start entropy has Spearman correlation at least $0.5$ with $\widehat{\Gtot}$, and draft sensitivity has a positive partial correlation with $\widehat{\Gcn}$ given that entropy.

\paragraph{Result.} H4 is undetermined. Summed round-start entropy correlates with the total per-step gap at every block size and temperature (Spearman $0.82$, $0.69$, $0.56$ at $k=4$ and $0.92$, $0.80$, $0.70$ at $k=8$, for $T=1$, $0.5$, $0.2$), but at $k=4$ and $T=0.2$ the interval reaches below the preregistered $0.5$ ($[0.48,0.66]$). Given entropy, draft sensitivity predicts the conditioning gap at every setting (partial Spearman $0.31$ to $0.78$, every interval above zero), most strongly at $T=0.2$, where the conditioning gap dominates.

\subsection{Attributing decoding methods}
\label{sec:exp-attribution}

\paragraph{Hypothesis.} \textbf{H5}: (i) the rank and Gumbel couplings leave every output unchanged at $T=0$, and at $T>0$ the Gumbel coupling raises validity on the repeat probe, lowers it on the permutation probe, and leaves the copy probe unchanged (the rank coupling, which is discontinuous in the distributions, is reported without a prediction; \cref{app:synthetic}); (ii) reconditioning improves pass@1 over parallel decoding at $T=0$, where no coupling can.

\begin{table*}[t]
\centering
\small
\caption{Gains over parallel decoding on the confirmatory problems (pass@1 points, 95\% intervals). Anchor branching is split by its own surrogate, the independent-branch variant: the shared-branch part is carried by dependence within the call, the rest by changed marginals. Reconditioning was run at $T=0$, where every gain is a change of marginals (\cref{prop:regimes}b).}
\label{tab:attribution}
\begin{tabular}{lllllr}
\toprule
Schedule & $T$ & Anchor, total & of which dependence & of which marginals & Reconditioning\\
\midrule
fixed $k=4$ & 0 & 17.0 {\scriptsize[9.0, 25.0]} & 0.0 {\scriptsize[0.0, 0.0]} & 17.0 {\scriptsize[9.0, 25.0]} & 8.0 {\scriptsize[2.0, 14.0]}\\
 & 0.2 & 15.5 {\scriptsize[8.5, 23.0]} & 7.0 {\scriptsize[1.5, 13.0]} & 8.5 {\scriptsize[3.0, 14.5]} & --\\
 & 0.5 & 19.5 {\scriptsize[12.5, 27.5]} & 18.0 {\scriptsize[11.5, 24.5]} & 1.5 {\scriptsize[$-$3.0, 6.5]} & --\\
 & 1 & 17.0 {\scriptsize[11.5, 23.0]} & 15.0 {\scriptsize[9.5, 21.0]} & 2.0 {\scriptsize[0.0, 4.5]} & --\\
\midrule
fixed $k=8$ & 0 & 16.0 {\scriptsize[9.0, 24.0]} & 0.0 {\scriptsize[0.0, 0.0]} & 16.0 {\scriptsize[9.0, 23.0]} & 5.0 {\scriptsize[1.0, 10.0]}\\
 & 0.2 & 16.5 {\scriptsize[10.0, 23.5]} & 10.5 {\scriptsize[5.0, 16.5]} & 6.0 {\scriptsize[2.0, 11.0]} & --\\
 & 0.5 & 11.5 {\scriptsize[6.0, 17.5]} & 10.0 {\scriptsize[5.0, 15.5]} & 1.5 {\scriptsize[$-$0.5, 4.5]} & --\\
 & 1 & 7.5 {\scriptsize[3.0, 12.5]} & 6.5 {\scriptsize[2.5, 11.0]} & 1.0 {\scriptsize[0.0, 2.5]} & --\\
\bottomrule
\end{tabular}
\end{table*}

\paragraph{Result.} H5(ii) is supported: at $T=0$ reconditioning raises pass@1 over parallel decoding by $8.0$ $[2.0,14.0]$ points at $k=4$ and $5.0$ $[1.0,10.0]$ at $k=8$, which recovers $35\%$ and $19\%$ of the conditioning loss; couplings cannot change a greedy output (\cref{cor:interventions}b), and the rank and Gumbel couplings gave outputs identical to parallel decoding in 40 of 40 checks. Anchor branching recovers more, $17.0$ and $16.0$ points at $T=0$ ($74\%$ and $59\%$ of the loss), all through changed marginals. Its gain changes source with temperature, as the decomposition predicts (\cref{tab:attribution}): at $k=4$ the part carried by the shared branch grows from $0$ at $T=0$ to $7.0$ at $T=0.2$ and $18.0$ at $T=0.5$, while the part carried by changed marginals falls from $17.0$ to $8.5$ and $1.5$. H5(i) is undetermined: its probe parts could not be evaluated, because the repeat, permutation, and sum families failed the 80\% rule (adaptive sequential greedy validity $0.12$, $0.00$, and $0.00$; \cref{app:prereg}); on the copy family, the only one included, the Gumbel coupling left validity unchanged within the preregistered $\pm10$-point margin ($3.7$ $[-0.3,7.3]$ points).

\subsection{A second model, registered separately}
\label{sec:exp-second}

\paragraph{Design.} To test whether the regimes depend on the model, we registered a second study after the CoDA results and froze it before any data were collected on the new model (\cref{app:prereg}). LLaDA 8B Instruct \citep{nie2025llada} differs from CoDA in the two respects most likely to matter: it was trained from scratch rather than adapted from an autoregressive checkpoint, and it is about five times larger. It passes the readout gate with the prediction for position $i$ read at output $i$ (top-1 reconstruction $0.96$ against $0.01$), the bidirectionality gate, and the baseline gate (adaptive sequential greedy pass@1 $55.0$ on the first 40 problems, against the reported $49.4$). The design spends compute where the first study found evidence. Task-level cells run only at $T=0$, where the coordination gap is zero, and at $T=1$ with $k=4$; the interior temperatures are measured per step, where the measure is not bounded by the pass@1 floor. The reply is prefilled with the function's signature and docstring inside a code block, and decoding ends once the block closes, which cannot change the score because the score depends only on the first fenced block. Per-step states are stratified by their smallest top-two log-margin: states below 2 nats are always evaluated, the others with probability $1/4$ and Horvitz--Thompson weight $4$ \citep{horvitz1952}. Each stage is analysed after 40, 70, and 100 problems (8, 14, and 20 for the per-step diagnostics) and stops as soon as all its hypotheses are settled at the Haybittle--Peto boundary $p\le0.001$ \citep{haybittle1971,peto1976}. Besides the round-1 hypotheses that this design can test, the two regularities of \cref{sec:exp-where} became hypotheses. \textbf{M1}: where greedy sequential and greedy parallel decoding of a block disagree, the conditioning gap at least doubles from $T=0.5$ to $T=0.2$; \cref{thm:lowT} predicts a factor of $2.5$ in the limit. \textbf{M2}: blocks whose positions all have round-start confidence at least $0.9$ carry less than half as large a share of the conditioning gap at $T=0.2$ as of the visited blocks. The study took about 6 L4 GPU-hours, against 25 for the CoDA study on a model five times smaller (\cref{app:details}).

\begin{table*}[t]
\centering
\small
\caption{Preregistered verdicts for the second model (LLaDA 8B Instruct, HumanEval 64--163 in the registered order, and confirmatory probes; \cref{sec:exp-second}), by the frozen procedure of \cref{app:prereg} with Holm's correction across nine tests, next to the CoDA results of \cref{tab:verdicts}. Where two numbers are separated by a slash they are for $k=4$ and $k=8$. Pass@1 differences in points: H2 and H1 on the 40 problems of the first look, at which both stages stopped; H5(ii) on 100 problems. H3: per-step coordination share at $T=1$, $0.5$, $0.2$. H4: smallest Spearman correlation of entropy with $\widehat{\Gtot}$ and smallest partial correlation of draft sensitivity with $\widehat{\Gcn}$ over the six settings. H6: Spearman correlation. M1: median factor (\cref{thm:lowT} predicts 2.5 in the limit). M2: share of blocks, share of the conditioning gap. H5(i): identical outputs at $T=0$, and Gumbel minus parallel validity in points; the permutation family failed the 80\% rule.}
\label{tab:verdicts-r3}
\setlength{\tabcolsep}{4pt}
\begin{tabular}{@{}l>{\raggedright\arraybackslash}p{4.3cm}>{\raggedright\arraybackslash}p{4.0cm}rl>{\raggedright\arraybackslash}p{3.7cm}@{}}
\toprule
& Prediction & LLaDA 8B & $p_{\text{sup}}$ & Verdict & CoDA 1.7B\\
\midrule
H2 & $\Dcn>0$ at $T{=}0$ & 22.5 / 27.5 & 0.0001 & supported & 23.0 / 27.0; supported\\
H1 & $\Dco>\Dcn$ at $T{=}1$, $k{=}4$ & 16.3 & 0.0001 & supported & 15.5 (a component of H1)\\
H3 & per-step share falls, $T{=}1\to0.5\to0.2$ & 0.72, 0.35, 0.06 / 0.71, 0.39, 0.08 & 0.0001 & supported & 0.71, 0.34, 0.05 / 0.70, 0.34, 0.07; supported\\
H4 & entropy tracks $\widehat{\Gtot}$; draft tracks $\widehat{\Gcn}$ & $\ge$0.70; $\ge$0.25 & 0.0005 & supported & $\ge$0.56; $\ge$0.31; undetermined\\
H6 & smaller margin$/T$, larger share at $T{=}1$ & $-$0.25 / 0.01 & 0.5154 & undetermined & $-$0.26 / $-$0.31; supported\\
M1 & $\widehat{\Gcn}$ grows more than twofold from $T{=}0.5$ to $0.2$ where greedy decodings disagree & 2.84 / 2.69 & 0.0004 & supported & not tested\\
M2 & blocks with confidence ${\ge}0.9$ carry little $\widehat{\Gcn}$ at $T{=}0.2$ & 48\%, 0.017\% / 28\%, 0.0037\% & 0.0001 & supported & 75\%, 12\% / 52\%, 2\%; exploratory\\
H5(ii) & reconditioning beats parallel at $T{=}0$ & $-$1.0 / 0.0 & 1.0000 & undetermined & 8.0 / 5.0; supported\\
H5(i) & couplings: identical at $T{=}0$; Gumbel effects on probes & 40/40 identical; repeat $+$6.3; copy 0.0; perm excluded & -- & undetermined & copy $+$3.7; repeat and perm excluded; undetermined\\
\bottomrule
\end{tabular}
\end{table*}

\paragraph{Result.} Six of the nine tests support their hypotheses, three are undetermined, and none is contradicted (\cref{tab:verdicts-r3}). The regimes replicate almost number for number. Under greedy decoding the loss is all conditioning, $22.5$ $[10.0,35.0]$ and $27.5$ $[15.0,42.5]$ points with 4 and 8 positions per call (H2; CoDA: $23.0$ and $27.0$), and the per-step coordination share falls from $0.72$ to $0.35$ to $0.06$ at $k=4$ and from $0.71$ to $0.39$ to $0.08$ at $k=8$ as $T$ goes from $1$ to $0.5$ to $0.2$ (H3). At $T=1$ coordination is the larger task-level term by $16.3$ $[8.8,25.0]$ points, but as for CoDA this comparison sits at the floor: the surrogate and parallel decoding both score $0$, against $16.3$ for the sequential counterpart, so the per-step share of $0.71$ is the informative measurement at this temperature. Round-start entropy and draft sensitivity pass every component of H4, which was undetermined for CoDA (Spearman correlations at least $0.70$, partial correlations at least $0.25$).

\begin{figure}[t]
\centering
\includegraphics[width=\columnwidth]{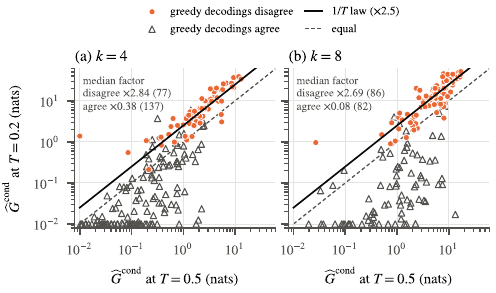}
\caption{Conditioning gap of the same state at $T=0.5$ and $T=0.2$ on LLaDA 8B Instruct, at states where greedy sequential and greedy parallel decoding of the block disagree (circles) and at the other evaluated states (triangles; states whose gap at $T=0.5$ is below $0.01$ nats are not shown). The solid line is the factor $2.5$ of a $1/T$ law; medians are weighted by the stratified design.}
\label{fig:disagree}
\end{figure}

The two new tests confirm the mechanism of \cref{sec:exp-where} and locate the $1/T$ law where \cref{thm:lowT} places it (\cref{fig:disagree}). Where greedy sequential and greedy parallel decoding of a block disagree, the conditioning gap grows by a median factor of $2.84$ and $2.69$ from $T=0.5$ to $T=0.2$ (M1), close to the $2.5$ of a $1/T$ law; where they agree, it shrinks (median factors $0.38$ and $0.08$), as \cref{thm:lowT}(c) predicts. At the level of positions (post hoc), the factor exceeds $2.5$ because $T$ times the gap has not reached its limit at $T=0.5$: its median rises from $0.75$ to $0.84$ nats for $k=4$ and from $0.83$ to $1.00$ for $k=8$ between $T=0.5$ and $0.2$, as the lower bound of \cref{thm:lowT}(b) tightens. Disagreement blocks are $15\%$ and $36\%$ of the visited states and carry $94\%$ and $97\%$ of the conditioning gap at $T=0.2$. Blocks that a $0.9$ threshold commits together make up $48\%$ and $28\%$ of the visited states and carry less than $0.1\%$ of the conditioning gap at $T=0.2$ and $1.4\%$ and $1.5\%$ of the coordination gap at $T=1$ (M2).

Three results do not carry over. Reconditioning does not beat parallel decoding on LLaDA ($-1.0$ $[-4.0,2.0]$ and $0.0$ points, H5(ii)): it changes $96\%$ and $100\%$ of the outputs without raising pass@1, whereas anchor branching still recovers $15.0$ of the $22.5$ points lost at $k=4$ and $5.0$ of $27.5$ at $k=8$ on the first 40 problems. H6 holds at $k=4$ (Spearman $-0.25$ $[-0.41,-0.04]$) but not at $k=8$ ($0.01$ $[-0.30,0.28]$). The permutation probe failed the 80\% rule (validity $0.56$), which leaves H5(i) undetermined; its evaluable parts went as predicted, with outputs identical at $T=0$ in 40 of 40 checks, the Gumbel coupling raising validity on the repeat probe by $6.3$ $[1.3,11.3]$ points, and the copy probe unchanged.

\subsection{The price of exactness, registered after the theorems}
\label{sec:exp-third}

\paragraph{Design.} The third study was registered after \cref{thm:duality} took its present form and frozen before any of its data (\cref{app:prereg}). It tests the predictions of the theorem that its proof does not settle, on LLaDA 8B Instruct at the revision, task format, and problem order of \cref{sec:exp-second}. Stage X0 decodes problems 1--10 greedily with speculative verification of the round-start drafts and with the sequential counterpart, at $k\in\{4,8\}$. Stage P computes the per-position price statistics at the round-start states of greedy parallel decoding on problems 21--30, which the second study did not diagnose, with its stratification and estimators and $T\in\{1,0.5,0.2\}$. The statistics are $\hat\rho_j$, the mean over the $M=16$ sequential chains $X\sim\Pseq$ of $\TV(Q_j,\Kc_j(X_{<j}))$; $\hat t_j$, the distance of the chains' mean conditional to $Q_j$; and $\hat\kappa_j$, the mean distance of each chain's conditional to that mean. They come from the chains that estimate the gaps, so they cost no forward passes. $\hat\rho_j$ is unbiased for $\rho_j(Q)$, and the plug-in $\hat t_j$ is biased upward where the chains' conditionals vary, most at $T=1$, which works against E4. Stage X5 decodes problems 1--30 at $T=0.5$ with nucleus $0.95$, with speculative verification and with parallel decoding, and runs the sequential counterpart on problems 1--10 as a check of exactness in distribution. The sampler evaluates each position once, at its committed prefix, and records the evaluations that a batched implementation would make. Three tests enter Holm's correction (\cref{tab:verdicts-r4}); the identity of greedy outputs is a check rather than a test, failed by a single mismatch. The study took under 1.5 L4 GPU-hours.

\begin{table*}[t]
\centering
\small
\caption{Preregistered tests of the third study (LLaDA 8B Instruct, HumanEval 64--163 in the registered order; \cref{sec:exp-third}), by the frozen procedure of \cref{app:prereg} with Holm's correction across three tests. Where two values are separated by a slash they are for $k=4$ and $k=8$. E2: pass@1 difference in points with its 95\% problem-bootstrap interval (30 problems). E4: conditioning share $\sum w\sum_j\hat t_j/\sum w\sum_j\hat\rho_j$ at $T=1$, $0.5$, $0.2$. E5: weighted mean of $\hat\rho_j$ at disagreement and at agreement positions, $T=0.2$ (problems 21--30).}
\label{tab:verdicts-r4}
\setlength{\tabcolsep}{4pt}
\begin{tabular}{@{}l>{\raggedright\arraybackslash}p{6.2cm}>{\raggedright\arraybackslash}p{5.4cm}rl@{}}
\toprule
& Prediction (\cref{thm:duality}) & LLaDA 8B & $p_{\text{sup}}$ & Verdict\\
\midrule
-- & under greedy decoding speculative verification returns the output of $\Pseq$ (a, check) & 20 of 20 (problem, $k$) pairs identical & -- & holds\\
E2 & at $T{=}0.5$, speculative verification beats parallel decoding in pass@1 (a) & +23.3 [10.0, 40.0] / +36.7 [20.0, 53.3] & 0.0007 & supported\\
E4 & the conditioning share of the price rises as $T$ falls from 1 to 0.5 to 0.2 (c, d) & 0.59, 0.80, 0.97 / 0.58, 0.78, 0.97 & 0.0001 & supported\\
E5 & at $T{=}0.2$, $\hat\rho_j$ at disagreement positions exceeds that at agreement positions by more than 0.5 (c, d) & 0.84 vs.\ 0.02 / 0.86 vs.\ 0.03 & 0.0001 & supported\\
\bottomrule
\end{tabular}
\end{table*}

\begin{table*}[t]
\centering
\small
\caption{Descriptive results of the third study. Top: complete decoding. Stages are sequential verification stages per block of at least two positions (the round-start call excluded), with 95\% problem-bootstrap intervals; calls are sequential model calls per generated token (round-start calls included); rows are single-sequence evaluations per generated token, as run (row-serial) and as a batched implementation would evaluate them. At $T=0.5$ the sequential counterpart ran on problems 1--10 only, next to speculative verification on the same problems, as a check of exactness in distribution. Bottom: per step, at the round-start states of greedy parallel decoding on problems 21--30 (166 and 95 evaluated states standing for 325 and 119), weighted by the stratified design: expected verification stages $S^\star(Q)$ and its greedy limit $|\Dset|+\mathbf{1}[m\notin\Dset]$; summed per-position price $\hat\rho_j$, its conditioning part $\hat t_j$ and coordination part $\hat\kappa_j$ (own chain included / left out), the conditioning share, $\hat\rho_j$ at disagreement and agreement positions, and the bound $1+\sqrt{(m-1)/2}\,\big(\sqrt{\widehat{\Gcn}}+\sqrt{\widehat{\Gco}}\big)$, which held at every state.}
\label{tab:results-r4}
\setlength{\tabcolsep}{5pt}
\begin{tabular}{@{}cclrrlrrr@{}}
\toprule
$T$ & $k$ & policy & problems & pass@1 & stages per block & calls & rows & rows (batched)\\
\midrule
0 & 4 & $\Pseq$ & 10 & 50.0 & 3.00 & 1.01 & 1.01 & 1.01\\
0 & 4 & speculative & 10 & 50.0 & 1.08 [1.04, 1.14] & 0.52 & 1.01 & 1.03\\
0 & 8 & $\Pseq$ & 10 & 40.0 & 7.00 & 1.01 & 1.01 & 1.01\\
0 & 8 & speculative & 10 & 40.0 & 1.64 [1.45, 1.88] & 0.34 & 1.01 & 1.22\\
\addlinespace
0.5 & 4 & $\Ppar$ & 30 & 6.7 & 0 & 0.26 & 0.26 & 0.26\\
0.5 & 4 & speculative & 30 & 30.0 & 1.14 [1.12, 1.16] & 0.54 & 1.00 & 1.05\\
0.5 & 4 & $\Pseq$ & 10 & 20.0 & 3.00 & 1.01 & 1.01 & 1.01\\
0.5 & 4 & speculative & 10 & 40.0 & 1.14 [1.09, 1.19] & 0.54 & 1.00 & 1.06\\
0.5 & 8 & $\Ppar$ & 30 & 0.0 & 0 & 0.13 & 0.13 & 0.13\\
0.5 & 8 & speculative & 30 & 36.7 & 1.85 [1.74, 2.00] & 0.36 & 1.01 & 1.31\\
0.5 & 8 & $\Pseq$ & 10 & 40.0 & 7.00 & 1.02 & 1.02 & 1.02\\
0.5 & 8 & speculative & 10 & 50.0 & 1.88 [1.72, 2.11] & 0.37 & 1.02 & 1.32\\
\bottomrule
\end{tabular}

\vspace{6pt}
\begin{tabular}{@{}ccrrrrrrrrr@{}}
\toprule
$k$ & $T$ & $S^\star$ & limit & $\sum\hat\rho_j$ & $\sum\hat t_j$ & $\sum\hat\kappa_j$ & share & $\hat\rho_j$ on $\Dset$ & $\hat\rho_j$ off $\Dset$ & bound\\
\midrule
4 & 1 & 1.27 & 1.11 & 0.493 & 0.291 & 0.403 / 0.429 & 0.59 & 0.64 & 0.128 & 2.27\\
4 & 0.5 & 1.15 & 1.11 & 0.285 & 0.229 & 0.151 / 0.161 & 0.80 & 0.71 & 0.049 & 1.74\\
4 & 0.2 & 1.12 & 1.11 & 0.235 & 0.228 & 0.047 / 0.050 & 0.97 & 0.84 & 0.021 & 1.70\\
\addlinespace
8 & 1 & 3.23 & 1.86 & 2.791 & 1.625 & 2.531 / 2.700 & 0.58 & 0.71 & 0.339 & 7.79\\
8 & 0.5 & 2.21 & 1.86 & 1.550 & 1.215 & 0.979 / 1.044 & 0.78 & 0.75 & 0.119 & 5.33\\
8 & 0.2 & 1.88 & 1.86 & 1.168 & 1.131 & 0.303 / 0.323 & 0.97 & 0.86 & 0.032 & 4.64\\
\bottomrule
\end{tabular}
\end{table*}

\paragraph{Result.} All three tests are supported, and the greedy outputs of speculative verification equal those of the sequential counterpart in all 20 (problem, $k$) pairs (\cref{tab:verdicts-r4}). Exactness is cheap where the greedy decodings agree: one verification stage sufficed for $94\%$ and $70\%$ of greedy blocks, and the intervals around the means of $1.08$ and $1.64$ stages per block (\cref{tab:results-r4}) contain the $1.10$ and $1.77$ that \cref{thm:duality}(b) gives on the states of the second study (a post hoc computation). At $T=0.5$, speculative verification and parallel decoding differ by $23.3$ and $36.7$ points, with $0.54$ and $0.36$ calls per generated token against $0.26$ and $0.13$. On problems 1--10, speculative verification solved four and five problems against two and four for the sequential counterpart; single runs on ten problems cannot separate these numbers, and exactness rests on \cref{thm:duality}(a), which the tests released with the code check against enumerated output laws of toy models. Per state, the conditioning part $\sum\hat t_j$ of the price is $0.291$ of $0.493$ at $T=1$ and $0.228$ of $0.235$ at $T=0.2$ for $k=4$ ($1.63$ of $2.79$ and $1.13$ of $1.17$ for $k=8$), and the coordination part $\sum\hat\kappa_j$ falls from $0.40$ to $0.05$ ($2.53$ to $0.30$), as \cref{thm:duality}(d) predicts. The expected stage count falls from $1.27$ and $3.23$ at $T=1$ to $1.12$ and $1.88$ at $T=0.2$, against greedy limits of $1.11$ and $1.86$. The bound $S^\star(Q)\le1+\sqrt{(m-1)/2}\,(\Gcn(\state)^{1/2}+\Gco(\state)^{1/2})$, evaluated with each state's gap estimates, held at every state but is loose: its weighted mean exceeds that of $S^\star(Q)$ by a factor of $1.5$ to $2.5$.

\subsection{A second task family}
\label{sec:exp-fourth}

\paragraph{Design.} The fourth study was registered after the third and frozen before any of its data (\cref{app:prereg}). It asks whether the tests supported on HumanEval are specific to code. It keeps the model, revision, transforms, schedules, statistics, and verdict code of the third study and changes the task to GSM8K \citep{cobbe2021gsm8k}, grade-school arithmetic word problems with a numeric answer. A chat prompt asks the model to reason step by step and to end with ``\#\#\#\# $\langle$number$\rangle$''; the answer is the first such number, else a boxed number, else the last number in the reply; a reply has 256 positions, decoded in windows of 32. The problems are the test problems in a fixed hash order. A format gate required the sequential counterpart with $k=4$ to solve at least 3 of the first 10 training problems; it solved 7. Each test repeats one that held on HumanEval, with the same statistic and code: F1 (H2 at $T=0$), the greedy loss of parallel decoding, and F2 (E2), speculative verification against parallel decoding at $T=0.5$ with nucleus $0.95$, on problems 1--24; F3 (H3), F4 (E4), and F5 (E5) per step, at the round-start states of greedy parallel decoding on problems 25--32. Speculative verification also ran under greedy decoding on problems 1--10, as the check of exactness. A last stage measured the wall-clock time $c(b)$ of one forward pass over $b=1,\dots,8$ copies of a round-start state (medians over 5 repetitions after 2 warm-up passes). Combined with the rows of every recorded verification stage, it estimates the time per token of an implementation that evaluates each stage in one batched call. The plan prescribes this estimate rather than an end-to-end timing because batched evaluation can change conditionals computed in reduced precision; a gate found no such change on this GPU. The five tests enter Holm's correction (\cref{tab:verdicts-r5}), with no interim looks.

\begin{table*}[t]
\centering
\small
\caption{Preregistered tests of the fourth study (LLaDA 8B Instruct on GSM8K test problems in the registered order; \cref{sec:exp-fourth}), by the frozen procedure of \cref{app:prereg} with Holm's correction across five tests. Each test repeats, with the same statistic and code, a test that was supported on HumanEval (named in parentheses). Where two values are separated by a slash they are for $k=4$ and $k=8$. F1, F2: pass@1 differences in points with 95\% problem-bootstrap intervals (problems 1--24). F3, F4: coordination share of the per-step gap and conditioning share of the price at $T=1$, $0.5$, $0.2$; the tests concern their changes. F5: weighted mean of $\hat\rho_j$ at disagreement and at agreement positions at $T=0.2$ (problems 25--32).}
\label{tab:verdicts-r5}
\setlength{\tabcolsep}{4pt}
\begin{tabular}{@{}l>{\raggedright\arraybackslash}p{6.0cm}>{\raggedright\arraybackslash}p{5.6cm}rl@{}}
\toprule
& Prediction & LLaDA 8B on GSM8K & $p_{\text{sup}}$ & Verdict\\
\midrule
-- & under greedy decoding speculative verification returns the output of $\Pseq$ (check) & 20 of 20 (problem, $k$) pairs identical & -- & holds\\
F1 & under greedy decoding, parallel decoding loses pass@1 (H2) & +0.0 [$-$16.7, 16.7] / +20.8 [0.0, 41.7] & 0.5947 & undetermined\\
F2 & at $T{=}0.5$, speculative verification beats parallel decoding (E2) & +4.2 [$-$12.5, 20.8] / +37.5 [20.8, 58.3] & 0.4089 & undetermined\\
F3 & the coordination share falls from $T{=}1$ to $0.5$ to $0.2$ (H3) & 0.67, 0.35, $-$0.01 / 0.76, 0.41, 0.07 & 0.0001 & supported\\
F4 & the conditioning share of the price rises as $T$ falls (E4) & 0.60, 0.81, 0.97 / 0.56, 0.77, 0.95 & 0.0001 & supported\\
F5 & at $T{=}0.2$, $\hat\rho_j$ at disagreement positions exceeds that elsewhere by more than $0.5$ (E5) & 0.83 vs.\ 0.01 / 0.84 vs.\ 0.02 & 0.0001 & supported\\
\bottomrule
\end{tabular}
\end{table*}

\begin{table*}[t]
\centering
\small
\caption{Descriptive results of the fourth study. Top: complete decoding of problems 1--24 (speculative verification under greedy decoding: problems 1--10). Stages, calls, and rows as in \cref{tab:results-r4}. Seconds per generated token: as run, with every evaluation in its own forward pass, and as estimated for an implementation that evaluates each verification stage in one batched call, from the measured time $c(b)$ of a forward pass over $b$ rows on the L4 used ($c(1),\dots,c(8)=0.16, 0.25, 0.37, 0.50, 0.64, 0.74, 0.89, 1.02$\,s, medians over 5 repetitions after 2 warm-up passes); the last column divides the estimate by that for $\Pseq$. Bottom: per step, at the round-start states of greedy parallel decoding on problems 25--32 (249 and 197 evaluated states standing for 504 and 287), weighted by the stratified design; columns as in \cref{tab:results-r4}. The bound held at every state.}
\label{tab:results-r5}
\setlength{\tabcolsep}{3.6pt}
\begin{tabular}{@{}cclrrlrrrrrr@{}}
\toprule
&&&&&&&& rows & \multicolumn{2}{c}{s/token} & \\
\cmidrule(lr){10-11}
$T$ & $k$ & policy & problems & pass@1 & stages per block & calls & rows & (batched) & run & batched & vs.\ $\Pseq$\\
\midrule
0 & 4 & $\Pseq$ & 24 & 54.2 & 3.00 & 1.01 & 1.01 & 1.01 & 0.167 & 0.162 & 1.00\\
0 & 4 & $\Ppar$ & 24 & 54.2 & 0 & 0.26 & 0.26 & 0.26 & 0.043 & 0.041 & 0.25\\
0 & 4 & speculative & 10 & 50.0 & 1.07 [1.04, 1.10] & 0.52 & 1.01 & 1.03 & 0.168 & 0.136 & 0.84\\
0 & 8 & $\Pseq$ & 24 & 58.3 & 7.00 & 1.02 & 1.02 & 1.02 & 0.170 & 0.163 & 1.00\\
0 & 8 & $\Ppar$ & 24 & 37.5 & 0 & 0.13 & 0.13 & 0.13 & 0.021 & 0.020 & 0.12\\
0 & 8 & speculative & 10 & 50.0 & 1.42 [1.34, 1.51] & 0.31 & 1.03 & 1.15 & 0.172 & 0.151 & 0.93\\
\addlinespace
0.5 & 4 & $\Ppar$ & 24 & 50.0 & 0 & 0.26 & 0.26 & 0.26 & 0.042 & 0.041 & --\\
0.5 & 4 & speculative & 24 & 54.2 & 1.09 [1.07, 1.11] & 0.53 & 1.02 & 1.05 & 0.167 & 0.138 & --\\
0.5 & 8 & $\Ppar$ & 24 & 20.8 & 0 & 0.13 & 0.13 & 0.13 & 0.021 & 0.020 & --\\
0.5 & 8 & speculative & 24 & 58.3 & 1.56 [1.47, 1.66] & 0.32 & 1.02 & 1.20 & 0.166 & 0.156 & --\\
\bottomrule
\end{tabular}

\vspace{6pt}
\begin{tabular}{@{}ccrrrrrrrrr@{}}
\toprule
$k$ & $T$ & $S^\star$ & limit & $\sum\hat\rho_j$ & $\sum\hat t_j$ & $\sum\hat\kappa_j$ & share & $\hat\rho_j$ on $\Dset$ & $\hat\rho_j$ off $\Dset$ & bound\\
\midrule
4 & 1 & 1.18 & 1.05 & 0.357 & 0.213 & 0.254 / 0.270 & 0.60 & 0.59 & 0.101 & 1.96\\
4 & 0.5 & 1.09 & 1.05 & 0.184 & 0.150 & 0.075 / 0.080 & 0.81 & 0.68 & 0.037 & 1.54\\
4 & 0.2 & 1.06 & 1.05 & 0.129 & 0.124 & 0.021 / 0.022 & 0.97 & 0.83 & 0.012 & 1.39\\
\addlinespace
8 & 1 & 2.39 & 1.43 & 1.782 & 0.990 & 1.471 / 1.569 & 0.56 & 0.69 & 0.213 & 5.33\\
8 & 0.5 & 1.69 & 1.43 & 0.926 & 0.713 & 0.492 / 0.525 & 0.77 & 0.73 & 0.074 & 3.61\\
8 & 0.2 & 1.46 & 1.43 & 0.653 & 0.622 & 0.134 / 0.143 & 0.95 & 0.84 & 0.021 & 3.02\\
\bottomrule
\end{tabular}
\end{table*}

\paragraph{Result.} The three per-step tests are supported, the two task-level tests are undetermined, and none is contradicted (\cref{tab:verdicts-r5}). Per step the replication is close. The coordination share falls from $0.67$ and $0.76$ at $T=1$ to $-0.01$ and $0.07$ at $T=0.2$ (HumanEval: from $0.72$ and $0.71$ to $0.06$ and $0.08$); the conditioning share of the price rises from $0.60$ and $0.56$ to $0.97$ and $0.95$ (from $0.59$ and $0.58$ to $0.97$); and at $T=0.2$, $\hat\rho_j$ is $0.83$ and $0.84$ at disagreement positions against $0.01$ and $0.02$ elsewhere ($0.84$ and $0.86$ against $0.02$ and $0.03$), over 39 and 75 states with a disagreement. The expected stage count falls from $1.18$ and $2.39$ at $T=1$ to $1.06$ and $1.46$ at $T=0.2$, against greedy limits of $1.05$ and $1.43$, and the bound of \cref{thm:duality} held at every state (\cref{tab:results-r5}). Speculative verification reproduced the greedy output of the sequential counterpart in all 20 (problem, $k$) pairs, with $1.07$ $[1.04,1.10]$ and $1.42$ $[1.34,1.51]$ stages per block and $0.52$ and $0.31$ sequential calls per generated token.

At the task level the block sizes part. With $k=8$, parallel decoding loses $20.8$ $[0.0,41.7]$ points to the sequential counterpart under greedy decoding and $37.5$ $[20.8,58.3]$ to speculative verification at $T=0.5$, as on HumanEval; with $k=4$ the greedy contrast is $0.0$ $[-16.7,16.7]$ and the contrast at $T=0.5$ is $4.2$ $[-12.5,20.8]$. Neither hypothesis is therefore supported, and under the plan's decision rule the paper states H2 and E2 for code only. Post hoc comparisons of the recorded outputs place the difference in the reward rather than in the gaps. Greedy decodings disagree as often on both tasks with $k=4$ and somewhat less often on GSM8K with $k=8$: under greedy decoding, speculative verification rejected $0.16$ and $0.61$ drafts per block on GSM8K, against $0.17$ and $0.83$ on HumanEval (Study~3), and the greedy outputs of parallel decoding and of the sequential counterpart differ in text on all 24 GSM8K problems and all 40 HumanEval problems of Study~2, at both block sizes. The problems whose correctness changed, however, went both ways on GSM8K (two each way with $k=4$; six against parallel decoding and one for it with $k=8$) and one way on HumanEval (nine and eleven, all against). By \cref{thm:decomp}(c), conditioning costs reward at first order through the main effects $g_j$ of the reward-to-go, and the gaps fix their weights, not their signs. A plausible reading, which these data do not test, is that a changed token usually breaks a program, while a changed step of a worked solution can lead towards the right number as well as away from it.

\paragraph{Wall-clock time.} On the L4, a forward pass over $b$ rows took $c(b)=0.16$, $0.25$, $0.37$, $0.50$, $0.64$, $0.74$, $0.89$, and $1.02$ seconds for $b=1,\dots,8$: each row beyond the first adds about three quarters of the time of a single pass. With every verification stage evaluated in one batched call, the recorded stages of speculative verification would take $0.136$ and $0.151$ seconds per generated token under greedy decoding, against $0.162$ and $0.163$ for the sequential counterpart and $0.041$ and $0.020$ for parallel decoding (\cref{tab:results-r5}). Exact decoding would thus save $16\%$ and $7\%$ of the sequential time, and parallel decoding $75\%$ and $88\%$. As run, with one row per pass, speculative verification took $0.168$ and $0.172$ seconds per token, no less than the sequential counterpart ($0.167$ and $0.170$). Halving the number of sequential calls (\cref{sec:evidence}) therefore saves wall-clock time only where a batched pass costs little more than a single one, which this GPU, at this model size and sequence length, does not provide.

\clearpage %
\section{Implementation Details}
\label{app:details}

\paragraph{Models and readout.} \Cref{tab:models} lists the checkpoints. For each, the mask token and the readout convention (prediction for position $i$ read at output $i$ or $i-1$) are verified by masked reconstruction of held-out code before any run: we mask $15\%$ of the tokens of 20 code snippets and require top-1 reconstruction accuracy above $0.5$ under one convention and a margin of at least $0.3$ over the other. A second gate masks one position and replaces every later position with the mask token; under causal attention the conditional at the masked position cannot change (the logits are bitwise identical), so we require a total variation above $10^{-3}$ in at least one of 16 such cases. Masking a single token to the right is not a valid test: on CoDA, whose attention is bidirectional, it moved a confidently predicted conditional by only $9\times10^{-5}$.

\begin{table*}[t]
\centering\small
\caption{Checkpoints, precision, and hardware. Reported accuracies are the developers' numbers; the reproduced column is filled by the readout and baseline gates. $^{\ast}$Adaptive sequential greedy decoding on the first 40 HumanEval problems, the preregistered gate; under the same prompts and extraction it is 70.3 on the 64 development problems, 32.0 on the 100 confirmatory problems, and 47.0 on all 164, so the comparison with the developers' number, obtained under their own protocol, is indicative only. All CoDA results reported here use bf16 on an L4; on a T4, CoDA runs in fp32, since fp16 produced non-finite logits. $^{\dagger}$The same gate with the prefilled reply of the second study (\cref{sec:exp-second}). Open-dCoder, Dream, and Dream-Coder are planned extensions, each to be registered separately before it is run.}
\label{tab:models}
\setlength{\tabcolsep}{4pt}
\begin{tabular}{lllll}
\toprule
Model & Hub identifier & GPU & precision & reported / reproduced\\
\midrule
Open-dCoder 0.5B & \texttt{fredzzp/open-dcoder-0.5B} & T4 or L4 & fp16 / bf16 & HumanEval 20.8 / --\\
CoDA 1.7B Instruct & \texttt{Salesforce/CoDA-v0-Instruct} & T4 or L4 & fp32 / bf16 & HumanEval 54.3 / 65.0$^{\ast}$\\
Dream-Coder 7B Instruct & \texttt{Dream-org/Dream-Coder-v0-Instruct-7B} & L4 & bf16 & -- / --\\
Dream 7B Instruct & \texttt{Dream-org/Dream-v0-Instruct-7B} & L4 & bf16 & HumanEval 57.9 / --\\
LLaDA 8B Instruct & \texttt{GSAI-ML/LLaDA-8B-Instruct} & L4 & bf16 & HumanEval 49.4 / 55.0$^{\dagger}$\\
\bottomrule
\end{tabular}
\end{table*}

\paragraph{Loading.} The models ship their own modeling code, written for specific versions of the \texttt{transformers} library, and two version-dependent behaviors would change the conditionals without any error. First, recent versions tie the output projection to the input embedding whenever the configuration says so; the CoDA configuration does, but its checkpoint stores a separately trained output projection. Second, recent versions check the attention implementation of every submodule, and CoDA's inner module declares none, so loading fails unless eager attention is requested; CoDA's attention calls bidirectional scaled dot-product attention itself, so the request does not change the computation. We therefore pin each checkpoint's revision and library version, load CoDA without tying and with the eager request, and, for every model, compare rows of the in-memory input embedding and output projection with the stored tensors after loading, restoring any that differ. CoDA reads the prediction for position $i$ at output $i-1$ and uses the mask token given in its configuration; both are confirmed by the readout gate. Its default attention kernel has no implementation on T4 GPUs, where we use the reference kernel. LLaDA reads the prediction for position $i$ at output $i$, with mask token 126336; its modeling code loads under \texttt{transformers} 4.57.6 (version 5 fails while loading it), and we use the revision resolved at the first load (\texttt{08b83a6}), which every later load must match. The settings and the outcome of each check are stored with every result file.

\paragraph{Prompts and scoring.} Instruct models receive the chat template of the checkpoint. HumanEval: the problem statement with the instruction to return the complete function in one Python code block. MBPP: the task text and its test assertions, with the same instruction. GSM8K: the question with the instruction to reason step by step and give the final number after \texttt{\#\#\#\#}. Code is extracted from the first fenced block, or from the raw output if there is none; if the extracted code does not define the entry point, it is appended to the prompt. Programs run in a separate interpreter with a 10\,s limit and a 2\,GB memory limit. The extraction rules are fixed before the confirmatory run and hashed into every result file. In the second study the user turn reads ``Complete the following Python function.'', the reply is prefilled with an opening code fence followed by the benchmark prompt (imports, signature, docstring), so that the model writes only the body, and the generation length is 256; decoding also ends when the fully committed prefix of the reply contains a closed code block, after which no continuation can change the extracted code.

\paragraph{Probes.} Repeat: choose one word from a list of five and write it three times. Permutation: write five given letters in a random order, each once. Copy: repeat a given sequence of seven digits. Sum: write \texttt{a + b = c} for two different digits of the model's choice. Each family has 25 prompts with different lists. Outputs are checked by regular expressions; a probe is analysed for a model only if adaptive sequential decoding at $T=0$ is valid on at least $80\%$ of its prompts.

\paragraph{Decoding implementation.} Generation uses a window of 32 positions that advances once all its positions are committed. Selection uses the untempered maximal probability; ties are broken by position. Sampling uses the transformed conditional restricted to at most 2048 values after nucleus truncation, renormalized in double precision; the number of rounds in which the cap binds is logged. The stop rule of \cref{app:instruments} applies to every policy.

\paragraph{Compute budget.} \Cref{tab:compute} lists the measured cost of the development run of CoDA 1.7B Instruct on one L4 GPU (24\,GB, bf16), summed over the per-record decoding times; for the stages that ran in one session, the wall-clock time agrees with this sum within 5\%. Per HumanEval problem (512 positions, window 32), adaptive sequential decoding takes 9.7\,s, parallel decoding 2.4\,s at $k=4$ and 1.2\,s at $k=8$, the capped threshold schedule 2.3\,s, and the surrogate 10.2\,s at $k=4$ and 11.5\,s at $k=8$, because of its $m(m-1)/2$ extra rows per call. On LLaDA 8B Instruct a forward pass of the second study's prompts (about 390 positions) takes $0.22$\,s on an L4, and outputs average 103 tokens.

\begin{table}[h]
\centering
\caption{Measured compute of the development and confirmatory runs of CoDA 1.7B Instruct and of the second study (LLaDA 8B Instruct), one L4 each. The per-step diagnostics of the second study are estimated from wall-clock time; all other rows are sums of per-record decoding times.}
\label{tab:compute}
\small
\begin{tabular}{llr}
\toprule
Stage & Scope & GPU hours\\
\midrule
Gates (readout, bidirectional, batch, baseline) & & 0.11\\
HumanEval grid, $T\in\{0,1\}$ & 64 problems, 42 configurations & 4.15\\
HumanEval grid, $T\in\{0.2,0.5\}$ & 64 problems, 42 configurations & 4.61\\
Probes, $T\in\{0,1\}$ & 100 prompts, 48 positions & 1.13\\
Probes, $T\in\{0.2,0.5\}$ & 100 prompts, 48 positions & 1.12\\
Per-step diagnostics & 6 problems, $k\in\{4,8\}$, 3 temperatures, $M=16$ & 0.24\\
Estimator calibration & 12 states, 3 temperatures, $M\le256$ & 0.18\\
\midrule
Development total & & 11.5\\
\midrule
Confirmatory HumanEval grid & 100 problems, 4 temperatures, 2 seeds at $T>0$ & 21.4\\
Confirmatory reconditioning & 100 problems, $T=0$ & 0.8\\
Confirmatory probes & 100 prompts, 4 temperatures, 2 seeds at $T>0$ & 1.6\\
Confirmatory per-step diagnostics & 20 problems, $k\in\{4,8\}$, 3 temperatures, $M=16$ & 1.2\\
\midrule
Confirmatory total & & 25.0\\
\midrule
Second study: gates and baseline & 40 development problems & 0.2\\
Second study: $T=0$, seq.\ and parallel & 40 problems (stopped at the first look) & 0.7\\
Second study: per-step diagnostics & 20 problems, stratified states & $\approx$1.3\\
Second study: $T=1$, $k=4$ & 40 problems, 2 seeds (stopped at the first look) & 1.4\\
Second study: $T=0$ attribution & 100 problems & 2.0\\
Second study: probes & 100 prompts; 50 for the couplings & 0.25\\
\midrule
Second study total & & $\approx$5.9\\
\bottomrule
\end{tabular}
\end{table}

\FloatBarrier

\section{Preregistered Analysis Plan}
\label{app:prereg}

The plan below is frozen, together with the code, prompts, extraction rules, and problem lists, before the confirmatory run; its hash is stored in every result file (\texttt{prereg/round1\_plan.yaml} in the code release).

\paragraph{Primary quantities.} Task-level contrasts $\Dsch,\Dco,\Dcn$ of \cref{eq:telescope} in pass@1 points (code), accuracy points (math), and validity points (probes), averaged over seeds within each problem; per-step estimates $\widehat{\Gtot}$, $\widehat{\Gcn}$ (jackknife corrected), and $\widehat{\Gco}=\widehat{\Gtot}-\widehat{\Gcn}$ in nats, with $M=16$ chains, on states visited by greedy parallel decoding.

\paragraph{Inference.} Paired bootstrap over problems with $10{,}000$ resamples; two-sided 95\% intervals; Holm correction across the six hypotheses within each model. A hypothesis is \emph{supported} for a model if its criterion holds with the corrected interval, \emph{contradicted} if the opposite holds with the corrected interval, and \emph{undetermined} otherwise. All three outcomes are reported for every model.

\begin{itemize}[leftmargin=*,itemsep=2pt,topsep=2pt]
\item[\textbf{H1}] (Restated after the second development run.) For fixed $k\in\{4,8\}$, on code and math: (a) the coordination share $\Dco/(\Dco+\Dcn)$ is larger at $T=1$ than at $T=0.2$, with a 95\% interval of the difference above zero; (b) the dominant term switches with temperature, $\Dcn-\Dco>0$ at $T=0.2$ and $\Dco-\Dcn>0$ at $T=1$. H1 is contradicted if the interval of (a) lies below zero or either part of (b) has its interval on the wrong side of zero. $T=0$ is excluded because $\Dco=0$ there by \cref{prop:regimes}.
\item[\textbf{H2}] At $T\in\{0,0.2\}$ and $k\ge4$, $\Dcn>0$.
\item[\textbf{H3}] The mean share $\widehat{\Gco}/\widehat{\Gtot}$ over visited states decreases from $T=1$ to $T=0.5$ to $T=0.2$.
\item[\textbf{H4}] (Revised after the development pilot.) Over visited states, the summed round-start entropy has Spearman correlation at least $0.5$ with $\widehat{\Gtot}$, and draft sensitivity has a positive partial Spearman correlation with $\widehat{\Gcn}$ given that entropy, with a 95\% problem-bootstrap interval excluding zero, at every temperature.
\item[\textbf{H5}] (i) Rank and Gumbel couplings give outputs identical to parallel decoding at $T=0$; at $T>0$ the Gumbel coupling raises validity on the repeat probe, lowers it on the permutation probe, and leaves the copy probe unchanged (the rank coupling and the sum probe are exploratory). (ii) Reconditioning exceeds parallel decoding at $T=0$ for $k\ge4$.
\item[\textbf{H6}] (Revised after the development pilot.) At $T=1$, over visited states whose total gap exceeds $0.05$ nats, the second-smallest untempered top-two log-margin of the block divided by $T$ has a negative Spearman correlation with $\widehat{\Gco}/\widehat{\Gtot}$, with a 95\% problem-bootstrap interval excluding zero (\cref{rem:margins}).
\end{itemize}

\paragraph{Exploratory analyses.} Spearman correlation between the second-smallest untempered top-two log-margin of a block divided by $T$ and $\widehat{\Gco}$ (expected negative, \cref{rem:margins}); the fraction of visited states with at least two positions within $T$ nats of a tie; the rank coupling on all probes.

\paragraph{Changes before freezing.} The synthetic validation (\cref{app:synthetic}) was run before any data from a language model. It led to two changes, both made before the development pilot: H5(i) now predicts only the Gumbel coupling, because the rank coupling is discontinuous in the distributions; and H6 was added, because the synthetic results tie the regime to margins and block size rather than to temperature alone.

\paragraph{Exclusions.} A model is excluded before the confirmatory run if it fails the readout gate or if its adaptive sequential greedy pass@1 on the first 40 HumanEval problems falls short of the reported value by more than 10 points (one-sided, fixed at freezing); exclusions and their reasons are reported.

\paragraph{Changes after the development pilot.} The pilot (CoDA 1.7B, 64 development problems of HumanEval, $T\in\{0,1\}$) led to two further changes before freezing. H4 originally required a correlation of at most $0.3$ between round-start entropy and $\widehat{\Gcn}$; in the pilot 72--92\% of visited states had a total gap below $0.05$ nats, so every gap correlated with entropy across easy and hard states ($0.90$--$0.98$), and the informative question is whether a second forward pass adds information about the conditioning gap, which the partial correlation tests (pilot: $0.30$--$0.78$). H6 originally compared conditioning shares between the threshold and fixed schedules, but the capped threshold schedule lost no measurable pass@1 at either temperature, so its share is undefined; the margin prediction is tested per step instead (pilot: $-0.45$ at $k=4$ and $k=8$). H5(ii) was not supported in the pilot and is kept as preregistered. Per-step coordination is reported as the bracket between the InfoNCE lower bound and the leave-one-out upper bound \citep{poole2019variational} together with the point estimate, after a calibration on the hardest states at $M\in\{16,64,256\}$.

\begin{figure}[t]
\centering
\includegraphics[width=\textwidth]{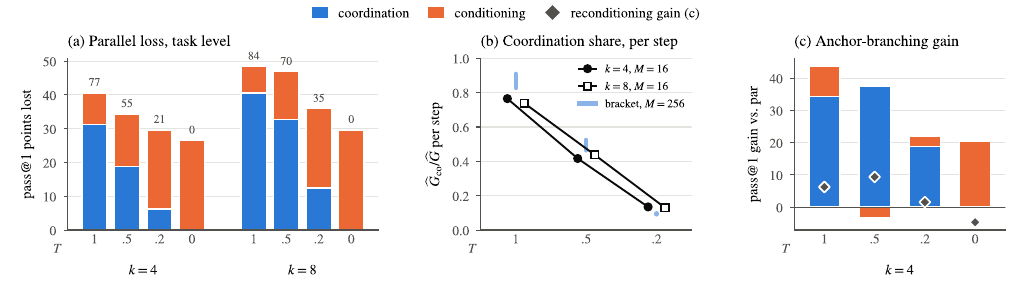}
\caption{Second development run (CoDA 1.7B Instruct, HumanEval problems 0--63, one seed); same layout as \cref{fig:synthetic}. (a)~Task-level split of the loss of parallel decoding against its sequential counterpart; numbers above the bars are the coordination share in percent. (b)~Per-step coordination share over states visited by greedy parallel decoding on 6 problems ($M=16$, markers) and the bracket between the InfoNCE and leave-one-out bounds at $M=256$ on the 12 hardest states ($k=4$, bars). (c)~Gain of anchor branching over parallel decoding at $k=4$, split into the part carried by the shared branch and the part carried by changed marginals, and the gain of reconditioning (diamonds).}
\label{fig:devrun}
\end{figure}

\paragraph{Second development run.} A second run on the same split added $T\in\{0.2,0.5\}$ to the pilot's $T\in\{0,1\}$ with an unchanged decoding path (\cref{tab:devrun,fig:devrun}); the per-step diagnostics are the pilot's (6 problems, $M=16$, states visited by greedy parallel decoding). These numbers are not confirmatory: they come from the development split and one seed, they are not corrected for multiplicity, and H4 and H6 were revised after the per-step part of them had been seen.

\emph{Probes.} After the repair of prompts and scorer, adaptive sequential greedy validity was $0.20$ (copy), $0.52$ (permutation), $0.44$ (repeat), and $0.00$ (sum). The failures are of instruction following: the model restates the prompt or wraps the answer in prose, and on the sum probe it writes the template \texttt{a + b = c} literally. A format-tolerant rescoring of the same outputs reaches $0.80$ only on copy. All four families are excluded for this model under the preregistered rule. The exploratory probe runs show why the rule matters here: methods differ mainly in whether the reply opens with prose. At $T=0$ and $k=4$, anchor branching is valid on $88\%$ of the copy prompts against $28\%$ for its sequential counterpart, because it commits the digits before any preamble, while adaptive sequential decoding copies the digits correctly after its preamble on $80\%$ of the prompts under the format-tolerant rescoring; validity on these prompts measures format rather than dependence for this model. The confirmatory runs therefore prefilled the answer format and applied the 80\% rule to each probe family before its decoding grid (\cref{app:results}).

\emph{Against the hypotheses.} H1 as first stated holds at $T=0$ ($\Dco-\Dtot/4=-7.0$ $[-9.8,-4.3]$ at $k=4$, $-10.2$ $[-13.3,-7.0]$ at $k=8$), is undetermined at $T=0.2$, and fails at $T=0.5$ with $k=8$ ($20.7$ $[9.8,31.6]$; at $k=4$: $9.0$ $[-2.7,20.7]$). The coordination share of the task-level loss rises with temperature, from $0$ to $21$, $55$, and $77\%$ at $k=4$ and from $0$ to $35$, $70$, and $84\%$ at $k=8$ for $T=0,0.2,0.5,1$, and is larger for the larger block at every $T>0$; the crossover lies between $T=0.2$ and $T=0.5$ for this model. H2 holds for both fixed block sizes: $\Dcn=26.6$ $[15.6,37.5]$ and $23.4$ $[14.1,34.4]$ at $k=4$, and $29.7$ $[18.8,42.2]$ and $23.4$ $[10.9,35.9]$ at $k=8$, for $T=0$ and $0.2$. H3 holds per step: the mean share falls from $0.77$ to $0.42$ to $0.14$ at $k=4$ and from $0.74$ to $0.44$ to $0.13$ at $k=8$ for $T=1,0.5,0.2$, and the brackets at $M=256$ (\cref{tab:calibration}) do not overlap. H4: the Spearman correlation of summed round-start entropy with $\widehat{\Gtot}$ is $0.56$--$0.90$ across block sizes and temperatures (lowest interval end $0.36$, at $k=4$ and $T=0.2$), and the partial correlation of draft sensitivity with $\widehat{\Gcn}$ is $0.30$--$0.78$ with every interval excluding zero. H5(i): the rank and Gumbel couplings gave outputs identical to parallel decoding at $T=0$ on every checked problem; the probe part is undetermined. H5(ii) is not supported: reconditioning minus parallel decoding at $T=0$ is $-4.7$ $[-12.5,3.1]$ at $k=4$ and $3.1$ $[-3.1,9.4]$ at $k=8$. H6: $-0.46$ $[-0.62,-0.31]$ at $k=4$ and $-0.45$ $[-0.58,-0.24]$ at $k=8$. The capped threshold schedule loses at most $3.1$ points against adaptive sequential decoding at every temperature; at $T=0.5$ its surrogate scores $7.8$ points above its sequential counterpart (interval $[-15.6,0.0]$).

\emph{Attribution.} At $k=4$ anchor branching gains $20.3$, $21.9$, $34.4$, and $43.8$ points over parallel decoding at $T=0,0.2,0.5,1$. The part carried by the shared branch (shared minus independent) is $0$, $18.8$, $37.5$, and $34.4$ points, and the part carried by changed marginals (independent minus parallel) is $20.3$, $3.1$, $-3.1$, and $9.4$ points (\cref{fig:devrun}c). At $T=0.2$ the gain therefore sits mostly in the dependence term, although the loss of parallel decoding itself is mostly conditioning. One reading, consistent with \cref{rem:margins}: the anchor is the least confident position of the block, its two branches can be close in probability even at low temperature, and drawing the branch independently for each position combines values from different branches; the independent variant then loses what conditioning on the anchor gains. This reading is not tested here; it predicts that the dependence term of the anchor's gain shrinks when the anchor's top two values are far apart.

\emph{Change made on 2026-11-17, before freezing.} H1 was first stated as $|\Dco|\le0.25\,|\Dtot|$ at $T\le0.5$ and $k\ge4$. On these data it holds at $T=0$, where $\Dco=0$ by \cref{prop:regimes} and the test has no empirical content, is undetermined at $T=0.2$, and fails at $T=0.5$. A version restricted to $T\le0.2$ would rest on a single temperature where the point estimate already exceeds the quarter at $k=8$. H1 is therefore restated as the temperature crossover that the theory predicts (list above). Its development values are: share at $T=1$ minus share at $T=0.2$, $0.56$ $[0.26,0.88]$ at $k=4$ and $0.49$ $[0.22,0.72]$ at $k=8$; $\Dcn-\Dco$ at $T=0.2$, $17.2$ $[3.1,31.2]$ and $10.9$ $[-4.7,26.6]$; $\Dco-\Dcn$ at $T=1$, $21.9$ $[3.1,39.1]$ and $32.8$ $[14.1,50.0]$. The first decision rule below is restated to match. For the probes, the confirmatory run prefills the answer format.

\emph{Freezing.} The plan was frozen on 2026-11-17, before any confirmatory data. The confirmatory run covers CoDA 1.7B Instruct on HumanEval problems 64--163 and the confirmatory probes, whose replies are prefilled with \texttt{Answer:}; the plan file lists the method subsets, the per-step design (all round-start states of greedy parallel decoding on the first 20 confirmatory problems), and the verdict procedure. MBPP, GSM8K, and the other checkpoints of \cref{tab:models} are outside this freeze and would be registered separately before being run, so H1 and H2 are tested on code only. H5 enters the Holm correction as two tests, H5(i) and H5(ii). Each hypothesis is a conjunction of directional components; it is supported when its largest one-sided bootstrap $p$-value passes Holm's threshold, and contradicted when its smallest opposite-direction $p$-value, multiplied by its number of components, passes the threshold for contradiction. Applied to the development data, the frozen procedure gives H2, H3, and H6 supported and H1, H4, H5(i), and H5(ii) undetermined; H1 is held back by its component at $k=8$ and $T=0.2$ ($p=0.11$).

\begin{table}[t]
\centering
\caption{Development run: CoDA 1.7B Instruct on HumanEval problems 0--63, one seed. Pass@1 (\%) of the sequential counterpart, the surrogate, and parallel decoding, the two terms of \cref{eq:telescope} with paired 95\% problem-bootstrap intervals, the coordination share $\Dco/(\Dco+\Dcn)$ (omitted when the loss is below 5 points), and $\Dcn-\Dco$, which H1(b) predicts to be positive at $T=0.2$ and negative at $T=1$ for fixed $k$ (H1(a) compares the share across temperatures). At $T=0$ the surrogate equals the sequential policy (\cref{prop:regimes}); it was run on 8 problems as a check and gave identical outputs on all of them.}
\label{tab:devrun}
\small
\setlength{\tabcolsep}{3.5pt}
\begin{tabular}{llrrrllrl}
\toprule
schedule & $T$ & $\Pseq$ & $\Psur$ & $\Ppar$ & $\Dco$ & $\Dcn$ & share & $\Dcn-\Dco$\\
\midrule
fixed $k=4$ & 0 & 68.8 & 68.8 & 42.2 & 0.0 [0.0, 0.0] & 26.6 [15.6, 37.5] & 0\% & \\
 & 0.2 & 70.3 & 64.1 & 40.6 & 6.2 [0.0, 14.1] & 23.4 [14.1, 34.4] & 21\% & 17.2 [3.1, 31.2]\\
 & 0.5 & 65.6 & 46.9 & 31.2 & 18.8 [6.2, 31.2] & 15.6 [3.1, 28.1] & 55\% & $-$3.1 [$-$23.4, 17.2]\\
 & 1 & 48.4 & 17.2 & 7.8 & 31.2 [18.8, 43.8] & 9.4 [0.0, 18.8] & 77\% & $-$21.9 [$-$39.1, $-$3.1]\\
\midrule
fixed $k=8$ & 0 & 59.4 & 59.4 & 29.7 & 0.0 [0.0, 0.0] & 29.7 [18.8, 42.2] & 0\% & \\
 & 0.2 & 64.1 & 51.6 & 28.1 & 12.5 [4.7, 20.3] & 23.4 [10.9, 35.9] & 35\% & 10.9 [$-$4.7, 26.6]\\
 & 0.5 & 68.8 & 35.9 & 21.9 & 32.8 [21.9, 43.8] & 14.1 [3.1, 25.0] & 70\% & $-$18.8 [$-$37.5, 0.0]\\
 & 1 & 50.0 & 9.4 & 1.6 & 40.6 [26.6, 53.1] & 7.8 [1.6, 15.6] & 84\% & $-$32.8 [$-$50.0, $-$15.6]\\
\midrule
threshold 0.9 & 0 & 70.3 & 70.3 & 68.8 & 0.0 [0.0, 0.0] & 1.6 [0.0, 4.7] & -- & \\
 & 0.2 & 71.9 & 71.9 & 68.8 & 0.0 [$-$4.7, 4.7] & 3.1 [0.0, 7.8] & -- & \\
 & 0.5 & 70.3 & 78.1 & 68.8 & $-$7.8 [$-$15.6, 0.0] & 9.4 [1.6, 18.8] & -- & \\
 & 1 & 54.7 & 48.4 & 51.6 & 6.2 [$-$6.2, 18.8] & $-$3.1 [$-$15.6, 9.4] & -- & \\
\bottomrule
\end{tabular}
\end{table}

\paragraph{Confirmatory run.} The frozen plan was run between 2026-11-18 and 2026-11-21 (UTC) without changes. The Colab session dropped twice; the resumable runner skipped completed records and continued. The final record file holds every one of the 9{,}550 preregistered HumanEval jobs exactly once, all carrying the fingerprint of the frozen plan, together with 14 malformed fragments of records cut off when the session dropped, whose jobs were re-run on resumption and which every loader skips; the 7{,}160 probe records and 4{,}711 diagnostic records are intact. The verdicts (\cref{tab:verdicts}) were computed by the frozen code in the notebook and recomputed independently, with identical results. Relative to the development run, H5(ii) became supported (reconditioning gains $8.0$ and $5.0$ points at $T=0$, against $-4.7$ and $3.1$ on the development problems), and the component that leaves H1 undetermined, conditioning against coordination at $k=8$ and $T=0.2$, is the one that was weakest on the development data ($p=0.11$ there, $0.45$ here). Under the decision rules below, H1 is neither supported nor contradicted, so the paper states the parts of the crossover that hold (the rise of the coordination share with temperature at both block sizes, and the switch at $k=4$) and reports the tie at $k=8$, $T=0.2$.

\paragraph{Second study (LLaDA 8B Instruct).} A separate plan (\texttt{prereg/round3\_plan.yaml}) was frozen on 2026-11-23, after the CoDA results and before any data on the new model; its design and results are in \cref{sec:exp-second}. It fixes the model, a revision resolved at the first load, the prefilled task format with its stop rule and a fallback format for a failed baseline gate (not needed: the primary format passed with $55.0$ against the reported $49.4$), the stages and their order, the problem order (a hash of the problem identifier), the sequential looks with the Haybittle--Peto boundary $p\le0.001$, the stratification and Horvitz--Thompson weights of the per-step states, nine tests with Holm's correction, and decision rules. Of the round-1 hypotheses, H2 is tested at $T=0$ only, H1 only through its $T=1$ component at $k=4$ (H1c), and H3, H4, H5, and H6 as before with weighted statistics; M1 and M2 are new. The run took one session interrupted once and resumed, between 2026-11-23 20:10 and 2026-11-24 03:35 UTC. The stages for H2 and H1c stopped at their first look (40 problems); the per-step stage ran to 20 problems because H6 at $k=8$ never settled, and the attribution stage ran to 100 problems because H5(ii) never did. The record files hold all 4{,}573 records exactly once with the fingerprints of the frozen plan and of one code version, and no malformed lines; the verdicts computed in the notebook were recomputed independently, with identical results. The planning estimate of 2 to 4.5 GPU-hours was low (measured: about 6) because a forward pass took $0.22$\,s rather than the assumed $0.15$\,s and outputs averaged 103 rather than 75 tokens; stopping at the first look saved about 3 GPU-hours. Under the plan's decision rules, H2, H3, and H1c being supported means the regime claim is stated for both models, with the caveat that at $T=1$ the surrogate and parallel decoding both score zero, so H1c measures the floor; M1 and M2 being supported makes the $1/T$ growth at disagreement blocks and the threshold screen confirmatory claims; reconditioning (H5(ii)) is stated for CoDA only.

\paragraph{Third study (the price of exactness).} A third plan (\texttt{prereg/round4\_plan.yaml}) was frozen on 2026-11-23, before any of its data, to test on LLaDA the predictions of \cref{thm:duality} that its proof does not settle. It pins the model to the round-3 revision and keeps the round-3 task format and problem order. The exactness of speculative verification and the identity $\E S=S^\star(Q)$ are not retested; they are checked on toy models with exact laws, and on LLaDA only where the check is exact: at $T=0$ the sampler must reproduce the output of the sequential counterpart on every run (problems 1--10, $k\in\{4,8\}$). Three tests enter Holm's correction. E2: at $T=0.5$ with nucleus $0.95$, speculative verification exceeds parallel decoding in pass@1 at $k=4$ and $k=8$ (problems 1--30). E4: the conditioning share of the price, $\sum w\sum_j\hat t_j/\sum w\sum_j\hat\rho_j$, rises from $T=1$ to $0.5$ to $0.2$. E5: at $T=0.2$, the weighted mean of $\hat\rho_j$ on disagreement positions exceeds that on agreement positions by more than $0.5$. E4 and E5 use problems 21--30, which round 3 did not diagnose, with the round-3 stratification and the same $M=16$ chains as the gap estimates, so they add no forward passes. Here $\hat\rho_j$ is unbiased and $\hat t_j$ is a plug-in estimate biased upward when the chains' conditionals vary, most at $T=1$, which works against E4. Known when the plan was frozen: the round-3 pass@1 values, and that on round-3 states at $T=0.2$ the per-position divergence averaged 5--7 nats at disagreement positions and 0.05--0.22 nats at agreement positions; no total-variation statistic had been computed on a language model. The plan lists the descriptive analyses (stages per block, sequential calls per token, $S^\star$ against its limit $|\Dset|+\mathbf{1}[m\notin\Dset]$ and against the bound of \cref{thm:duality}) and decision rules.

\paragraph{Run record (third study).} The study ran on 2026-11-24 on one NVIDIA L4, in bf16, with the model at the pinned revision; the readout gate (top-1 reconstruction $0.96$ against $0.01$), the bidirectionality gate, and the revision and format checks passed. All 180 planned decoding runs and all 20 planned trajectories of greedy parallel decoding are present, none twice, and every record carries the fingerprint of the frozen plan and of one code version. There were no deviations from the plan. Decoding took 47 GPU-minutes and the whole study under 1.5 hours. Rerunning the frozen verdict procedure offline on the records reproduces its tables exactly.

\paragraph{Fourth study (a second task family).} A fourth plan (\texttt{prereg/round5\_plan.yaml}) was frozen on 2026-11-24, after the results of the third study and before any of its own data, to test whether the predictions supported on HumanEval hold on GSM8K, and to estimate what exact decoding costs in wall-clock time. It keeps the model at the round-3 revision and the transforms, schedules, statistics, and verdict code of rounds 3 and 4, and fixes the GSM8K task format (prompt, answer extraction, 256 positions, windows of 32), the problem order (a hash of the problem identifier), a format gate (the sequential counterpart with $k=4$ must solve 3 of the first 10 training problems, otherwise the study stops and no GSM8K result enters the paper), and four stages run in order: X0 (greedy sequential and parallel decoding on problems 1--24, and speculative verification on problems 1--10, with $k\in\{4,8\}$), P (per-step diagnostics on problems 25--32), X5 (speculative verification and parallel decoding at $T=0.5$ with nucleus $0.95$ on problems 1--24), and L (timing of forward passes over 1 to 8 rows). Five tests enter Holm's correction, each the replication of a supported test with the same statistic and code: F1 (H2 at $T=0$), F2 (E2), F3 (H3), F4 (E4), and F5 (E5); the identity of greedy outputs on problems 1--10 is a check. Known when the plan was frozen: the HumanEval results of rounds 3 and 4; no GSM8K run of any policy with this model and code had been made, and the GSM8K task code had been in the repository, unchanged, since its first commit. The decision rules state each supported test as holding on both task families and each test that is not supported, in the main text and with its HumanEval result, as specific to code, and they report the latency as an estimate, with $c(b)$ and the GPU, and not as a measured speedup.

\paragraph{Run record (fourth study).} The study ran on 2026-11-24 on one NVIDIA L4, in bf16, with the model at the pinned revision; the readout, bidirectionality, revision, and format gates passed (7 of 10 training problems solved). All 212 planned decoding runs and all 16 planned trajectories of greedy parallel decoding (8 problems, $k\in\{4,8\}$) are present, none twice, with 2{,}114 diagnostic records, and every record carries the fingerprint of the frozen plan and of one code version. There were no deviations from the plan. Decoding took 92 GPU-minutes and the gates 7. Rerunning the frozen verdict procedure offline on the records reproduces its tables exactly.

\paragraph{Decision rules for the narrative.} If H1--H3 are supported, the paper's central claim is that temperature sets which gap dominates: conditioning at low temperature (at $T=0$ coordination vanishes by \cref{prop:regimes}), coordination at $T=1$, at the task level and per step. If H1 is contradicted on a model or task, the claim is restricted accordingly and the coordination share is reported as the main quantity. If H4 fails, the observability results of \cref{prop:observe} are reported as theory without an empirical predictor claim. If H1 is contradicted but H6 is supported, the central claim becomes that the regime is set by the schedule's margins: schedules that commit only confident positions fail mainly by conditioning, and fixed-$k$ schedules mainly by coordination.

\FloatBarrier

\end{document}